\pdfoutput=1
\providecommand{\reportlayout}{twocolumn}

\documentclass[10pt,a4paper,\reportlayout]{paper}

\usepackage[all]{hypcap}

\usepackage[authoryear, round]{natbib}

\usepackage{nicefrac}       %
\usepackage{multirow}
\usepackage[capitalize,nameinlink]{cleveref}
\usepackage{dsfont}
\usepackage{makecell}
\usepackage{subcaption}
\usepackage{bbm}
\usepackage{wrapfig}
\usepackage{mathtools,xparse}
\usepackage{array}
\usepackage{scalerel}
\usepackage{tablefootnote}
\usepackage{tocloft}
\usepackage{adjustbox}
\usepackage{setspace}
\usepackage[most,skins,theorems]{tcolorbox}

\newtcolorbox{promptbox}{
  colback=gray!5,
  colframe=gray!70,
  boxrule=0.8pt,
  arc=2mm,
  left=10pt,
  right=10pt,
  top=10pt,
  bottom=10pt,
  width=\linewidth,
  fontupper=\ttfamily\footnotesize,
  enhanced,
}

\newboolean{showsection}
\setboolean{showsection}{true}
\makeatletter
\@namedef{ver@everyshi.sty}{}
\makeatother

\definecolor{custom_green}{rgb}{0.0, 0.5, 0.0}
\definecolor{custom_red}{rgb}{1.0, 0.01, 0.24}
\definecolor{custom_blue}{HTML}{C9DAF7}
\definecolor{custom_purple}{HTML}{D9D1E9}
\definecolor{cite_blue}{HTML}{044dc1}
\definecolor{cite_purple}{HTML}{7406a7}

\hypersetup{
    colorlinks = true,
    citecolor = {cite_blue},
    linkcolor = {cite_purple},
    urlcolor = {cite_purple},
}

\usepackage{amsmath,amssymb,amsthm,mathtools,thmtools}
\usepackage{dsfont}
\usepackage{enumitem}
\usepackage{xcolor}
\usepackage{placeins}
\usepackage{booktabs}
\usepackage{adjustbox}
\usepackage{subcaption}
\usepackage{placeins}
\usepackage{wrapfig}

\definecolor{myellow}{RGB}{194, 125, 47}
\definecolor{mgreen}{RGB}{48, 160, 111}

\definecolor{mteal}{RGB}{221, 254, 242}
\definecolor{bgteal}{RGB}{236, 245, 245}
\definecolor{mpurple}{RGB}{120, 111, 177}
\definecolor{citationcolor}{RGB}{80, 90, 180}

\usepackage{url}
\usepackage{comment}
\usepackage{algorithm}
\usepackage[noend]{algpseudocode}

\def\eqref#1{equation~\ref{#1}}

\def\1{\bm{1}}

\DeclareMathAlphabet{\mathsfit}{\encodingdefault}{\sfdefault}{m}{sl}
\SetMathAlphabet{\mathsfit}{bold}{\encodingdefault}{\sfdefault}{bx}{n}

\def\gB{{\mathcal{B}}}
\def\gC{{\mathcal{C}}}

\def\gF{{\mathcal{F}}}
\def\gG{{\mathcal{G}}}

\def\gK{{\mathcal{K}}}
\def\gL{{\mathcal{L}}}
\def\gM{{\mathcal{M}}}
\def\gN{{\mathcal{N}}}

\def\gP{{\mathcal{P}}}
\def\gQ{{\mathcal{Q}}}

\def\gV{{\mathcal{V}}}

\def\gX{{\mathcal{X}}}
\def\gY{{\mathcal{Y}}}
\def\gZ{{\mathcal{Z}}}

\def\sP{{\mathbb{P}}}

\def\sR{{\mathbb{R}}}

\newcommand{\E}{\mathbb{E}}

\newcommand{\R}{\mathbb{R}}

\newcommand{\KL}{D_{\mathrm{KL}}}

\newcommand{\Cov}{\mathrm{Cov}}

\DeclareMathOperator*{\argmax}{arg\,max}
\DeclareMathOperator*{\argmin}{arg\,min}

\def\[#1\]{
\begin{equation}
\begin{aligned}#1
\end{aligned}
\end{equation}
}

\newcommand{\dee}{\mathrm{d}}
\newcommand{\given}{{\hspace{0.06em}|\hspace{0.06em}}}
\newcommand{\bgiven}{{\hspace{0.06em}\Big|\hspace{0.06em}}}

\newcommand{\fc}{\mathsf{f}}
\newcommand{\inner}[2]{\left\langle #1, #2\right\rangle}
\newcommand{\indc}[1]{\mathds{1}_{\{#1\}}}
\newcommand{\tr}{^\top}

\theoremstyle{plain}%

\crefname{thm}{Theorem}{Theorems}

\crefname{lem}{Lemma}{Lemmas}
\newtheorem{prop}{Proposition}[section]
\crefname{prop}{Proposition}{Propositions}

\theoremstyle{definition}

\crefname{assm}{Assumption}{Assumptions}

\theoremstyle{remark}

\usepackage[acronym]{glossaries}
\glsdisablehyper

\newacronym{pfn}{PFN}{prior-data fitted network}
\newacronym{lm}{LM}{language model}
\newacronym{llm}{LLM}{large language model}
\newacronym{sva}{SVA}{sequential variational approximation}
\newacronym{svb}{SVB}{streaming variational Bayes}
\newacronym[\glslongpluralkey=Gaussian processes]{gp}{GP}{Gaussian process}
\newacronym[\glslongpluralkey=neural processes]{np}{NP}{neural process}
\newacronym{crps}{CRPS}{continuous ranked probability score}
\newacronym{nll}{NLL}{negative log-likelihood}

\usepackage{array}
\usepackage{tabularx}
\usepackage{graphicx,booktabs,adjustbox}
\usepackage{amsthm}

\makeatletter
\newcommand{\onecolumnwidth}[1]{\if@twocolumn\linewidth\else#1\fi}
\makeatother

\makeatletter
\def\mathcolor#1#{\@mathcolor{#1}}
\def\@mathcolor#1#2#3{%
  \protect\leavevmode
  \begingroup
    \color#1{#2}#3%
  \endgroup
}
\makeatother

\Crefformat{equation}{#2Eq.\;(#1)#3}
\Crefformat{figure}{#2Figure #1#3}
\Crefformat{assumption}{#2Assumption #1#3}
\Crefname{assumption}{Assumption}{Assumptions}

\usepackage{crossreftools}
\makeatletter
\renewcommand\footnoterule{%
  \kern 15\p@
  \hrule \@width 2in \kern 2.6\p@
  \vspace{4pt}
}
\makeatother

\title{Variational Wrapper for Predictive Resampling}

\reportnumber{}

\author[1]{Deukhwan Cho}
\author[1]{Yejoon Yoon}
\author[2,\footnotesize{$\dagger$}]{Mohammad Emtiyaz Khan}
\author[1,\footnotesize{$\dagger$}]{Juho Lee}

\affil[1]{KAIST}
\affil[2]{RIKEN}

\correspondingauthor{$^{\dagger}$Corresponding authors. Correspondence to: \{macro\_boomin, yaijoon, juholee\}@kaist.ac.kr, emtiyaz.khan@riken.jp.\\
  Code: {\urlstyle{same}\url{https://github.com/deukhwan-cho/variational-wrapper}}} %

\begin{abstract}
Predictive resampling can enable principled uncertainty quantification for neural networks by repeatedly imputing future data, without explicitly specifying a prior and likelihood. The martingale property is central to this approach, as it ensures that the resampled predictions converge to a stable belief state and remain centered at the current prediction on average. However, there remains a substantial gap between theory and practice. One issue with recent applications is that resampling can violate this property, causing the predictions to drift under the model's own generated data. Here, we propose a simple fix to this via the \emph{variational wrapper}.~The wrapper leaves the original model and resampling intact and only uses the resampled future to construct an auxiliary sequence of variational distributions that quantifies uncertainty about the forecaster's predictive parameter at a given query, such as a predictive mean or class probabilities. We show that, under an exponential-family assumption, its natural parameters not only form a martingale centered at the current prediction but also admit a simple closed-form online update. Convergence in total variation is also possible under additional conditions. Across several regression and classification tasks, we demonstrate that the wrapper preserves the predictive quality of the pretrained forecaster while providing better uncertainty quantification.
\end{abstract}

\begin{document}

\maketitle

\section{Introduction}
\label{sec:introduction}
Predictive Bayes is a paradigm for Bayesian inference to characterize uncertainty through predictions of future data~\citep{fortini2025exchangeability,fong2023martingale}. Rather than explicitly specifying a parameterized model together with a likelihood and prior, predictive Bayes takes a sequence of predictive distributions as its primary object, each describing the distribution of future data conditional on the observations available so far.
When these predictive distributions coincide with the posterior predictives of a standard Bayesian model, iterated prediction of future data recovers the uncertainty of the corresponding posterior distribution~\citep{fong2023martingale}.
This perspective is particularly appealing for neural predictive models,
which we refer to as neural forecasters,
such as autoregressive \glspl{lm}, \glspl{pfn}~\citep{muller2022transformers,hollmann2023tabpfn}, and \glspl{np}~\citep{garnelo2018neural,kim2019attentive,nguyen2022transformer}, which naturally define predictive distributions but make conventional Bayesian inference over their high-dimensional parameters challenging.
For example, a Gaussian forecaster such as a transformer neural process (T\gls{np}) provides a distribution over a future response but not over its predictive mean, and a categorical forecaster such as Tab\gls{pfn} or the commercial model Jev~\citep{typesafe2026jev} provides class probabilities without quantifying uncertainty about those probabilities. Predictive Bayes offers a way to quantify such uncertainty from the predictive distributions alone.
A growing body of work uses predictive Bayes to study and induce uncertainty-aware behavior in forecasters~\citep{falck2024is,ng2026tabmgp,kim2026from,nagler2025uncertainty}.

While attractive, there remains a substantial gap between the theory of predictive Bayes and its practical application to neural forecasters. Predictive Bayes typically requires the sequence of predictive distributions to satisfy structural conditions, such as predictive coherence~\citep{fong2023martingale}, that ensure the existence of a meaningful limiting target and preserve the current predictive distribution in conditional expectation. However, the above forecasters need not satisfy such conditions, as they are typically trained simply to maximize the likelihood of observed data. Indeed, recent works have shown that \glspl{lm}~\citep{falck2024is} and \glspl{pfn}~\citep{ng2026tabmgp} can violate the martingale conditions underlying predictive coherence, causing their predictive distributions to drift rather than stabilize under repeated predictive resampling.
Consequently, predictive resampling fails to settle on a stable belief state, or on a single latent state of knowledge that would be revealed with infinitely many observations.

This gap has motivated recent efforts to adapt neural forecasters to predictive Bayes. \citet{nagler2025uncertainty} use the initial prediction of a \gls{pfn} to construct a copula-based predictive sequence that is coherent by design, but subsequent predictive resampling is governed entirely by the copula dynamics. \citet{ng2026tabmgp} instead perform predictive resampling with Tab\gls{pfn} and recover parameters from the resampled data, whose convergence is demonstrated empirically but not theoretically guaranteed. For \glspl{llm}, \citet{kim2026from} empirically observe stabilization under repeated predictive resampling and propose a prompting heuristic that facilitates this behavior. See \cref{app:related_work} for details on related work.

Stabilization alone, however, does not resolve the problem. In predictive Bayes, the current predictive distribution summarizes what is known from the observed data, and predictive resampling quantifies uncertainty around this current estimate. Even when the resampled predictions do settle, the resulting uncertainty can be centered at an estimate systematically shifted by the forecaster's own generated observations rather than at the current estimate, conflating stochastic future variation with self-induced drift.

In this paper,
we propose a novel predictive Bayes framework that removes the effect of this drift and stabilizes the belief states obtained from a pretrained neural forecaster through online variational inference.
Our target is the parameter of the forecaster's predictive distribution at a query of interest, and we quantify uncertainty about it around the forecaster's current prediction.
We assume that the forecaster outputs an exponential-family distribution, such as Gaussian or categorical, as is common in practice.
An attractive property of our approach is that it leaves the original predictive resampling procedure unchanged and only uses the generated sequence. Specifically, it constructs
an auxiliary process that closely tracks the observations generated by the pretrained forecaster.
We call this process the \emph{variational wrapper}, which is designed to satisfy desirable theoretical properties, including convergence and a martingale CLT, while continuously incorporating information from the forecaster along the resampling trajectory. The wrapper requires no additional training and can be constructed efficiently from the augmented data and forecaster outputs produced during predictive resampling. Moreover, our framework can directly construct a query-specific predictive distribution and quantify its uncertainty, aligning naturally with typical uses of forecasters where predictions are sought for a particular query.

It is useful to separate what the wrapper constructs, what our theory guarantees, and what our experiments assess.
The construction is a closed-form online update of an auxiliary natural parameter for a fixed query (\cref{alg:wrapper}), initialized at the forecaster's current prediction and driven by auxiliary responses drawn from the forecaster along each resampling trajectory.
Our theory shows that the auxiliary natural parameters form a convergent martingale centered at the forecaster's current natural parameter, that the corresponding distributions converge in total variation under feasibility conditions, and that stopping after finitely many resampling steps incurs an explicitly bounded error.
A projected variant for constrained parameter spaces, such as Gaussian precisions, converges to a limit within a bounded mean-square deviation of the forecaster's current natural parameter.
These guarantees do not require the forecaster to be coherent, but they concern the auxiliary parameters: they neither restore predictive coherence of the forecaster nor by themselves imply calibration.
The resulting uncertainty is therefore assessed empirically, by whether the wrapper preserves predictive quality while removing the effect of drift, and whether it improves the coverage of uncertainty regions and other uncertainty metrics for the query-specific predictive parameter.

We demonstrate our framework on several types of neural forecasters, including \glspl{np} and \glspl{pfn}, represented by T\glspl{np} and Tab\gls{pfn}.
Across both settings, the wrapper remains stable under predictive resampling while largely preserving predictive quality.
For T\glspl{np}, the wrapper provides substantially better calibrated predictive mean uncertainty than learned \gls{np} baselines and supports downstream Bayesian optimization.
For Tab\gls{pfn}, it improves the coverage of uncertainty regions for the categorical predictive parameter over unmodified predictive resampling and TabMGP~\citep{ng2026tabmgp}.
Since the wrapper needs only predictive distributions, it also applies to the black-box Jev, where it stays centered at the current prediction and attains a lower CRPS against the ground-truth probabilities than both the raw prediction and predictive resampling.
In a Gaussian experiment where predictive resampling drifts, the wrapper retains near-nominal coverage while unmodified predictive resampling does not.
We further examine the Gaussian behavior predicted by the martingale CLT with finite samples.
Together, these results show that the wrapper provides useful uncertainty for pretrained forecasters without retraining or changing the predictive resampling rule.

\section{Preliminaries}
\label{sec:preliminaries}

\subsection{Setup and Notation}
Let $(\gZ,\gB(\gZ))$ be a standard Borel observation space. While our framework can also accommodate unsupervised settings, in this paper we mainly focus on supervised tasks, where an observation takes the form $z=(x,y)\in\gZ=\gX\times\gY$, with $\gX$ and $\gY$ denoting the covariate and response spaces, respectively. Let $C_0 := (\tilde{z}_1,\dots,\tilde{z}_n)\in\gZ^n$ be an observed context. For each $C_0$, let $(P_i)_{i\geq 0}$ be a sequence of probability kernels, with $P_i:\gZ^i\times\gB(\gZ)\to[0,1]$, specifying the predictive distribution of the next observation after $i$ additional observations have been generated. Here and throughout, we suppress the dependence of $P_i$ on the initial context $C_0$ whenever it is clear from context. Starting from $C_0$, define $C_i := (\tilde{z}_{1:n},Z_{1:i})$ as the context augmented with the first $i$ generated observations, and let $(\gF_i)_{i\geq 0}$, with $\gF_i := \sigma(C_i)$, denote its natural filtration. The future sequence $(Z_i)_{i\geq 1}$, which we call a \emph{continuation}, is generated via \emph{predictive resampling}~\citep{fong2023martingale},
\[
Z_{i+1}\given\gF_i \sim P_i, \quad i\geq 0.
\]
By the Ionescu--Tulcea theorem~\citep{ionescu-tulcea1949}, the kernels $(P_i)_{i\geq 0}$ determine a unique probability law $\sP_{C_0}$ over the continuation $Z_{1:\infty}$.

\subsection{Predictive Resampling and Martingale Posteriors}
\citet{fong2023martingale} show that, under a \emph{predictive coherence} condition, predictive resampling induces a coherent limiting predictive distribution. A useful sufficient condition is that the continuation $(Z_i)_{i\geq 1}$ is conditionally identically distributed (c.i.d.)~\citep{berti2004limit}, equivalently, for every $A\in\gB(\gZ)$, the predictive probabilities $(P_i(A))_{i\geq 0}$ form a martingale w.r.t. $(\gF_i)_{i \geq 0}$. Under suitable regularity conditions, $P_i$ then converges almost surely to a random probability measure $P_\infty$ satisfying
\[
\E[P_\infty(A)\given\gF_0] = P_0(A)
\]
for every $A\in\gB(\gZ)$.

Given a measurable functional $\theta:\gP(\gZ)\to\sR^d$ mapping a data distribution to a parameter of interest, the limiting random measure $P_\infty$ induces a distribution over the corresponding parameter,
\[
\Pi_\infty(\cdot\given\gF_0)
:=
\sP_{C_0}\bigl(\theta(P_\infty)\in\cdot\bigr).
\]
This induced distribution is called a \emph{martingale posterior distribution}~\citep{fong2023martingale}. When $(P_i)_{i\geq 0}$ arise from a conventional Bayesian model and $\theta(P_\infty)$ identifies the corresponding model parameter, this construction recovers the usual Bayesian posterior as a special case.
As a representative example, \citet{fong2023martingale} consider loss-based functionals of the form
$\theta(P):=\argmin_{\theta}\int\ell(\theta,z)P(\mathrm{d}z)$,
and establish conditions under which $\theta(P_i)$ converges to $\theta(P_\infty)$ for coherent predictive kernels.

\subsection{Forecasters}
We now consider constructing the predictive kernels $(P_i)_{i\geq 0}$ from a pretrained predictive model, which we call a \emph{forecaster}. For supervised tasks, the forecaster $\fc:\bigcup_{m\geq0}\gZ^m\times\gX\to\gP(\gY)$ takes an augmented context $C_i$ and a query $x_*\in\gX$, and returns a predictive distribution over the corresponding response $y_*$. A representative example is a PFN, a transformer-based neural network that processes $C_i$ together with $x_*$ and directly outputs a predictive distribution over $y_*$. Since such forecasters are typically discriminative, they specify only the conditional distribution of a response given a covariate. Constructing a kernel $P_i$ over the full observation $Z_{i+1}=(X_{i+1},Y_{i+1})$ therefore additionally requires a rule for generating future covariates. We use
\[\label{eq:pred_resampling}
&X_{i+1}\given\gF_i\sim F_i,\\
&Y_{i+1}\given \sigma(X_{i+1}) \vee \gF_i \sim\fc(C_i,X_{i+1}),
\]
where
\[
F_i:=\frac{1}{n+i}\bigg(\sum_{j=1}^n\delta_{\tilde{x}_j} + \sum_{j=1}^i\delta_{X_j}\bigg),
\]
denotes the empirical distribution of the covariates observed or imputed up to step $i$. This empirical resampling scheme provides a simple way to construct the joint predictive kernels $(P_i)_{i\geq 0}$ from a discriminative forecaster~\citep{fong2023martingale,ng2026tabmgp}. Together with $F_i$, the forecaster $\fc$ defines a joint probability kernel $P_i(\dee z) := F_i(\dee x)\fc(C_i, x)(\dee y)$.

\section{Methods}
\label{sec:methods}
\citet{fong2023martingale} propose several constructions of the kernels $(P_i)_{i \geq 0}$ that satisfy coherence by design. In our setting, however, the kernels are induced by a pretrained forecaster $\fc$, typically a neural network trained without explicitly enforcing predictive coherence. Indeed, \citet{ng2026tabmgp} empirically show that \glspl{pfn} need not be coherent.
This motivates a construction that provides a centered and convergent uncertainty object without imposing coherence on the pretrained forecaster itself. Our approach follows two principles.

\paragraph{Centering by an auxiliary process.} Rather than modifying the given forecaster, we use it as is for predictive resampling and construct an \emph{auxiliary online process} from the continuation $(Z_i)_{i \geq 1}$. We call this process a \emph{wrapper}. The wrapper is designed so that its natural parameters form a martingale, initialized at the forecaster's current prediction, converging almost surely to a random limit.

\paragraph{Query-specific prediction.}
The original motivation behind the martingale posterior is to recover a \emph{population-level} statistic $\theta(P_\infty)$, analogous to the model parameter in classical Bayesian models. This perspective is retained in TabMGP, which generates a continuation using a PFN and then extracts a population-level parameter from the augmented data, such as linear or logistic regression coefficients.

The native use case of PFNs, and forecasters more generally, is different: given a query $x\in\gX$, compute a predictive distribution for the response $y$. Existing martingale posterior approaches handle such query-specific prediction indirectly, by first recovering a population-level parameter and then evaluating the induced predictive distribution at $x$. In contrast, we construct the wrapper directly for each query. Given a continuation $(Z_i)_{i\geq 1}$ and a query $x$, the resulting query-specific wrapper captures uncertainty in the predictive distribution at $x$ without requiring a task-specific functional $\theta(\cdot)$.

To construct the wrapper, we impose a structural assumption on the output distribution of the forecaster $\fc$. While the forecaster itself may be a highly nonlinear neural network such as a transformer, we assume that its output distribution belongs to a regular minimal exponential family. Specifically, for any context $C$ and query $x\in\gX$, let
\[
&\eta := \mathsf{h}(C,x) \in \mathcal K, \\
&p(y\given C, x) =
\exp\left\{
\langle T(y),\eta\rangle - A(\eta) \right\},\\
&\fc(C,x)(dy)=p(y\given C,x)\rho(dy),
\]
where $T: \gY \to \R^d$ is a sufficient statistic, $\mathsf{h}$ is an arbitrary nonlinear map producing the natural parameter, $\gK \subseteq \R^d$ is a space of natural parameters, $A$ is the log partition function, and $\rho$ is a base measure on $\gY$. Minimality gives a one-to-one correspondence between the natural and mean parameters. An important example is a categorical forecaster, such as a \gls{pfn} classifier. For a categorical distribution over $K$ classes, we have
\[
T(y) &:= [\indc{y=1}, \dots, \indc{y=K-1}]\tr, \\
\eta_{k} &:= \log \frac{p(k\given C, x)}{p(K\given C, x)},
\quad k=1,\dots,K-1, \\
A(\eta) &= \log \bigg(
1 + \sum_{k=1}^{K-1} e^{\eta_{k}}
\bigg).
\]
The categorical natural parameter space is $\gK=\R^{K-1}$, so categorical updates are always feasible, whereas Gaussian feasibility requires projection (\cref{subsec:proj-update}).

\subsection{Online Variational Inference with Continuations}
Given an exponential-family forecaster, we first perform predictive resampling as described in \cref{eq:pred_resampling} to generate a continuation $(Z_i)_{i \geq 1}$. Let $x \in \gX$ be a query of interest, and consider a sequence of \emph{readout times} $0 = t_1 < t_2 < \dots$.
The continuation grows by one generated observation $Z_i$ at every step $i$, whereas the wrapper is updated only at readout times, where the forecaster is evaluated at the query $x$. At the initial readout time $t_1 = 0$, we define
\[
\eta_0 &:= \mathsf{h}(C_0, x), \\
p_0(y) &:= \exp\left\{ \inner{T(y)}{\eta_0} - A(\eta_0) \right\},
\]
and draw an auxiliary response
\[
Y_1\given \gG_0 \sim p_0, \,\,\, \gG_0 := \gF_0.
\]
We also define,
\[
\nu_0 &:= \E_{p_0} [T(Y)] = \nabla_\eta A(\eta_0), \\
\Psi_0 &:= \Cov_{p_0}(T(Y)) = \nabla^2_\eta A(\eta_0) \succ 0,\\
\Lambda_0 &:= \Psi_0^{-1}.
\]
A key consequence of the exponential-family assumption is that the sufficient statistic $T(Y_1)$ is centered at the mean parameter $\nu_0$:
\[
S_1  := T(Y_1) - \nu_0, \quad \E[S_1\given \gG_0] = 0.
\]
Moreover, $S_1$ is precisely the score of $p_0$ with respect to its natural parameter $\eta_0$. We exploit this centered score to construct an auxiliary wrapper process whose natural parameter evolves as a martingale.

Specifically, consider a variational family of wrapper densities
\[
\gQ := \{ \exp\{ \inner{T(y)}{\lambda} - A(\lambda)\}\,:\, \lambda \in \gK\}.
\]
By minimality, each $q_\lambda \in \gQ$ is uniquely identified either by its natural parameter $\lambda \in \gK$ or by its mean parameter $\mu := \E_{q_\lambda}[T(Y)] = \nabla_\lambda A(\lambda)$.
Throughout the paper, we use $q_\lambda$ and $q_\mu$ to denote the same distribution under these dual parameterizations, and let $\gM$ denote the mean-parameter space.

Upon observing $Y_1$ and the perturbation $S_1 = T(Y_1) - \nu_0$, we seek a distribution $q_\mu \in \gQ$ whose displacement from $\nu_0$ is aligned with the observed score $S_1$ under the local Fisher geometry induced by $\Psi_0$, while remaining close to the original predictive $p_0$. To this end, we define the local alignment loss,
\[
\ell_1(y) := -\inner{T(y) - \nu_0}{\Lambda_0 S_1}.
\]
The first wrapper is then defined as a solution to the following variational learning problem,
\[
\mu_1 := \argmin_{\mu \in \gM} \,\,\E_{q_\mu}[\ell_1(Y)] + \gamma_0^{-1}\KL[q_\mu\Vert p_0],
\]
where $\gamma_0 > 0$ is a $\gG_0$-measurable step size. When $\lambda_1\in\gK$, this problem admits the following closed-form update in the natural parameter space:
\[
\lambda_1 := \eta_0 + \gamma_0 \Lambda_0 S_1.
\]
From now on, we denote $\lambda_0 := \eta_0$ and $q_0 := p_0$. For subsequent readouts, rather than reconstructing the wrapper from scratch, we adapt \gls{svb}~\citep{cheriefabdellatif2019generalization} to update it online. For $j > 1$, at readout time $t_j$,  we evaluate the forecaster at the same query $x$:
\[
\eta_{j-1} &:= \mathsf{h}(C_{t_j}, x), \\
p_{j-1}(y) &:= \exp\left\{ \inner{T(y)}{\eta_{j-1}} - A(\eta_{j-1}) \right\},
\]
and draw an auxiliary response,
\[
Y_j\given \gG_{j-1} \sim p_{j-1}, \,\,\, \gG_{j-1} := \gF_{t_j} \vee \sigma(Y_1,\dots, Y_{j-1}).
\]
Importantly, although $\gG_{j-1}$ contains all previous auxiliary responses $Y_{1:j-1}$, these responses are not appended to the context $C_{t_j}$ provided to the forecaster.
Thus the auxiliary responses $Y_j$, unlike those in $Z_i$, are used only by the wrapper, and the continuation $(Z_i)_{i\geq1}$ is the same with or without it. We define
\[
&\nu_{j-1} := \E_{p_{j-1}}[T(Y)], \,\,
\Psi_{j-1} := \Cov_{p_{j-1}}(T(Y)), \\
&\Lambda_{j-1} := \Psi_{j-1}^{-1}, \quad
S_j := T(Y_j) - \nu_{j-1}.
\]
Then, we also have $\E[S_j\given \gG_{j-1}] = 0$. The alignment loss is defined analogously as
\[
\ell_j(y) := -\inner{T(y) - \nu_{j-1}}{\Lambda_{j-1} S_j}.
\]
The corresponding \gls{svb} problem is
\[
\mu_j := \argmin_{\mu\in \gM}\,\, \E_{q_\mu}[\ell_j(Y)] + \gamma_{j-1}^{-1}\KL[q_\mu\Vert q_{{j-1}}],
\]
where $q_{j-1} := q_{\mu_{j-1}}$ and $\gamma_{j-1} > 0$ is a $\gG_{j-1}$-measurable step size. Unlike the initial update regularizing towards $p_0$, the KL term anchors the new wrapper at the previous wrapper $q_{j-1}$. The \gls{svb} problem admits the closed-form natural parameter update,
\[\label{eq:wrapper_param_update}
\lambda_{j} = \lambda_{j-1} + \gamma_{j-1} \Lambda_{j-1} S_j
= \lambda_0 + \sum_{k=0}^{j-1} \gamma_k \Lambda_k S_{k+1}.
\]
Thus, the wrapper parameter $\lambda_j$ accumulates the Fisher-preconditioned scores of the forecaster along the readouts. If $\lambda_j$ leaves the natural parameter space $\gK$, we instead use the projected update of \cref{subsec:proj-update}.

For the step size, we choose the following form,
\[\label{eq:step_size}
\gamma_j := \frac{c}{n + j + 1} \min\left\{1, \sqrt{b_j/\mathrm{tr}(\Lambda_j)}\right\},
\]
where $c > 0$ is a constant and $(b_j)_{j \geq 0}$ satisfies
\[
b_j \uparrow \infty, \quad \sum_{j=0}^\infty \frac{b_j}{(n+j+1)^2} < \infty.
\]
We fix $b_j = \log(e + n + j)$ throughout the paper.

\paragraph{Choice of the scale $c$.}
The constant $c$ sets the overall scale of the wrapper updates, and hence of the resulting uncertainty.
Since neither the continuation nor the auxiliary responses depend on $c$, different scales can be compared without additional forecaster evaluations.
We select $c$ on held-out calibration data (\cref{app:tnp_wrapper,app:calibration_c,app:tabpfn_default}).

\subsection{Projected Updates in the Natural Parameter Space}
\label{subsec:proj-update}
Before discussing the statistical properties of the wrapper, we must account for a basic feasibility issue: the unconstrained update in \cref{eq:wrapper_param_update} does not necessarily preserve the natural parameter space $\gK$. As noted above, this is not an issue for categorical distributions. For Gaussian distributions with unknown mean and variance, however, the updated natural parameter $\lambda_{j}$ may violate the constraints defining $\gK$. In such cases, the wrapper update must be modified to remain within a feasible subset of the natural parameter space.

To this end, let $\gC \subseteq \gK$ be a nonempty closed convex set of feasible parameters such that $\eta_0 \in \gC$. We define the Euclidean projection onto $\gC$ by
\[
\Pi_\gC(\lambda) \coloneq \argmin_{\eta\in\gC}
\Vert \lambda-\eta\Vert,
\quad\lambda \in \R^d.
\]
Since $\gC$ is nonempty, closed, and convex, this projection is uniquely defined and satisfies
$\Pi_\gC(\lambda)=\lambda$ for every $\lambda \in \gC$. Moreover, for every $\lambda \in \R^d$ and $\eta\in\gC$, by the Pythagorean inequality,
\[\label{eq:pythagorean}
\Vert \Pi_\gC(\lambda)-\eta\Vert^2
\leq
\Vert \lambda-\eta\Vert^2.
\]
We then define the projected wrapper update by
\[\label{eq:proj-update}
\bar\lambda_{j}
=
\Pi_\gC\left(
\bar\lambda_{j-1} + \gamma_{j-1} \Lambda_{j-1} S_j
\right), \,\, j \geq 1,
\]
with $\bar\lambda_0 := \eta_0$.

For example, consider a univariate Gaussian wrapper
\[\label{eq:gaussian-proj-set}
q_\lambda = \mathcal N(h/\kappa,\kappa^{-1}),
\quad
\lambda=(h,-\kappa/2)^\top.
\]
The natural parameter space is $\gK=\R\times(-\infty,0)$.
A simple feasible set is
\[\label{eq:gaussian-proj}
\gC_{\underline\kappa} =
\left\{(h,-\kappa/2)^\top:h\in\R,\;\kappa\geq\underline\kappa\right\},
\quad
\underline\kappa>0.
\]
This set is closed and convex, and its Euclidean projection leaves the linear natural parameter unconstrained and clips only the quadratic natural parameter as
\[
\Pi_{\gC_{\underline\kappa}}
\begin{pmatrix}
h\\
-\kappa/2
\end{pmatrix}
=
\begin{pmatrix}
h\\
-\frac12\max\{\kappa,\underline\kappa\}
\end{pmatrix}.
\]
\Cref{alg:wrapper} summarizes the wrapper for a single query, with the projected update for Gaussian outputs, and \cref{app:tnp_cost} reports its computational cost.

\begin{algorithm*}[t]
\caption{Variational wrapper for a fixed query}
\label{alg:wrapper}
\begin{algorithmic}[1]
\Require forecaster $\fc$ with natural parameter map $\mathsf h$, context $C_0$ with $|C_0|=n$, query $x$, readout times $0=t_1<\dots<t_J$, number of paths $S$, scale $c$, feasible set $\gC$ (for Gaussian outputs)
\For{$s=1,\dots,S$}
    \State $\lambda_0 \gets \mathsf h(C_0,x)$
    \For{$j=1,\dots,J$}
        \State Extend the continuation to $Z_{1:t_j}$ by predictive resampling (\cref{eq:pred_resampling}), giving the context $C_{t_j}$
        \State $\eta_{j-1}\gets \mathsf h(C_{t_j},x)$;\; $\nu_{j-1}\gets\nabla A(\eta_{j-1})$
        \State $\Lambda_{j-1}\gets[\nabla^2 A(\eta_{j-1})]^{-1}$
        \State Draw an auxiliary response $Y_j\sim p_{j-1}$ \textbf{without} appending it to the context
        \State $S_j\gets T(Y_j)-\nu_{j-1}$
        \State $\gamma_{j-1}\gets c\min\{1,\sqrt{b_{j-1}/\mathrm{tr}(\Lambda_{j-1})}\}/(n+j)$ with $b_{j-1}=\log(e+n+j-1)$
        \State $\lambda_j\gets\lambda_{j-1}+\gamma_{j-1}\Lambda_{j-1}S_j$;\; for Gaussian outputs, $\lambda_j\gets\Pi_\gC(\lambda_j)$
    \EndFor
    \State $\lambda^{(s)}\gets\lambda_J$
\EndFor
\State \Return terminal parameters $\{\lambda^{(s)}\}_{s=1}^S$ and the predictive mixture $S^{-1}\sum_{s=1}^{S} q_{\lambda^{(s)}}$
\end{algorithmic}
\end{algorithm*}

\subsection{Theoretical Properties}
\label{subsec:theory}
In this section, we establish several theoretical properties of the wrapper. In summary, the natural parameter sequence $(\lambda_j)_{j\geq 0}$ forms a martingale with respect to the filtration $(\gG_j)_{j\geq 0}$ and converges to a limiting parameter. Although the induced distribution sequence $(q_j)_{j\geq 0}$ is not itself a martingale, it converges to a limiting distribution. For the projected wrapper, the parameter sequence $(\bar\lambda_j)_{j\geq 0}$ no longer forms a martingale, but it still converges to a limiting parameter almost surely, and the corresponding sequence of wrapper distributions converges. All the proofs are given in \cref{app:sec:proofs}.

These guarantees hold for any exponential-family forecaster, coherent or not, since they rely only on the centered auxiliary scores and the predictable step sizes.
They concern the wrapper rather than the forecaster, and do not by themselves imply calibrated uncertainty, which we assess empirically in \cref{sec:experiments}.

\begin{restatable}[Summable step sizes]{lem}{stepsize}
\label{lem:step_size}
Let $(\gamma_j)_{j \geq 0}$ be the step sizes defined in \cref{eq:step_size}. Then
\[
D := \E\bigg[\sum_{j=0}^\infty \gamma_j^2\mathrm{tr}(\Lambda_j)\bgiven \gG_0\bigg] < \infty\,\, \text{ a.s.}
\]
\end{restatable}

The following theorem shows that the natural parameter process $(\lambda_j)_{j\geq 0}$ of the wrapper forms a martingale and converges to a limit centered at $\lambda_0$.
\begin{restatable}[Martingale property and centering]{thm}{natmartingale}
\label{thm:natural_parameter_martingale}
For any query $x \in \gX$ and readout times $(t_j)_{j\geq 1}$, the wrapper natural parameter process $(\lambda_j)_{j\geq 0}$ is an $L^2$-bounded martingale with respect to $(\gG_j)_{j\geq 0}$. Consequently, there exists a square-integrable $\lambda_\infty$ such that
$\lambda_j \to \lambda_\infty$ almost surely and in $L^2$, and
$
\E[\lambda_\infty\given\gG_0]
= \lambda_0$.
\end{restatable}
While \cref{thm:natural_parameter_martingale} establishes convergence of the wrapper parameters, it remains to show that the corresponding wrapper distributions also converge. The following theorem shows that, under mild regularity conditions, $(q_j)_{j\geq 0}$ converges in total variation to a limiting distribution $q_\infty$.

\begin{restatable}[Convergence of the predictive distribution]{thm}{distconv}
\label{thm:unconstrained_wrapper_dist_convergence}
Suppose that $\lambda_j \to \lambda_\infty$ almost surely for a query $x \in \gX$ and readout times $(t_j)_{j\geq 1}$. Assume further that the natural parameter space $\gK$ is open and that $\lambda_j,\lambda_\infty \in \gK$ almost surely for all $j\geq 0$. Let $Q_j$ denote the distribution with density $q_j=q_{\lambda_j}$ with respect to $\rho$, and let $Q_\infty$ be defined similarly. Then
$D_{\mathrm{TV}}(Q_j,Q_\infty)\to 0$ almost surely.
\end{restatable}

Note that, unlike the parameter process $(\lambda_j)_{j\geq 0}$, the distribution sequence $(Q_j)_{j\geq 0}$ is generally not unbiased in the sense that it need not satisfy
$\E[Q_\infty(A)\given\gG_0] = \int_A p_0(y)\rho(\dee y)$ for every measurable $A$. Hence, although the wrapper parameter is centered around its initial value, the induced limiting distribution may be systematically biased relative to the initial predictive distribution $p_0$. However, as pointed out by \citet{battiston2025bayesian} in the context of almost conditionally identically distributed (a.c.i.d.) predictives, such unbiasedness is a consequence of the martingale property of the predictive sequence rather than being required for predictive resampling.

\paragraph{Centering is not predictive coherence.}
Predictive coherence requires $\E[P_{i+1}(A)\given\gF_i]=P_i(A)$ for the predictive sequence itself, whereas stability requires only convergence.
Our guarantees lie in between. The wrapper parameter is a convergent martingale centered at $\lambda_0$ (\cref{thm:natural_parameter_martingale}), which convergence alone would not ensure, while $Q_j$ converges (\cref{thm:unconstrained_wrapper_dist_convergence}) but need not be unbiased, so predictive coherence is not recovered in general.
This centered limit parallels martingale posteriors over $\theta(P_\infty)$ or a parametric $\theta_\infty$~\citep{fong2023martingale,fong2026asymptotics}.

\paragraph{The limiting parameter law.}
The unprojected wrapper induces a query-specific limiting parameter law,
\[\label{eq:wrapper_limit_law}
\begin{aligned}
\Pi_\infty^{\mathrm W}(\cdot\given\gG_0)
&:=
\gL\Bigl(\lambda_0+\sum_{j\geq0}\gamma_j\Lambda_jS_{j+1}\bgiven\gG_0\Bigr)\\
&=
\gL(\lambda_\infty\given\gG_0).
\end{aligned}
\]
Here $Q_\infty$ is a pathwise predictive distribution, whereas $\Pi_\infty^{\mathrm W}$ is the law of the predictive parameter across continuations, which we use to quantify uncertainty at the query.

For the projected wrapper, the process $(\bar\lambda_j)_{j \geq 0}$ is not a martingale. Yet, we can show that it converges to a limiting random parameter, and the deviation between the current parameter $\eta_0$ and the limit $\bar\lambda_\infty$ is under control. The following theorem shows this.

\begin{restatable}[Convergence of the projected wrapper]{thm}{projparamconv}
\label{thm:projparamconv}
The projected wrapper natural parameter process $(\bar\lambda_j)_{j\geq 0}$ converges almost surely to a $\gC$-valued random variable $\bar\lambda_\infty$ such that
\[
\E[\Vert \bar\lambda_\infty - \lambda_0 \Vert^2 \given \gG_0]
\leq D \quad \text{a.s.}
\]
\end{restatable}
Since $\bar\lambda_j, \bar\lambda_\infty\in\gC\subseteq\gK$, the proof of \cref{thm:unconstrained_wrapper_dist_convergence} also shows that the projected wrapper distributions converge to $\bar Q_\infty$ in total variation almost surely.

In practice, the wrapper is run for a finite number $J$ of readouts. The following proposition bounds the remaining error, for both the unprojected and the projected wrapper.
\begin{restatable}[Finite-rollout error]{prop}{finiterollout}
\label{prop:finite_rollout}
For every $J\geq0$, almost surely,
\[
\begin{aligned}
\E\bigl[\Vert\lambda_\infty-\lambda_J\Vert^2\given\gG_J\bigr]
&\leq
c^2\,\frac{\log(n+J)+2}{n+J},\\
\E\bigl[\Vert\bar\lambda_\infty-\bar\lambda_J\Vert^2\given\gG_J\bigr]
&\leq
c^2\,\frac{\log(n+J)+2}{n+J}.
\end{aligned}
\]
Consequently, with $\Pi_J^{\mathrm W}(\cdot\given\gG_0):=\gL(\lambda_J\given\gG_0)$,
\[
W_2\bigl(\Pi_J^{\mathrm W},\Pi_\infty^{\mathrm W}\bigr)
\leq
c\,\sqrt{\frac{\log(n+J)+2}{n+J}}
\quad\text{a.s.}
\]
\end{restatable}
The terminal dispersion reported after $J$ readouts is therefore a finite-horizon quantity whose $W_2$ distance to the limiting law is $O(\sqrt{\log(n+J)/(n+J)})$.

Since $\Pi_\infty^{\mathrm W}$ has conditional mean $\lambda_0$ by \cref{thm:natural_parameter_martingale}, for any $\gG_0$-measurable target natural parameter $\lambda^\star$, martingale centering gives the decomposition
\[\label{eq:bias_variance}
\begin{aligned}
\E\bigl[\Vert\lambda_\infty-\lambda^\star\Vert^2\given\gG_0\bigr]
&=
\Vert\lambda_0-\lambda^\star\Vert^2\\
&\quad+
\E\bigl[\Vert\lambda_\infty-\lambda_0\Vert^2\given\gG_0\bigr],
\end{aligned}
\]
where the second term is at most $c^2(\log n+2)/n$ by \cref{prop:finite_rollout} with $J=0$.
Thus the wrapper preserves the forecaster's current estimate as the center and controls the spread around it. It does not correct the error $\lambda_0-\lambda^\star$ of the forecaster's initial prediction, nor do we claim target accuracy or unbiasedness at the predictive level.

We now study the asymptotic behavior of the wrapper parameters with respect to the initial context size $n = |C_0|$. To make the dependence on $n$ explicit, we write $\lambda_{n,j}$, and analogously for other $j$-indexed quantities. The following result establishes a martingale CLT for the unprojected wrapper under two additional assumptions on its normalized increments.

\begin{restatable}[Martingale central limit theorem]{thm}{clt}
\label{thm:wrapper_clt}
Fix a query $x \in \gX$ and readout times $(t_j)_{j \geq 1}$.
Assume that there exist $\delta > 0$ and $M < \infty$ such that for all $n\geq 1$ and $j \geq 0$,
\[\label{assm:moment}
\E\left[
\left\| \Psi_{n,j}^{-1/2}S_{n,j+1}\right\|^{2+\delta}\bgiven \gG_{n,j}
\right] \leq M \quad\text{ a.s.}
\]
Define
\[\label{eq:r_n}
r_n^2 = \sum_{j=0}^\infty \frac{c^2}{(n+j+1)^2} \asymp \frac{c^2}{n}.
\]
Assume further that there exists a positive semidefinite $\Sigma$ such that
\[\label{assm:vs}
\frac{1}{r_n^2}\sum_{j=0}^\infty \gamma_{n,j}^2\Lambda_{n,j}
\xrightarrow{P}\Sigma,
\]
as $n \to \infty$.
Then, as $n \to \infty$,
\[
r_n^{-1}(\lambda_{n,\infty} - \lambda_{n,0}) \xrightarrow{d} \gN(0, \Sigma).
\]
\end{restatable}

\section{Experiments}
\label{sec:experiments}
\subsection{Protocol}
We evaluate our framework on three frozen forecasters: TNPs for Gaussian regression (\cref{subsec:tnp_experiments}), TabPFN for categorical prediction (\cref{subsec:tabpfn_experiments}), and the black-box decision model Jev (\cref{subsec:jev_experiments}). In all settings, we consider two common baselines. \texttt{raw} directly uses the frozen forecaster, while \texttt{resample} performs predictive resampling as in \cref{eq:pred_resampling} without modification.
For methods based on predictive resampling, given a query $x$, we generate $S$ trajectories of $H$ continuation steps and evaluate their terminal predictive distributions.

We evaluate the methods along three aspects:
(i) Drift: whether the predictive distributions, or the parameters defining them, stay centered at the initial prediction along the continuation.
(ii) Prediction quality: whether the method preserves the predictive performance of the frozen forecaster.
(iii) Uncertainty calibration: whether the uncertainty estimates produced by each method provide appropriate frequentist coverage of the true quantity of interest. See \cref{app:coverage} for details.
Prediction quality is measured by proper scoring rules, whereas uncertainty calibration concerns regions for the query-specific predictive parameter, which \texttt{raw} does not provide and predictive scores alone cannot assess (\cref{prop:pred_nonident}).

\subsection{Gaussian Regression with Transformer Neural Processes}
\label{subsec:tnp_experiments}
We use the diagonal-covariance Transformer Neural Process (TNP-D) as the frozen forecaster, whose predictive distribution at a query is Gaussian, $p_{j-1}=\gN(\mu_{j-1},\sigma^2_{j-1})$. We instantiate the corresponding Gaussian wrapper as $q_{j-1}=\gN(m_{j-1},\kappa_{j-1}^{-1})$, with natural parameter $\lambda_{j-1}=(h_{j-1},-\kappa_{j-1}/2)^\top$, where $h_{j-1}=\kappa_{j-1}m_{j-1}$. At the $j$-th update, we draw
\[
Y_j=\mu_{j-1}+\sigma_{j-1}\xi_j,
\quad
\xi_j\sim\gN(0,1),
\]
and apply the projected update described in \cref{subsec:proj-update} with the Gaussian feasible set in \cref{eq:gaussian-proj}. %

We evaluate on
\gls{gp} regression and MNIST~\citep{lecun1998gradient} image completion. The tasks, models, and training are described in \cref{subsec:tnp_model}. %
As baselines, in addition to the two methods described above, we also compare against separately trained attention-based neural processes that explicitly model latent or epistemic uncertainty: ANP~\citep{kim2019attentive} with a latent variable, BANP~\citep{lee2020bootstrapping} with bootstrap-based uncertainty, and MPANP~\citep{lee2023martingale} with a martingale posterior.

\begin{figure}[t]
    \centering
    \includegraphics[width=\onecolumnwidth{0.6\linewidth}]{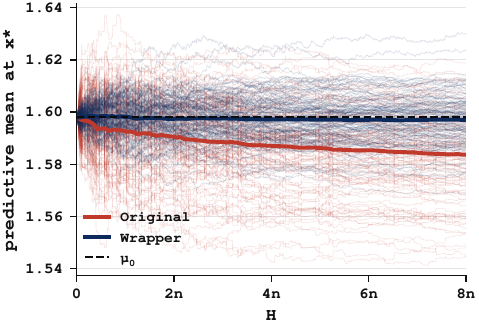}
    \caption{
    Predictive-mean trajectories at a fixed query on RBF GP regression, up to $H=8n$.
    Thin curves are trajectories, thick curves their averages, and the dashed line marks $\mu_0$.
    ``Original'' denotes \texttt{resample}.
    }
    \label{fig:tnp_stability}
\end{figure}

\paragraph{Drift.}
On RBF GP regression, Wrapper remains centered near the initial predictive mean $\mu_0$ along the continuation, while \texttt{resample} gradually moves away (\cref{fig:tnp_stability}).
Following the martingale posterior construction of \citet{fong2023martingale}, coherent predictive resampling should preserve the current estimate in conditional expectation, consistent with the behavior of Wrapper over the evaluated horizon.

\begin{table*}[t]
\centering
\caption{
Observation-level predictive performance at $n=64$ and horizon $H=n$ (lower is better).
Entries are mean $\pm$ standard deviation over four independently trained seeds; displayed zero standard deviations are below the printed precision.
Bold and underlined values denote the best and second-best means, respectively, among methods other than \texttt{raw}.
}
\label{tab:main:tnp_predictive}
\scriptsize
\setlength{\tabcolsep}{2.5pt}
\renewcommand{\arraystretch}{1.05}
\resizebox{\textwidth}{!}{
\begin{tabular}{lcccc|cccc}
\toprule
& \multicolumn{4}{c}{GP Regression}
& \multicolumn{4}{c}{MNIST Completion} \\
\cmidrule(lr){2-5}
\cmidrule(lr){6-9}
& \multicolumn{2}{c}{RBF}
& \multicolumn{2}{c}{Matérn-$5/2$}
& \multicolumn{2}{c}{Random}
& \multicolumn{2}{c}{Block} \\
\cmidrule(lr){2-3}
\cmidrule(lr){4-5}
\cmidrule(lr){6-7}
\cmidrule(lr){8-9}
Method
& CRPS & NLL
& CRPS & NLL
& CRPS & NLL
& CRPS & NLL \\
\midrule
\texttt{raw} & 0.0667${}\pm{}$0.0001 & $-$0.725${}\pm{}$0.001 & 0.0754${}\pm{}$0.0000 & $-$0.629${}\pm{}$0.000 & 0.0558${}\pm{}$0.0001 & $-$0.989${}\pm{}$0.001 & 0.1328${}\pm{}$0.0008 & $-$0.246${}\pm{}$0.005 \\
\midrule
\texttt{resample} & \textbf{0.0666${}\pm{}$0.0000} & \textbf{$-$0.726${}\pm{}$0.000} & \textbf{0.0755${}\pm{}$0.0001} & \textbf{$-$0.628${}\pm{}$0.000} & 0.1142${}\pm{}$0.0517 & $-$0.510${}\pm{}$0.450 & 0.2015${}\pm{}$0.0399 & 0.131${}\pm{}$0.342 \\
ANP & 0.0698${}\pm{}$0.0001 & $-$0.671${}\pm{}$0.002 & 0.0791${}\pm{}$0.0003 & $-$0.570${}\pm{}$0.004 & 0.0673${}\pm{}$0.0005 & $-$0.953${}\pm{}$0.006 & 0.1449${}\pm{}$0.0008 & \underline{$-$0.324${}\pm{}$0.016} \\
BANP & 0.0696${}\pm{}$0.0001 & $-$0.679${}\pm{}$0.003 & \underline{0.0779${}\pm{}$0.0002} & $-$0.588${}\pm{}$0.002 & 0.0670${}\pm{}$0.0006 & \textbf{$-$1.006${}\pm{}$0.003} & 0.1477${}\pm{}$0.0010 & \textbf{$-$0.478${}\pm{}$0.012} \\
MPANP & 0.0702${}\pm{}$0.0002 & $-$0.668${}\pm{}$0.003 & 0.0791${}\pm{}$0.0004 & $-$0.567${}\pm{}$0.005 & \underline{0.0645${}\pm{}$0.0002} & $-$0.957${}\pm{}$0.002 & \underline{0.1430${}\pm{}$0.0010} & $-$0.271${}\pm{}$0.014 \\
\midrule
Wrapper & \underline{0.0674${}\pm{}$0.0001} & \underline{$-$0.715${}\pm{}$0.002} & 0.0781${}\pm{}$0.0001 & \underline{$-$0.605${}\pm{}$0.000} & \textbf{0.0574${}\pm{}$0.0003} & \underline{$-$0.969${}\pm{}$0.013} & \textbf{0.1380${}\pm{}$0.0008} & $-$0.184${}\pm{}$0.015 \\
\bottomrule
\end{tabular}}
\end{table*}

\paragraph{Prediction quality.}
We next evaluate whether Wrapper preserves the observation-level predictive quality of the frozen TNP.
For \texttt{resample} and Wrapper, we evaluate the terminal mixture
\[\label{eq:gaussian-mixture}
\widehat q_H
=
\frac{1}{S}\sum_{s=1}^{S} q_H^{(s)}.
\]
We report \gls{crps}~\citep{matheson1976scoring} and \gls{nll}, with lower values indicating better predictive performance for both metrics.
\Cref{tab:main:tnp_predictive} shows that Wrapper largely preserves the predictive quality of \texttt{raw}, ranking first or second among the remaining methods in six of the eight reported metrics, indicating more robust predictive performance across task families.
On MNIST completion, \texttt{resample} degrades markedly, whereas Wrapper stays close to \texttt{raw}.
Paired intervals and further settings are in \cref{app:tnp_predictive}.

\begin{table*}[t]
\centering
\caption{
Repeated-context $95\%$ coverage of the latent function value $f(x)$ by regions for the predictive mean at horizon $H=n$ (16 latent functions per setting).
Each entry reports coverage followed by the mean Mahalanobis-region size.
}
\label{tab:main:tnp_coverage}
\scriptsize
\setlength{\tabcolsep}{10pt}
\renewcommand{\arraystretch}{1.0}
\resizebox{\textwidth}{!}{
\begin{tabular}{lccc|ccc}
\toprule
& \multicolumn{3}{c}{RBF}
& \multicolumn{3}{c}{Matérn-$5/2$} \\
\cmidrule(lr){2-4}
\cmidrule(lr){5-7}
Method & $n=64$ & $n=128$ & $n=256$ & $n=64$ & $n=128$ & $n=256$ \\
\midrule
\texttt{GP-Cont} & 0.813 / 0.083 & 0.814 / 0.053 & 0.819 / 0.037 & 0.760 / 0.119 & 0.771 / 0.073 & 0.787 / 0.050 \\
\texttt{GP-Root} & 0.954 / 0.115 & 0.955 / 0.075 & 0.948 / 0.053 & 0.948 / 0.168 & 0.943 / 0.107 & 0.951 / 0.075 \\
\midrule
\texttt{resample} & 0.809 / 0.085 & 0.808 / 0.053 & 0.804 / 0.037 & 0.761 / 0.120 & 0.768 / 0.073 & 0.778 / 0.050 \\
ANP & 0.467 / 0.049 & 0.369 / 0.026 & 0.270 / 0.015 & 0.387 / 0.054 & 0.292 / 0.026 & 0.202 / 0.014 \\
BANP & 0.350 / 0.033 & 0.373 / 0.027 & 0.392 / 0.024 & 0.259 / 0.030 & 0.293 / 0.026 & 0.340 / 0.025 \\
MPANP & 0.332 / 0.030 & 0.270 / 0.018 & 0.182 / 0.010 & 0.260 / 0.030 & 0.213 / 0.018 & 0.158 / 0.011 \\
\midrule
Wrapper & 0.798 / 0.112 & 0.890 / 0.074 & 0.908 / 0.056 & 0.768 / 0.227 & 0.826 / 0.112 & 0.814 / 0.063 \\
\bottomrule
\end{tabular}}
\end{table*}

\begin{table}[t]
\centering
\caption{
GP regression on $3{,}072$ fresh independent contexts per setting ($H=n$, four trained seeds, $256$ paths per context).
Entries are $95\%$ coverage of $f(x)$ $\pm$ seed standard deviation. The bottom rows give the paired difference (Wrapper $-$ \texttt{resample}) with a context-level 95\% interval.
}
\label{tab:main:tnp_indep}
\footnotesize
\setlength{\tabcolsep}{3pt}
\renewcommand{\arraystretch}{1.05}
\begin{adjustbox}{max width=\linewidth}
\begin{tabular}{lcccc}
\toprule
& \multicolumn{2}{c}{RBF} & \multicolumn{2}{c}{Matérn-$5/2$} \\
\cmidrule(lr){2-3}\cmidrule(lr){4-5}
Method & $n=128$ & $n=256$ & $n=128$ & $n=256$ \\
\midrule
\texttt{resample} & 0.819${}\pm{}$0.002 & 0.810${}\pm{}$0.005 & 0.796${}\pm{}$0.002 & 0.799${}\pm{}$0.004 \\
Wrapper & \textbf{0.871${}\pm{}$0.002} & \textbf{0.890${}\pm{}$0.002} & \textbf{0.863${}\pm{}$0.005} & \textbf{0.850${}\pm{}$0.003} \\
\midrule
Difference & $+$0.052 & $+$0.080 & $+$0.067 & $+$0.052 \\
95\% CI & [0.040,\,0.064] & [0.068,\,0.093] & [0.055,\,0.079] & [0.039,\,0.064] \\
\bottomrule
\end{tabular}
\end{adjustbox}
\end{table}

\paragraph{Uncertainty calibration.}
Following the protocol in \cref{app:coverage}, we evaluate whether uncertainty in the predictive mean induced by predictive resampling yields appropriate frequentist coverage.
On synthetic GP tasks, the latent regression function is known, so for a fixed latent function $f$ and query $x$, the true quantity of interest is $f(x)$.
We therefore construct a $95\%$ Mahalanobis region from the terminal predictive-mean samples for each repeated context and evaluate whether it contains $f(x)$.
We additionally report two exact GP references: \texttt{GP-Root} gives the posterior uncertainty in $f(x)$ at the observed context, whereas \texttt{GP-Cont} gives the finite-horizon uncertainty in the GP posterior mean after $H$ additional observations.

\Cref{tab:main:tnp_coverage} shows substantial undercoverage for the learned neural process baselines, whereas Wrapper attains markedly higher coverage across both GP families.
Wrapper also improves over \texttt{resample} in five of the six settings, moving coverage closer to the nominal $95\%$ level.
On $3{,}072$ independent contexts, Wrapper improves coverage over \texttt{resample} by $5.2$--$8.0$ points, with all paired intervals excluding zero (\cref{tab:main:tnp_indep}).
See \cref{sec:tnp_experiments} for additional details.

\paragraph{Robustness to continuation drift.}
Predictive resampling with the T\gls{np} drifts only mildly at the horizons considered above. To isolate the situation that motivates the wrapper, we use a conjugate Gaussian oracle in which the exact posterior is available and the continuation is generated by a predictive rule whose mean drifts away from the posterior predictive (\cref{app:gauss_oracle}).
We draw $\theta\sim\gN(0,1)$ and $y_i\mid\theta\sim\gN(\theta,1)$ with $n=H=64$ and $256$ trajectories per context, and the drifting rule moves the predictive mean by two posterior standard deviations over the horizon.
With the scale fixed on separate calibration contexts, nominal $95\%$ regions cover $\theta$ in $10.9\%$ of $10{,}000$ contexts for \texttt{resample}, whose regions are centered at the drifted estimate, but in $94.6\%$ for the projected Wrapper, close to the $94.9\%$ of the exact posterior.

\begin{table}[t]
\centering
\caption{
Bayesian optimization over 100 paired trials per benchmark.
Entries report mean final simple regret $r_{50}$ and mean regret-curve area (Area), where lower is better.
Bold and underlined values denote the best and second-best results, excluding the GP reference.
}
\label{tab:tnp_bo}
\label{tab:main:tnp_bo}
\footnotesize
\setlength{\tabcolsep}{12pt}
\renewcommand{\arraystretch}{1.05}
\begin{adjustbox}{max width=\linewidth}
\begin{tabular}{lcc|cc}
\toprule
& \multicolumn{2}{c}{Forrester} & \multicolumn{2}{c}{Gramacy--Lee} \\
\cmidrule(lr){2-3}\cmidrule(lr){4-5}
Method & $r_{50}$ & Area & $r_{50}$ & Area \\
\midrule
GP & 0.00030 & 1.695 & 0.00014 & 3.047 \\
\texttt{random} & 0.06305 & 14.774 & 0.09878 & 9.201 \\
\midrule
\texttt{raw} & 0.00128 & 5.300 & \underline{0.05611} & 7.584 \\
\texttt{resample} & \textbf{0.00030} & 3.195 & 0.05685 & \textbf{6.765} \\
ANP & 0.05120 & 8.617 & 0.06750 & 7.817 \\
BANP & \underline{0.00035} & \underline{3.145} & 0.06882 & 7.949 \\
MPANP & 0.00042 & 3.212 & 0.07420 & 7.586 \\
\midrule
Wrapper & 0.00445 & \textbf{2.434} & \textbf{0.04178} & \underline{7.005} \\
\bottomrule
\end{tabular}
\end{adjustbox}
\end{table}

\paragraph{Downstream decision utility.}
We additionally evaluate Wrapper in Bayesian optimization on the Forrester~\citep{forrester2008engineering} and Gramacy--Lee~\citep{gramacy2012cases} benchmarks, using 50 Expected Improvement (EI) acquisitions from 10 initial observations.
For Wrapper, EI is evaluated under the terminal Gaussian mixture, incorporating both across-trajectory variation and within-component predictive variance.
Across 100 paired trials, Wrapper achieves the lowest Area on Forrester and the lowest final regret on Gramacy--Lee among neural forecasters (\cref{tab:main:tnp_bo}).
The GP and \texttt{random} rows are non-neural references.

\subsection{Categorical Prediction with TabPFN}
\label{subsec:tabpfn_experiments}
\begin{table*}[t]
\centering
\caption{
Predictive performance on synthetic tasks using the fine-tuned TabPFN-3.5.
Bold and underlined values denote the best and second-best results, respectively, among methods other than \texttt{raw}.
}
\label{tab:main:tabpfn_predictive}
\scriptsize
\setlength{\tabcolsep}{4pt}
\renewcommand{\arraystretch}{1.05}
\resizebox{\textwidth}{!}{
\begin{tabular}{lccc|ccc|ccc|ccc}
\toprule
& \multicolumn{3}{c}{\texttt{raw}}
& \multicolumn{3}{c}{\texttt{resample}}
& \multicolumn{3}{c}{TabMGP}
& \multicolumn{3}{c}{Wrapper} \\
\cmidrule(lr){2-4}
\cmidrule(lr){5-7}
\cmidrule(lr){8-10}
\cmidrule(lr){11-13}
Dataset
& Acc. & NLL & KL
& Acc. & NLL & KL
& Acc. & NLL & KL
& Acc. & NLL & KL \\
\midrule
Mixture-CDF ($K=2$) & 0.810 & 0.476 & 0.077 & 0.780 & \textbf{0.478} & \underline{0.082} & \textbf{0.810} & \underline{0.480} & \textbf{0.078} & \underline{0.800} & 0.484 & 0.101 \\
Logistic ($K=2$) & 0.750 & 0.464 & 0.072 & \textbf{0.750} & \textbf{0.443} & \textbf{0.058} & \underline{0.740} & \underline{0.457} & \underline{0.068} & \textbf{0.750} & 0.484 & 0.086 \\
Axis bins & 0.460 & 1.716 & 0.078 & \underline{0.280} & \underline{1.934} & \underline{0.309} & 0.180 & 2.062 & 0.453 & \textbf{0.450} & \textbf{1.745} & \textbf{0.108} \\
Coordinate argmax & 0.290 & 1.899 & 0.254 & 0.210 & \underline{1.930} & \underline{0.308} & \underline{0.230} & 1.981 & 0.347 & \textbf{0.310} & \textbf{1.916} & \textbf{0.282} \\
Disjoint boxes & 0.410 & 1.839 & 0.004 & \textbf{0.410} & \textbf{1.828} & \underline{0.029} & \underline{0.170} & 2.131 & 0.418 & \textbf{0.410} & \underline{1.845} & \textbf{0.018} \\
Linear argmax & 0.320 & 1.869 & 0.199 & \underline{0.200} & \underline{2.005} & \underline{0.326} & 0.180 & 2.068 & 0.387 & \textbf{0.320} & \textbf{1.878} & \textbf{0.208} \\
One-hot copy & 0.410 & 1.838 & 0.004 & \textbf{0.410} & \underline{1.846} & \textbf{0.000} & \textbf{0.410} & 1.893 & 0.012 & \textbf{0.410} & \textbf{1.839} & \underline{0.006} \\
Softmax & 0.360 & 1.790 & 0.122 & \textbf{0.350} & \underline{1.791} & \underline{0.115} & \textbf{0.350} & \textbf{1.783} & \textbf{0.114} & \underline{0.340} & 1.827 & 0.139 \\
\bottomrule
\end{tabular}}
\end{table*}
We implement the categorical wrapper on a TabPFN-3.5 classifier~\citep{jager2026tabpfn}.
We evaluate on synthetic classification tasks whose true conditional distributions $q^\star$ are known (\cref{tab:datasets} in \cref{app:pfn_model}).
In addition to the \texttt{raw} and \texttt{resample} baselines, we compare against TabMGP~\citep{ng2026tabmgp}.
Since TabMGP constructs uncertainty over a population-level parameter $\theta$, we map each sampled parameter $\theta^{(s)}$ back to a query-specific predictive distribution at $x$.
For the multinomial logistic regression readout used here, we define $q_H^{(s)}$ as the categorical distribution induced by the logits $x^\top\theta^{(s)}$.

One notable observation is that the pretrained TabPFN often predicts the argmax class accurately, while its full predictive probability vector can be poorly calibrated to the ground-truth conditional distribution $q^\star$.
As shown in \cref{app:pfn_model}, the uncertainty regions induced by the original TabPFN are severely miscalibrated on synthetic tasks, making uncertainty comparisons difficult to interpret.
We therefore fine-tune TabPFN on the synthetic training distribution before running the experiments in this section.
All methods use the same frozen forecaster, and the wrapper itself requires no training.
The fine-tuned forecaster retains similar classification accuracy while improving alignment with $q^\star$; see \cref{app:pfn_model} for diagnostics and fine-tuning details.
Without fine-tuning, Wrapper still raises the coverage on One-hot copy from $47.8\%$ for \texttt{resample} to $97.0\%$, which shows that fine-tuning is not a prerequisite for the wrapper itself (\cref{app:tabpfn_default}).

\begin{figure}[t]
    \centering
    \includegraphics[width=\onecolumnwidth{0.55\linewidth}]{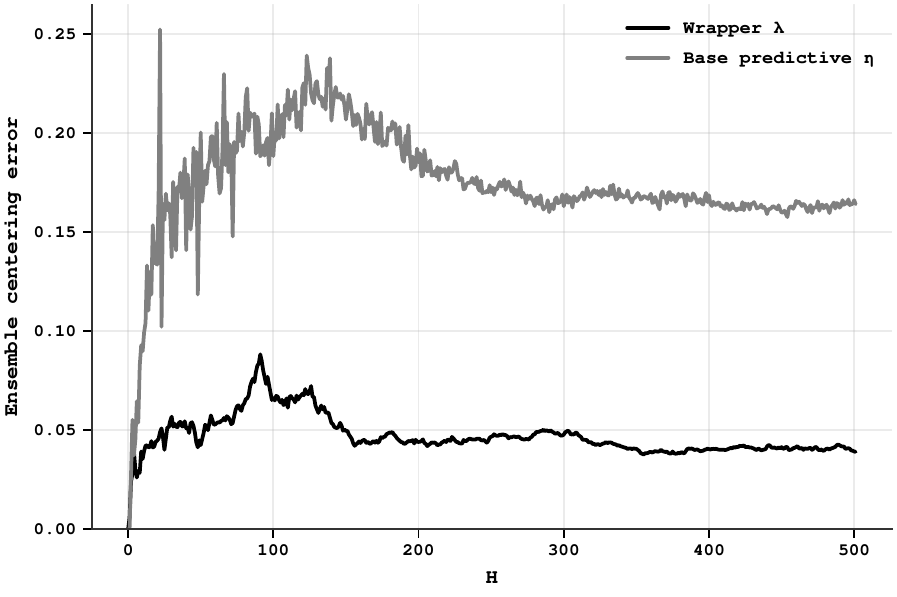}
    \caption{
    Ensemble-centering error over the predictive continuation.
    Wrapper remains substantially better centered than \texttt{resample} over the evaluated horizon.
    ``Base predictive $\eta$'' denotes \texttt{resample}.
    }
    \label{fig:tabpfn_stability}
\end{figure}

\paragraph{Drift.}
\Cref{fig:tabpfn_stability} compares the ensemble-centering error, i.e., the displacement of the ensemble mean from its initial natural parameter, showing that Wrapper remains better centered and stabilizes at a markedly smaller displacement along the continuation.
Under the martingale posterior construction, coherent predictive resampling is centered in conditional expectation, and the much smaller centering error of Wrapper is more consistent with this behavior.

\begin{table}[t]
\centering
\caption{
Coverage $/$ RMS region radius of nominal $95\%$ joint Mahalanobis regions for the categorical natural parameter, with the fine-tuned TabPFN-3.5 on one initial context per task.
Bold and underlined entries denote the smallest and second-smallest regions with coverage of at least $0.94$.
}
\label{tab:main:tabpfn_coverage}
\small
\setlength{\tabcolsep}{3pt}
\renewcommand{\arraystretch}{1.0}

\begin{adjustbox}{max width=\linewidth}
\begin{tabular}{lccc}
\toprule
Dataset & Wrapper & \texttt{resample} & TabMGP \\
\midrule
Mixture-CDF ($K=2$) & 0.890 / 3.702 & 0.760 / 1.851 & 0.880 / 2.947 \\
Logistic ($K=2$) & \underline{1.000 / 3.486} & 0.850 / 1.743 & \textbf{1.000 / 2.802} \\
Axis bins & \textbf{1.000 / 4.581} & 0.810 / 2.290 & 0.800 / 4.339 \\
Coordinate argmax & \textbf{0.960 / 4.580} & 0.690 / 2.290 & 0.930 / 4.657 \\
Disjoint boxes & \underline{1.000 / 2.999} & \textbf{1.000 / 1.500} & 0.670 / 3.594 \\
Linear argmax & \textbf{0.960 / 4.402} & 0.630 / 2.201 & 0.890 / 4.505 \\
One-hot copy & \underline{0.990 / 2.838} & \textbf{1.000 / 1.419} & 1.000 / 4.128 \\
Softmax & \textbf{0.990 / 4.721} & 0.610 / 2.360 & 0.830 / 2.959 \\
\bottomrule
\end{tabular}
\end{adjustbox}
\end{table}

\begin{table}[t]
\centering
\caption{
Coverage of nominal $95\%$ regions on $100$ independent initial contexts per task with the fine-tuned TabPFN-3.5, with the scale fixed on $30$ separate calibration contexts.
The last column gives the paired difference (Wrapper $-$ \texttt{resample}) with a context-level $95\%$ confidence interval.
}
\label{tab:main:tabpfn_indep}
\small
\setlength{\tabcolsep}{8pt}
\renewcommand{\arraystretch}{1.05}
\begin{adjustbox}{max width=\linewidth}
\begin{tabular}{lccc}
\toprule
Dataset & \texttt{resample} & Wrapper & Difference [95\% CI] \\
\midrule
Axis bins & 0.546 & \textbf{0.934} & $+$0.388 [$+$0.341,\,$+$0.436] \\
Coordinate argmax & 0.635 & \textbf{0.952} & $+$0.317 [$+$0.291,\,$+$0.344] \\
Linear argmax & 0.491 & \textbf{0.953} & $+$0.462 [$+$0.431,\,$+$0.493] \\
Mixture-CDF & 0.755 & \textbf{0.895} & $+$0.141 [$+$0.127,\,$+$0.154] \\
\bottomrule
\end{tabular}
\end{adjustbox}
\end{table}

\begin{table*}[t]
\centering
\caption{
Black-box Jev on controlled tasks (top) and ProbabilityBench generator worlds (bottom).
Shift: percentage of queries whose ensemble mean of terminal natural parameters differs significantly from the initial one at level $0.05$ (about $5\%$ if centered).
NLL: negative log-likelihood on held-out outcomes.
Score: CRPS of the law of the predictive parameter against $p^\star$ (energy score for the four-level choice).
Lower is better, and bold marks the best value in each row group.
}
\label{tab:main:jev}
\small
\setlength{\tabcolsep}{11pt}
\renewcommand{\arraystretch}{1.1}
\resizebox{\textwidth}{!}{
\begin{tabular}{lcc|ccc|ccc}
\toprule
& \multicolumn{2}{c}{Shift (\%)} & \multicolumn{3}{c}{NLL} & \multicolumn{3}{c}{Score} \\
\cmidrule(lr){2-3}\cmidrule(lr){4-6}\cmidrule(lr){7-9}
Task & \texttt{resample} & Wrapper & \texttt{raw} & \texttt{resample} & Wrapper & \texttt{raw} & \texttt{resample} & Wrapper \\
\midrule
Binary defect & 57.0 & \textbf{6.0} & 0.645 & \textbf{0.637} & 0.638 & 0.1158 & 0.0861 & \textbf{0.0847} \\
Binary logistic & 65.7 & \textbf{4.4} & 0.577 & 0.573 & \textbf{0.571} & 0.1067 & 0.0821 & \textbf{0.0790} \\
Four-level, choice & 99.5 & \textbf{12.8} & 1.703 & 1.826 & \textbf{1.399} & 0.3635 & 0.3600 & \textbf{0.2490} \\
Four-level, score & 99.5 & \textbf{9.8} & 1.705 & 1.887 & \textbf{1.395} & 0.4581 & 0.4680 & \textbf{0.2866} \\
\midrule
Paper review & 81.0 & \textbf{6.0} & \textbf{0.387} & 0.422 & 0.429 & 0.1985 & 0.1712 & \textbf{0.1360} \\
Covert transfer & 65.2 & \textbf{7.0} & 0.716 & 0.708 & \textbf{0.686} & 0.4142 & 0.3347 & \textbf{0.2363} \\
Financial default & 81.4 & \textbf{7.4} & \textbf{0.477} & 0.491 & 0.503 & 0.2327 & 0.2080 & \textbf{0.1589} \\
\bottomrule
\end{tabular}}
\end{table*}

\paragraph{Prediction quality.}
We first evaluate how our framework affects the predictive quality of the fine-tuned TabPFN-3.5 described above.
For \texttt{resample}, Wrapper, and TabMGP, we evaluate the ensemble prediction obtained by averaging their terminal categorical distributions in probability space.
We report classification accuracy and NLL, with KL divergence from the known ground-truth conditional distribution $q^\star$.
\Cref{tab:main:tabpfn_predictive} shows that Wrapper largely preserves the predictive quality of \texttt{raw} across the synthetic tasks, with only modest changes in accuracy, NLL, and KL.
Among the competing methods, Wrapper achieves the best result in 14 of the 24 reported metrics, with particularly strong performance on the multiclass tasks.
On Axis bins, Coordinate argmax, and Linear argmax, \texttt{resample} and TabMGP lose substantial accuracy relative to \texttt{raw}, whereas Wrapper does not.

\paragraph{Uncertainty calibration.}
Following \cref{app:coverage}, we construct $95\%$ Mahalanobis regions jointly over the full $(K-1)$-dimensional categorical natural parameter and compare coverage and region size, measured by the RMS ellipsoid radius, over $100$ queries on a single initial context per task (\cref{tab:main:tabpfn_coverage}).
After fine-tuning, Wrapper attains at least $94\%$ coverage on seven of eight tasks, with the smallest qualifying region in four and the second-smallest in the other three.
We also evaluate $100$ independent initial contexts per task, each with $100$ queries and $100$ continuation paths, with the scale fixed beforehand on $30$ separate calibration contexts.
Wrapper improves coverage over \texttt{resample} on all four evaluated tasks by $14.1$--$46.2$ percentage points, with context-level intervals excluding zero (\cref{tab:main:tabpfn_indep}).
On Axis bins the gain persists across three fine-tuning seeds, and on Linear argmax it is not fully explained by recentering and rescaling \texttt{resample} to a comparable region size. See \cref{app:tabpfn_indep} for details.

\paragraph{Martingale CLT diagnostics.}
We finally examine the finite-sample behavior underlying the martingale CLT in \cref{thm:wrapper_clt} (\cref{app:tabpfn_clt}).
For the moment condition in \cref{assm:moment} with $\delta=1$, the exact conditional third moment shows no sustained growth after an initial transient (\cref{fig:clt_1}).
For the quadratic-variation condition in \cref{assm:vs}, the change of the partial normalized predictable quadratic variation $V_{n,j}=r_n^{-2}\sum_{h<j}\gamma_{n,h}^2\Lambda_{n,h}$ over a fixed lag decreases substantially along the rollout (\cref{fig:clt_2}), a finite-horizon diagnostic rather than a verification of the condition.
Directional projections of the whitened terminal displacement $r_n^{-1}(\lambda_{n,J}-\lambda_{n,0})$ closely follow standard-normal quantiles across context sizes (\cref{fig:clt_3}), consistent with the Gaussian limit in \cref{thm:wrapper_clt}.

\subsection{Categorical Prediction with a Black-Box API}
\label{subsec:jev_experiments}
Because the wrapper only needs the forecaster's predictive distributions, it also applies to models that are reachable solely through an API.
We wrap Jev (\texttt{jev-1.14.0}), a commercial decision model by TypeSafe~\citep{typesafe2026jev} that returns categorical probabilities for questions about a textual state, without access to its weights or logits.
We evaluate on controlled tasks with known outcome probabilities $p^\star$, namely two binary families and a four-level severity task asked as a choice and as an ordinal score, and on three generator worlds of ProbabilityBench~\citep{dai2026probabilitybench} that provide $p^\star$ for each case.
The scale is chosen on separate development tasks, and the setup and full results are given in \cref{app:jev}.

\paragraph{Drift.}
As with the open forecasters, Jev's predictions drift under its own generated observations.
The ensemble mean of \texttt{resample} shifts significantly away from the initial prediction for $57$--$99.5\%$ of queries (\cref{tab:main:jev}).
The shift of Wrapper is significant for only $4.4$--$7.4\%$ on the binary tasks and the generator worlds, close to the $5\%$ expected if centered, and for $9.8$--$12.8\%$ on the four-level tasks.
On real hallucination-detection data from RAGTruth~\citep{niu2024ragtruth}, which has no $p^\star$, the shift is significant for $88$--$89\%$ of queries under \texttt{resample} and $7\%$ under Wrapper (\cref{tab:jev:drift}).

\paragraph{Prediction quality.}
Consistent with its small drift, Wrapper preserves the predictive quality of \texttt{raw} (\cref{tab:main:jev}).
On all four controlled tasks its \gls{nll} is lower than that of \texttt{raw}, whereas \texttt{resample} increases the \gls{nll} on the four-level tasks, where its drift is largest.
On the four-level tasks, Wrapper lowers the \gls{nll} of \texttt{raw} from about $1.70$ to $1.40$ nats.
On the generator worlds, Wrapper stays within $0.05$ nats of \texttt{raw}.

\paragraph{Uncertainty calibration.}
We score the law of the predictive parameter against $p^\star$ with the CRPS, or the energy score for probability vectors~\citep{gneiting2007strictly}.
Wrapper attains a lower score than both \texttt{raw} and \texttt{resample} in every family (\cref{tab:main:jev}), with paired cluster-bootstrap intervals excluding zero, and it also improves on \texttt{resample} recentered at the initial prediction, so the gain is not explained by recentering alone.
On the binary tasks, Wrapper raises the coverage of central $95\%$ intervals from $0.80$ and $0.74$ for \texttt{resample} to $0.88$ and $0.85$.
A scale set by a fixed rule without labels or $p^\star$ still gives a lower CRPS than \texttt{raw} and \texttt{resample} in all three worlds, by $0.060$--$0.128$ and $0.033$--$0.049$.
See \cref{app:jev:results} for details.

\FloatBarrier
\section{Conclusion}
\label{sec:conclusion}

We introduced a variational wrapper for predictive resampling with frozen forecasters.
The wrapper leaves the forecaster and its predictive resampling unchanged, while constructing a query-specific auxiliary distribution through conditionally centered online updates in natural parameter space.
By construction, its natural parameters form a convergent martingale centered at the forecaster's current prediction, its induced distributions converge in total variation under feasibility conditions, and the error of a finite rollout is explicitly bounded, with an asymptotic Gaussian limit under additional conditions.
These guarantees concern the auxiliary parameters and do not establish coherence of the forecaster, so calibration of the resulting uncertainty is assessed empirically.
Across TNP regression, TabPFN classification, and the black-box Jev, the wrapper stays centered at the initial prediction and largely preserves predictive quality, while improving the uncertainty about the query-specific predictive parameter over unmodified predictive resampling.
Because the continuation itself is left unchanged, the wrapper can also be added to existing predictive resampling pipelines without altering the data they generate.
It can further support downstream Bayesian optimization.
These results show that principled uncertainty can be added to pretrained forecasters, even those reachable only through an API, without retraining or modifying their predictive rule.

\paragraph{Limitations.}
Our method assumes regular minimal exponential-family outputs and requires predictive rollouts whose cost grows with the rollout horizon.
The scale $c$ must be selected on held-out data.
Since the wrapper keeps the forecaster's current prediction as the center of its uncertainty, it does not correct errors in that prediction, and its coverage depends on the quality of the initial forecaster.

\bibliographystyle{plainnat}
\bibliography{references}

\clearpage
\appendix
\makeatletter\if@twocolumn\onecolumn\fi\makeatother

\section{Related Work}
\label{app:related_work}

\subsection{Martingale Posteriors and Predictive Resampling}

\citet{fong2023martingale} introduce martingale posteriors, constructing posterior uncertainty over functionals of a limiting imputed population through predictive resampling.
A useful sufficient condition for predictive coherence is that the continuation is conditionally identically distributed (c.i.d.), under which predictive probabilities form martingales under the induced sampling law.
\citet{fong2026asymptotics} study asymptotic properties of parametric martingale posteriors, establishing predictive central limit and Bernstein--von Mises results.
Score-driven martingale recursions are a closely related construction: \citet{holmes2023statistical} build a parametric Bayesian bootstrap from parameter updates driven by the score function, and \citet{cui2025martingale} construct martingale posteriors directly from score functions.
Our contribution is not the use of score increments by itself, but a streaming variational wrapper that turns the frozen forecaster's query-specific predictions into conditionally centered, inverse-Fisher-preconditioned updates.

Our approach does not require the pretrained forecaster's continuation to be c.i.d.
Instead, we leave predictive resampling from the forecaster unchanged and construct an auxiliary natural parameter process along the resulting sequence.
The process is a martingale by construction and converges to a limit centered at its initialization.
Under our assumptions, the corresponding distributions also converge in total variation.
These guarantees concern the wrapper rather than an exact Bayesian interpretation of the base forecaster.

\subsection{Online Variational Inference and Exponential-Family Geometry}

\citet{cheriefabdellatif2019generalization} formulate online variational updates using a linearized expected loss and a KL penalty relative to the previous approximation.
For exponential families, the Legendre duality between natural and mean parameters links KL-regularized updates to natural gradients and mirror descent~\citep{khan2023bayesian}.
Posterior correction provides a complementary perspective by relating the objective to its surrogate~\citep{khan2025knowledge}.
Our wrapper uses this geometry with a centered alignment loss and admits a closed-form online update in natural parameter space.

Recent work combines variational inference with predictive resampling to recover uncertainty beyond a single variational approximation.
\citet{battaglia2026variationalpredictiveresampling} alternate predictive imputation with posterior updates to better capture posterior uncertainty and dependence.
For pretrained forecasters, \citet{nagler2025uncertainty} initialize a martingale posterior from a PFN predictive and continue it through Gaussian-copula updates with convergence guarantees.
\citet{fortini2026uncertainty} establish a predictive CLT for Bayes-filtered transformers to characterize epistemic uncertainty.
Our construction retains predictive resampling from the frozen forecaster, while the martingale property of the wrapper follows from the conditionally centered auxiliary score.

\subsection{Predictive Uncertainty in Neural Processes and TabPFN}

Within neural processes, ANP addresses context underfitting through attention~\citep{kim2019attentive}, while bootstrapping neural processes (BNP) use bootstrapping to represent functional uncertainty~\citep{lee2020bootstrapping}.
TNP casts uncertainty-aware meta-learning as a sequence modeling problem using transformers~\citep{nguyen2022transformer}.
MPNP and its attentive variant, MPANP, instead learn exchangeable joint predictives that generate pseudo-contexts, using the resulting martingale posterior to represent functional uncertainty~\citep{lee2023martingale}.
TabPFN is trained to approximate Bayesian inference on synthetic tabular tasks~\citep{hollmann2023tabpfn}.
TabMGP uses TabPFN predictive resampling to quantify uncertainty in loss-defined parameters~\citep{ng2026tabmgp}.
For classification, it fits a multinomial logistic regression readout to the completed data and evaluates its prediction at the query.

Our method instead constructs uncertainty directly over the predictive distribution at a fixed query.
It wraps a frozen forecaster without retraining and updates an auxiliary process in natural parameter space.
The centered update makes the natural parameter process a martingale with convergence guarantees while retaining predictive resampling from the original forecaster.

\section{Proofs}
\label{app:sec:proofs}
\stepsize*
\begin{proof}
\[
\sum_{j=0}^\infty \gamma_j^2 \mathrm{tr}(\Lambda_j)
= \sum_{j=0}^\infty \frac{c^2}{(n+j+1)^2}\min\left\{ 1, \sqrt{b_j/\mathrm{tr}(\Lambda_j)} \right\}^2
\mathrm{tr}(\Lambda_j) \leq \sum_{j=0}^\infty \frac{c^2b_j}{(n+j+1)^2} < \infty.
\]
Since the right-hand side is deterministic, $D\leq\sum_{j=0}^\infty c^2b_j/(n+j+1)^2<\infty$ almost surely.
\end{proof}

\natmartingale*

\begin{proof}
For each $j\geq 1$, since $\lambda_{j-1}$, $\gamma_{j-1}$, and $\Lambda_{j-1}$ are $\gG_{j-1}$-measurable and $\E[S_j\given \gG_{j-1}] = 0$,
\[
\E[\lambda_{j}\given\gG_{j-1}]
=
\lambda_{j-1} + \gamma_{j-1}\Lambda_{j-1}\E[S_j\given\gG_{j-1}]
=
\lambda_{j-1}.
\]
Hence $(\lambda_j)_{j\geq 0}$ is a martingale with respect to $(\gG_j)_{j\geq 0}$.
Let $\Delta_{j}:=\gamma_{j-1}\Lambda_{j-1} S_j$. Since $\E[\Delta_{j}\given\gG_{j-1}]=0$ and $\Cov(S_j\given\gG_{j-1})=\Psi_{j-1}$,
$\E[\Vert\Delta_{j}\Vert^2\given\gG_{j-1}]=\gamma_{j-1}^2\mathrm{tr}(\Lambda_{j-1})$. The martingale increments are orthogonal in $L^2$, and therefore
\[
\E[\Vert\lambda_{j}\Vert^2\given\gG_0]
=
\Vert\lambda_0\Vert^2
+
\sum_{k=0}^{j-1}
\E\left[
\gamma_k^2\mathrm{tr}(\Lambda_k)
\bgiven\gG_0
\right]. \nonumber
\]
From \cref{lem:step_size}, by the conditional monotone convergence theorem,
\[
\sum_{j=0}^\infty \E[\gamma_j^2\mathrm{tr}(\Lambda_j)\given\gG_0] < \infty\quad \text{a.s.},
\]
and the bound in the proof of \cref{lem:step_size} is deterministic, so $\sup_{j\geq0}\E\Vert\lambda_j-\lambda_0\Vert^2\leq\sum_{k\geq0}c^2b_k/(n+k+1)^2<\infty$.
Since $\lambda_0=\mathsf h(C_0,x)$ is fixed under $\sP_{C_0}$, $(\lambda_j)_{j\geq 0}$ is $L^2$-bounded. By the martingale convergence theorem, there exists $\lambda_\infty$ such that $\lambda_j\to\lambda_\infty$ almost surely and in $L^2$. The $L^2$ convergence implies uniform integrability, and hence $\E[\lambda_\infty\given \gG_0] = \lambda_0$.
\end{proof}

\distconv*

\begin{proof}
Consider any sample path on which $\lambda_j\to\lambda_\infty$ and $\lambda_j,\lambda_\infty\in\gK$. Since $\gK$ is open, the log-partition function $A$ is continuous on $\gK$, and hence
$A(\lambda_j)\to A(\lambda_\infty)$. Moreover, for $y\in\gY$,
$\inner{T(y)}{\lambda_j}\to \inner{T(y)}{\lambda_\infty}$. Therefore, $q_j(y) \to q_\infty(y)$
for $\rho$-a.e. $y$. Since $q_j$ and $q_\infty$ are probability densities with respect to $\rho$, Scheff\'e's lemma gives
\[
\int_{\gY}|q_j(y)-q_\infty(y)|\rho(\dee y)\to 0. \nonumber
\]
Consequently,
\[
D_{\mathrm{TV}}(Q_j,Q_\infty)
=
\frac{1}{2}
\int_{\gY}|q_j(y)-q_\infty(y)|\rho(\dee y)
\to 0.
\nonumber
\]
Since the preceding argument holds on an event of probability one, the convergence holds almost surely.
\end{proof}

\projparamconv*

\begin{proof}
    Let $\Delta_{j} := \gamma_{j-1}\Lambda_{j-1} S_j$. By \cref{eq:proj-update,eq:pythagorean}, for any $\gG_0$-measurable $\eta \in \gC$,
    \[
    \Vert\bar\lambda_{j} - \eta\Vert^2
    \leq \Vert\bar\lambda_{j-1} + \Delta_{j} - \eta\Vert^2
    = \Vert\bar\lambda_{j-1} - \eta\Vert^2 + \Vert\Delta_j\Vert^2 + 2\inner{\bar\lambda_{j-1}-\eta}{\Delta_j}.
    \]
    Taking conditional expectation given $\gG_{j-1}$,
    \[\label{app:eq:almost_supermartingale}
    \E[\Vert \bar\lambda_{j} - \eta\Vert^2\given \gG_{j-1}]
    \leq \Vert\bar\lambda_{j-1} - \eta\Vert^2
    + \gamma_{j-1}^2\mathrm{tr}(\Lambda_{j-1}).
    \]
By \cref{lem:step_size}, $\sum_{j=0}^\infty \gamma_j^2 \mathrm{tr}(\Lambda_j) < \infty$ almost surely.  Hence, by the Robbins--Siegmund theorem~\citep{robbins1971convergence},
the limit $\lim_{j\to\infty}\Vert\bar\lambda_j-\eta\Vert^2$ exists and is finite almost surely.

Now let $\gV := \operatorname{aff}(\gC)-\lambda_0$ with $\dim(\gV)=m$, and choose $\zeta_1,\dots,\zeta_m\in\gC$ such that $v_k:=\zeta_k-\lambda_0$, $k=1,\dots,m$, form a basis of $\gV$. By the same argument as above, $\Vert\bar\lambda_j-\zeta_k\Vert^2$ converges almost surely simultaneously for $k=1,\dots,m$, and so does $\Vert\bar\lambda_j - \lambda_0\Vert^2$. Since
\[
\|\bar\lambda_j-\zeta_k\|^2-\|\bar\lambda_j-\lambda_0\|^2
=
\|v_k\|^2-2\inner{\bar\lambda_j-\lambda_0}{v_k},
\]
it follows that $\inner{\bar\lambda_j-\lambda_0}{v_k}$ converges for every $k=1,\dots,m$. Let $\xi_j:=\bar\lambda_j-\lambda_0\in\gV$ and write $\xi_j=\sum_{l=1}^m a_{j,l}v_l$. If $G$ denotes the Gram matrix of $v_1,\dots,v_m$ and $\beta_j:=[\inner{\xi_j}{v_1},\dots,\inner{\xi_j}{v_m}]\tr$, then $\beta_j=Ga_j$.
Since $G$ is invertible and $\beta_j$ converges componentwise, $a_j=G^{-1}\beta_j$ converges. Hence $\xi_j$, and therefore $\bar\lambda_j$, converges to some $\bar\lambda_\infty$. Finally, since $\bar\lambda_j\in\gC$ for all $j$ and $\gC$ is closed, $\bar\lambda_\infty\in\gC$.

Setting $\eta=\lambda_0$ in \cref{app:eq:almost_supermartingale} and taking conditional expectations given $\gG_0$, we have
\[
\E[\Vert\bar\lambda_{j}-\lambda_0\Vert^2\given \gG_0] \leq \E[\Vert\bar\lambda_{j-1} - \lambda_0\Vert^2\given \gG_0]
+ \E[\gamma_{j-1}^2\mathrm{tr}(\Lambda_{j-1})\given \gG_0],
\]
and hence for $J \geq 1$,
\[
\E[\Vert\bar\lambda_J - \lambda_0\Vert^2\given \gG_0] \leq \E\bigg[ \sum_{j=0}^{J-1}\gamma_j^2\mathrm{tr}(\Lambda_j)\bgiven \gG_0\bigg].
\]
Since $\bar\lambda_J \to \bar\lambda_\infty$, the conditional Fatou lemma and monotone convergence give
\[
\E[\Vert\bar\lambda_\infty - \lambda_0\Vert^2\given \gG_0] \leq \lim_{J \to \infty} \E\bigg[ \sum_{j=0}^{J-1} \gamma_j^2\mathrm{tr}(\Lambda_j)\bgiven \gG_0\bigg] = D.
\]
\end{proof}

\finiterollout*
\begin{proof}
Write $N_j:=n+j+1$, $N:=n+J$, and $\Delta_{j+1}:=\gamma_j\Lambda_jS_{j+1}$.
Since $\gamma_j$ and $\Lambda_j$ are $\gG_j$-measurable, $\E[S_{j+1}\given\gG_j]=0$, and $\Cov(S_{j+1}\given\gG_j)=\Psi_j=\Lambda_j^{-1}$, we have
\[\label{app:eq:one_step}
\E[\Delta_{j+1}\given\gG_j]=0,
\qquad
\E\bigl[\Vert\Delta_{j+1}\Vert^2\given\gG_j\bigr]
=\gamma_j^2\,\mathrm{tr}(\Lambda_j)
=\frac{c^2}{N_j^2}\min\{\mathrm{tr}(\Lambda_j),b_j\}
\leq\frac{c^2b_j}{N_j^2}.
\]

We next bound the tail sum of the right-hand side. With $b_j=\log(e+n+j)=\log(e-1+N_j)$, substitute $k=N_j$, which runs over $k\geq N+1\geq2$.
Since $e-1+k\leq ek$ for $k\geq1$, we have $b_j\leq1+\log k$, and $x\mapsto(1+\log x)/x^2$ is decreasing on $[1,\infty)$. Therefore
\[\label{app:eq:tail_sum}
\sum_{j\geq J}\frac{b_j}{N_j^2}
\leq\sum_{k\geq N+1}\frac{1+\log k}{k^2}
\leq\int_N^\infty\frac{1+\log x}{x^2}\,\dee x
=\frac{\log N+2}{N}.
\]

Consider first the unprojected wrapper. For $J\leq k<j$, $\Delta_{k+1}$ is $\gG_j$-measurable and both increments are square integrable by \cref{app:eq:one_step}, so
$\E[\langle\Delta_{k+1},\Delta_{j+1}\rangle\given\gG_J]=\E[\langle\Delta_{k+1},\E[\Delta_{j+1}\given\gG_j]\rangle\given\gG_J]=0$.
Hence, for $J'>J$,
\[
\E\bigl[\Vert\lambda_{J'}-\lambda_J\Vert^2\given\gG_J\bigr]
=\sum_{j=J}^{J'-1}\E\bigl[\gamma_j^2\,\mathrm{tr}(\Lambda_j)\given\gG_J\bigr]
\leq c^2\sum_{j\geq J}\frac{b_j}{N_j^2}.
\]
Since $\lambda_{J'}\to\lambda_\infty$ almost surely by \cref{thm:natural_parameter_martingale}, the conditional Fatou lemma and \cref{app:eq:tail_sum} give the first bound.

For the projected wrapper, let $\eta:=\bar\lambda_J\in\gC$, which is $\gG_J$-measurable. The increment $\Delta_{j+1}$ is computed from the forecaster's readout and does not depend on $\bar\lambda_j$. For $j\geq J$, the Pythagorean inequality \cref{eq:pythagorean} applied to $\bar\lambda_j+\Delta_{j+1}$ gives
\[
\Vert\bar\lambda_{j+1}-\eta\Vert^2
\leq\Vert\bar\lambda_j-\eta\Vert^2+2\langle\bar\lambda_j-\eta,\Delta_{j+1}\rangle+\Vert\Delta_{j+1}\Vert^2.
\]
By induction on $j$, $\E[\Vert\bar\lambda_j-\eta\Vert^2\given\gG_J]<\infty$. Since $\bar\lambda_j-\eta$ is $\gG_j$-measurable and $\E[\Delta_{j+1}\given\gG_j]=0$, the cross term has zero $\gG_J$-conditional mean. Telescoping from $\Vert\bar\lambda_J-\eta\Vert=0$ yields
$\E[\Vert\bar\lambda_{J'}-\bar\lambda_J\Vert^2\given\gG_J]\leq\sum_{j=J}^{J'-1}\E[\gamma_j^2\mathrm{tr}(\Lambda_j)\given\gG_J]\leq c^2\sum_{j\geq J}b_j/N_j^2$.
Since $\bar\lambda_{J'}\to\bar\lambda_\infty$ almost surely by \cref{thm:projparamconv}, the conditional Fatou lemma together with \cref{app:eq:tail_sum} gives the second bound.

Finally, since $\gG_0\subseteq\gG_J$, taking conditional expectations given $\gG_0$ in the first bound gives $\E[\Vert\lambda_\infty-\lambda_J\Vert^2\given\gG_0]\leq c^2(\log(n+J)+2)/(n+J)$.
Conditionally on $\gG_0$, the pair $(\lambda_J,\lambda_\infty)$ is a coupling of $\Pi_J^{\mathrm W}$ and $\Pi_\infty^{\mathrm W}$, so $W_2^2(\Pi_J^{\mathrm W},\Pi_\infty^{\mathrm W})$ is at most the same quantity.
\end{proof}

\paragraph{Proof of \cref{eq:bias_variance}.}
Since $\lambda_\infty$ is square integrable, $\E[\lambda_\infty\given\gG_0]=\lambda_0$, and $\lambda_0-\lambda^\star$ is $\gG_0$-measurable,
$\E[\Vert\lambda_\infty-\lambda^\star\Vert^2\given\gG_0]=\Vert\lambda_0-\lambda^\star\Vert^2+2\langle\lambda_0-\lambda^\star,\E[\lambda_\infty-\lambda_0\given\gG_0]\rangle+\E[\Vert\lambda_\infty-\lambda_0\Vert^2\given\gG_0]$, and the middle term vanishes.
The bound on the last term is \cref{prop:finite_rollout} with $J=0$.

\clt*

\begin{proof}
Throughout, $(C_0^{(n)})_{n\geq1}$ is a fixed sequence of contexts with $|C_0^{(n)}|=n$, the scale $c$ and the readout times do not depend on $n$, and all probabilities in row $n$ are taken under $\sP_{C_0^{(n)}}$.
For each $n$, define the martingale increments
\begin{equation}
\Delta_{n,j+1}
:=
\lambda_{n,j+1}-\lambda_{n,j}
=
\gamma_{n,j}\Lambda_{n,j}S_{n,j+1},
\qquad j\geq 0.
\end{equation}
By construction,
\begin{equation}
\E[\Delta_{n,j+1}\bgiven\gG_{n,j}]=0,
\qquad
\E[\Delta_{n,j+1}\Delta_{n,j+1}^\top\bgiven\gG_{n,j}]
=
\gamma_{n,j}^2\Lambda_{n,j}.
\end{equation}

We first verify the conditional Lindeberg condition. Define
\[
U_{n,j+1} := \Psi_{n,j}^{-1/2}S_{n,j+1}, \quad \Delta_{n,j+1} = \gamma_{n,j} \Psi_{n,j}^{-1/2}U_{n,j+1}.
\]
Then
\[
\|\Delta_{n,j+1}\| &\leq \gamma_{n,j} \|\Psi_{n,j}^{-1/2}\|_{\mathrm{op}} \|U_{n,j+1}\|
\leq \gamma_{n,j} \sqrt{\mathrm{tr}(\Lambda_{n,j})} \|U_{n,j+1}\|
\leq \frac{c\sqrt{b_{n,j}}}{n+j+1} \|U_{n,j+1}\|,
\]
where the last inequality is due to the definition \cref{eq:step_size}. By \cref{assm:moment},
\[
\E\left[
\|\Delta_{n,j+1}\|^{2+\delta}
\bgiven\gG_{n,j}
\right]
\leq
\frac{M c^{2+\delta} b_{n,j}^{1+\delta/2}}{(n+j+1)^{2+\delta}}.
\]
Therefore, for every $\varepsilon>0$,
\[
\frac{1}{r_n^2}\sum_{j=0}^{\infty} \E\left[
\|\Delta_{n,j+1}\|^2\indc{\|\Delta_{n,j+1}\| > \varepsilon r_n} \bgiven \gG_{n,j}
\right]
\leq \frac{M c^{2+\delta}}{\varepsilon^\delta r_n^{2+\delta}} \sum_{j=0}^\infty
\frac{b_{n,j}^{1+\delta/2}}{(n+j+1)^{2+\delta}}.
\]
Since $r_n^2 \asymp c^2/n$ and $b_{n,j} = \log(e+n+j)$,
\[
\frac{M c^{2+\delta}}{\varepsilon^\delta r_n^{2+\delta}} \sum_{j=0}^\infty
\frac{b_{n,j}^{1+\delta/2}}{(n+j+1)^{2+\delta}} =
O\bigg(
\frac{(\log n)^{1+\delta/2}}{n^{\delta/2}}
\bigg) \to 0,
\]
hence the conditional Lindeberg condition holds.

It remains to handle the infinite sum. Let $J_n:=n^2$ be a cutoff value, so that
\[
\lambda_{n,\infty} - \lambda_{n,0} = \sum_{j=0}^{J_n-1} \Delta_{n,j+1} + \sum_{j=J_n}^\infty \Delta_{n,j+1}.
\]
Then,
\[
\frac{1}{r_n^2} \sum_{j=J_n}^\infty \gamma_{n,j}^2\mathrm{tr}(\Lambda_{n,j}) \leq \frac{c^2}{r_n^2}
\sum_{j=J_n}^\infty \frac{b_{n,j}}{(n+j+1)^2} = O\bigg(\frac{\log n}{n}\bigg) \to 0.
\]
Since $0\preceq\gamma_{n,j}^2\Lambda_{n,j}\preceq\gamma_{n,j}^2\mathrm{tr}(\Lambda_{n,j})I$, the tail matrix sum $r_n^{-2}\sum_{j\geq J_n}\gamma_{n,j}^2\Lambda_{n,j}$ also tends to $0$, and hence by the assumption \cref{assm:vs},
\[
\frac{1}{r_n^2} \sum_{j=0}^{J_n-1} \gamma_{n,j}^2\Lambda_{n,j} \xrightarrow{P} \Sigma.
\]
Because $\Sigma$ is deterministic, the martingale central limit theorem for arrays~\citep{hall1980martingale}, applied through the Cram\'er--Wold device, gives
\begin{equation}
\frac{1}{r_n}
\sum_{j=0}^{J_n-1}\Delta_{n,j+1}
\xrightarrow{d}
\gN(0,\Sigma).
\end{equation}
Finally, orthogonality of the martingale increments and the same tail bound yield
\[
\E\left[
\left\|
\frac{\lambda_{n,\infty}-\lambda_{n,J_n}}{r_n}
\right\|^2
\right]
=
\frac{1}{r_n^2}
\sum_{j=J_n}^\infty
\E\left[
\gamma_{n,j}^2\mathrm{tr}(\Lambda_{n,j})
\right]
=
O\bigg(\frac{\log n}{n}\bigg)
\to 0.
\]
Hence $r_n^{-1}(\lambda_{n,\infty}-\lambda_{n,J_n})\xrightarrow{P}0$, and Slutsky's lemma gives
\[
r_n^{-1}(\lambda_{n,\infty}-\lambda_{n,0})
\xrightarrow{d}
\gN(0,\Sigma).
\]
\end{proof}

\clearpage
\section{Details on the Uncertainty Calibration Experiments}
\label{app:coverage}

This section describes the uncertainty regions and the coverage protocol used in the TNP, Gaussian-oracle, and TabPFN experiments (\cref{app:tnp_experiments,app:gauss_oracle,app:tabpfn}).
Let $\{q^{(s)}\}_{s=1}^S$ denote the terminal predictive distributions for a fixed query $x$ obtained from $S$ predictive resampling trajectories, where we omit the continuation horizon $H$ for brevity.
Existing predictive Bayes methods typically quantify uncertainty over population-level parameters.
In contrast, our goal is to quantify uncertainty directly in the query-specific prediction $q^{(s)}$.
To this end, we map each predictive distribution to a target of interest through $\phi: \gP(\gY)\to\R^d$.
For a Gaussian predictive distribution, we use the predictive mean,
\[
q^{(s)}=\gN(m^{(s)},(\kappa^{(s)})^{-1}),\quad
\phi(q^{(s)})=m^{(s)}.
\]
For a categorical distribution over $K$ classes, we use its minimal natural parameter,
\[
\phi(q^{(s)})
=
\left[
\log\frac{q^{(s)}(1)}{q^{(s)}(K)},
\dots,
\log\frac{q^{(s)}(K-1)}{q^{(s)}(K)}
\right]\tr.
\]
Thus, in both cases, the set
$\{\phi(q^{(s)})\}_{s=1}^S$
represents uncertainty in a query-specific quantity derived directly from the predictive distribution.

Following the frequentist coverage protocol of \citet{ng2026tabmgp}, we first compute
\[
\hat\mu_\phi
:=
\frac{1}{S}\sum_{s=1}^S \phi(q^{(s)}),
\qquad
\hat\Sigma_\phi
:=
\frac{1}{S-1}
\sum_{s=1}^S
\bigl(\phi(q^{(s)})-\hat\mu_\phi\bigr)
\bigl(\phi(q^{(s)})-\hat\mu_\phi\bigr)^\top.
\]
Given a miscoverage level $\alpha\in(0,1)$, we define the uncertainty region
\[
\widehat{\gC}_{1-\alpha}
:=
\left\{
z\in\R^d:
(z-\hat\mu_\phi)^\top
\hat\Sigma_\phi^{-1}
(z-\hat\mu_\phi)
\leq
\chi^2_{d,1-\alpha}
\right\},
\]
where $\chi^2_{d,1-\alpha}$ is the $(1-\alpha)$ quantile of the chi-squared distribution with $d$ degrees of freedom.
For $d>1$, we replace $\hat\Sigma_\phi$ by the shrinkage estimate $0.95\,\hat\Sigma_\phi+0.05\,d^{-1}\operatorname{tr}(\hat\Sigma_\phi)\,I_d$, which keeps the inverse well conditioned and leaves the trace unchanged.

In our experiments, we generate $B$ synthetic datasets, each consisting of an initial context and the evaluated queries.
For the $b$th dataset, let $q_\star^{(b)}$ denote the known ground-truth predictive distribution at the evaluated query.
With a slight abuse of notation, we use the superscript $(b)$ to denote quantities computed from the $b$th dataset.
The empirical coverage is then defined as
\[
\mathrm{Coverage}_{1-\alpha}
:=
\frac{1}{B}
\sum_{b=1}^B
\indc{\phi(q_\star^{(b)}) \in \widehat{\gC}^{(b)}_{1-\alpha}}.
\]
Since high coverage can be achieved simply by enlarging the uncertainty region, we report its size together with coverage. We define the average RMS ellipsoid radius as
\[
\mathrm{Size}_{1-\alpha}
:=
\frac{1}{B}\sum_{b=1}^B
\sqrt{
\chi^2_{d,1-\alpha}
\frac{\operatorname{tr}(\hat\Sigma_\phi^{(b)})}{d}
}.
\]
When multiple query points are evaluated within a dataset, coverage and region sizes are first averaged over queries within each dataset and then averaged across datasets.
A well-calibrated uncertainty estimate should achieve coverage close to the nominal level while keeping the uncertainty region reasonably small.

\paragraph{Predictive scores do not identify parameter uncertainty.}
We evaluate uncertainty regions in addition to predictive scores because the latter cannot distinguish laws over the predictive parameter that induce the same predictive distribution.
Consider a forecaster that returns the exact Bayesian posterior predictive $p_0(y\given x,C_0)=\int p_\theta(y\given x)\,\Pi(\dee\theta\given C_0)$.
Recovering the posterior $\Pi$ and integrating over it returns $p_0$ and hence leaves every predictive score unchanged, although $\Pi$ carries parameter uncertainty that $p_0$ does not represent explicitly.
This distinction is central to predictive Bayes and martingale posteriors~\citep{fong2023martingale}.
The same holds for the query-specific laws considered here.

\begin{prop}
\label{prop:pred_nonident}
Let $\mathsf{S}(q,y)$ be any scoring rule for a single response, and for a probability law $\pi$ on natural parameters let $\bar q_\pi:=\int q_\lambda\,\pi(\dee\lambda)$ denote its ensemble predictive distribution.
\begin{enumerate}
\item[(i)] For every response distribution $P$, the expected score $\E_{Y\sim P}[\mathsf{S}(\bar q_\pi,Y)]$ depends on $\pi$ only through $\bar q_\pi$.
\item[(ii)] In the categorical family with $K\geq2$, for every probability vector $p$ in the interior of the simplex, both the point mass at the natural parameter of $p$ and infinitely many laws $\pi$ that are not point masses satisfy $\bar q_\pi=p$.
\end{enumerate}
Consequently, such laws receive identical predictive scores under every response distribution while representing different parameter uncertainty.
\end{prop}

\begin{proof}
(i) The ensemble score $\mathsf{S}(\bar q_\pi,Y)$ is a function of $\bar q_\pi$ and $Y$ only, so its expectation under $P$ is determined by $\bar q_\pi$ and $P$.
(ii) For an interior probability vector $r$, let $\lambda_r$ denote its minimal natural parameter, so that $q_{\lambda_r}=r$, and the map $r\mapsto\lambda_r$ is a bijection onto $\R^{K-1}$.
The point mass $\delta_{\lambda_p}$ satisfies $\bar q_{\delta_{\lambda_p}}=p$.
Fix $w\in(0,1)$ and a nonzero $v\in\R^K$ with $\sum_k v_k=0$.
For $t>0$ small enough that $p^{+}:=p+t(1-w)v$ and $p^{-}:=p-t\,w\,v$ lie in the interior, set $\pi_t:=w\,\delta_{\lambda_{p^{+}}}+(1-w)\,\delta_{\lambda_{p^{-}}}$.
Then $\bar q_{\pi_t}=w\,p^{+}+(1-w)\,p^{-}=p$.
Since $p^{+}\neq p^{-}$ and the map $r\mapsto\lambda_r$ is injective, $\lambda_{p^{+}}\neq\lambda_{p^{-}}$. Hence $\pi_t$ has covariance $w(1-w)(\lambda_{p^{+}}-\lambda_{p^{-}})(\lambda_{p^{+}}-\lambda_{p^{-}})^\top\neq0$ and is not a point mass.
Distinct values of $t$ give distinct supports $\{\lambda_{p^{+}},\lambda_{p^{-}}\}$, which yields infinitely many such laws.
\end{proof}

\paragraph{Evaluation units.}
Queries in the same dataset share its initial context and continuation trajectories, so confidence intervals and paired comparisons are computed across datasets rather than across queries.
In the TNP repeated-context design (\cref{tab:main:tnp_coverage}), repeated contexts share a latent function, so intervals resample the 16 latent functions per kernel.
In the independent-context evaluations (\cref{app:tnp_indep,app:tabpfn_indep}), each dataset draws its own latent function or data-generating process, initial context, and queries, and intervals resample the datasets directly.
The original TabPFN coverage tables (\cref{tab:default_coverage,tab:finetuned_coverage}) use a single dataset per setup and thus report coverage conditional on a single initial context.
In all cases, the scale parameters are selected on calibration data disjoint from the evaluation datasets.

\clearpage
\section{Transformer Neural Process Experiments}
\label{sec:tnp_experiments}
\label{app:tnp_experiments}

This section supplements \cref{subsec:tnp_experiments} with model and dataset details, Gaussian wrapper configurations, stability results, extended predictive and coverage comparisons, computational cost, and Bayesian optimization results.
We also examine the effect of the initial context size on the finite-sample martingale CLT diagnostics.

\subsection{Models and Datasets}
\label{subsec:tnp_model}

\paragraph{Models.}
We use frozen diagonal-covariance Transformer Neural Process (TNP-D) forecasters~\citep{nguyen2022transformer} and the ANP, BANP, and MPANP baselines.
Each model family follows its own architecture and training objective, with four independently trained seeds and checkpoints selected by predictive NLL.
For GP regression and MNIST completion, the Gaussian observation head predicts a mean and a standard deviation $\sigma=0.1+0.9\,\mathrm{softplus}(r_{\rm raw})$, where $r_{\rm raw}$ is the decoder's unconstrained scale output, following \citet{lee2023martingale}.
The forecaster weights remain fixed during predictive resampling and wrapper updates.
The \texttt{raw} and \texttt{resample} baselines use the same frozen forecaster as Wrapper; \texttt{resample} reevaluates it after each generated observation is appended to the context.
ANP, BANP, and MPANP instead produce predictive components through their latent-variable, bootstrap, and pseudo-context sampling procedures, respectively.

\paragraph{GP regression.}
We consider RBF and Mat\'ern-$5/2$ Gaussian processes~\citep{williams2006gaussian} as separate task families.
Inputs are sampled uniformly from $[-2,2]$, and kernel amplitude and length scale are sampled independently for each latent function.
Observations are generated as $y_i=f(x_i)+\epsilon_i$, with Gaussian noise $\epsilon_i\sim\gN(0,0.1^2)$.
Training, validation, calibration, and evaluation use disjoint latent functions.
The known data-generating model provides both latent targets $f(x)$ and exact GP posterior references.
The predictive comparisons use initial context sizes $n\in\{64,128,256\}$.

\paragraph{MNIST completion.}
Each MNIST image~\citep{lecun1998gradient} is represented as a set of pixel-coordinate and intensity pairs.
We split the official training images into 50,000 training, 8,000 validation, and 2,000 calibration images, and evaluate on the official 10,000 test images.
We consider random and block context patterns with $n\in\{16,64,192\}$ observed pixels.
No additional observation noise is introduced.

\paragraph{HadISD temperature prediction.}
As an additional real-data evaluation, we use dry-bulb air temperatures from HadISD~\citep{dunn2012hadisd}, following the temperature-prediction setup of \citet{mortimer2026incremental}.
Data from 1980--2016 are used for training, disjoint periods of 2017 for validation and calibration, and 2018--2019 for evaluation.
We use a noncausal TNP-D forecaster and compare against the latent bottlenecked attentive neural process (LBANP)~\citep{feng2022latent}, which compresses the context into a fixed number of latent vectors before prediction.
The models are trained on interpolation tasks and evaluated on both interpolation and forecasting, with $n\in\{128,512,1024\}$.
Scores are reported in normalized temperature units.

\subsection{Wrapper Configurations}
\label{app:tnp_wrapper}

The method called Wrapper in the main text is the Projection Wrapper (P-Wrapper).
We retain the name Wrapper for this configuration in all comparisons below and separately describe the Domain-Preserving Wrapper (DP-Wrapper), a fixed-precision alternative.
The forecaster predictive is $p_{j-1}=\gN(\mu_{j-1},\sigma_{j-1}^2)$ and the wrapper is $q_{j-1}=\gN(m_{j-1},\kappa_{j-1}^{-1})$.
We initialize $q_0=p_0$, with $\kappa_0=\sigma_0^{-2}$ and $h_0=\kappa_0\mu_0$.
The auxiliary draw $Y_j=\mu_{j-1}+\sigma_{j-1}\xi_j$, $\xi_j\sim\gN(0,1)$, updates only the wrapper and is not appended to the forecaster context $C_{t_j}$.
That context evolves through the separate predictive resampling continuation.
For the projected configuration, $\lambda_j=(h_j,-\kappa_j/2)^\top$ denotes the realized projected parameter $\bar\lambda_j$ of \cref{eq:proj-update}.

\paragraph{Step size and scale calibration.}
Both configurations use the step-size rule in \cref{eq:step_size} with $b_{j-1}=\log(e+n+j-1)$.
For the Gaussian sufficient statistic $T(y)=(y,y^2)^\top$, the required inverse-Fisher trace is
\[
\operatorname{tr}(\Lambda_{j-1})
=
\frac{1}{\sigma_{j-1}^{2}}
+
\frac{2\mu_{j-1}^{2}+1/2}{\sigma_{j-1}^{4}}.
\]
The scalar multiplier $c>0$ is selected separately for each wrapper configuration, task family, and context size on held-out calibration data and held fixed throughout the corresponding evaluation rollouts.
GP calibration uses CRPS under the known data-generating model on separate calibration functions.
MNIST calibration scores the sampled terminal means against held-out pixel intensities of separate calibration images.
HadISD calibration uses predictive CRPS on observed temperatures from 2017, whereas evaluation uses 2018--2019.

\paragraph{Projection Wrapper.}
\label{app:tnp_projection}
For the Gaussian predictive distribution, the Fisher-preconditioned score is
\[
\Lambda_{j-1}S_j
=
\begin{pmatrix}
\xi_j/\sigma_{j-1}-\mu_{j-1}(\xi_j^2-1)/\sigma_{j-1}^2\\
(\xi_j^2-1)/(2\sigma_{j-1}^2)
\end{pmatrix}.
\]
Writing $\gamma_{j-1}^{\rm P}$ for the selected P-Wrapper step size, the unconstrained precision increment is $\Delta\kappa_j=\gamma_{j-1}^{\rm P}(1-\xi_j^2)/\sigma_{j-1}^2$.
The projected update in \cref{eq:proj-update,eq:gaussian-proj} becomes
\[
\label{eq:tnp_projected_update}
h_j
=
h_{j-1}+\mu_{j-1}\Delta\kappa_j
+\frac{\gamma_{j-1}^{\rm P}}{\sigma_{j-1}}\xi_j,
\qquad
\kappa_j
=
\max\{\kappa_{j-1}+\Delta\kappa_j,\kappa_0/2\}.
\]
We recover the predictive mean as $m_j=h_j/\kappa_j$.
The precision floor is $\underline\kappa=\kappa_0/2$ for each initial context and query.
The unconstrained natural-parameter increment is conditionally centered, whereas projection enforces validity but need not preserve exact conditional centering.

\paragraph{Domain-Preserving Wrapper.}
\label{sec:dp-wrapper}
The DP-Wrapper fixes $\kappa_j=\kappa_0$ and updates only the linear natural parameter using its separately calibrated step size $\gamma_{j-1}^{\rm DP}$:
\[
\label{eq:tnp_dp_update}
h_j=h_{j-1}+\frac{\gamma_{j-1}^{\rm DP}}{\sigma_{j-1}}\xi_j,
\qquad
m_j=m_{j-1}+\frac{\gamma_{j-1}^{\rm DP}}{\kappa_0\sigma_{j-1}}\xi_j.
\]
Because the step size is determined before drawing $\xi_j$, both $h_j$ and $m_j$ have conditionally centered increments.
This configuration remains in the Gaussian natural parameter domain without projection, but does not update precision.
It is distinct from Wrapper in the main experiments and the tables below.
Its behavior under continuation drift in a conjugate Gaussian model is reported in \cref{app:gauss_oracle}.

\subsection{Stability under Predictive Resampling}
\label{app:tnp-stability}

We evaluate numerical validity at $H=n$ across the reported task settings and at $H\in\{2n,4n,8n\}$ on prespecified subsets.
Within each longer-horizon subset, shorter horizons are prefixes of the same continuations.
No numerically invalid trajectories were recorded for either wrapper configuration over more than $1.15$ billion trajectories per configuration at $H=n$ or on the longer-horizon subsets through $H=8n$.

\cref{fig:tnp_stability} in \cref{subsec:tnp_experiments} shows the RBF GP example.
At a fixed query, individual predictive-mean trajectories remain dispersed, but their averages behave differently: \texttt{resample} drifts away from the initial mean $\mu_0$, while Wrapper remains close to it over the displayed continuation.
From the martingale posterior perspective~\citep{fong2023martingale}, this comparison examines whether simulated future completions introduce dispersion around the current estimate without systematically shifting its expectation.

\FloatBarrier

\subsection{Prediction Quality}
\label{app:tnp_predictive}

We extend the main-text predictive comparison across the context sizes listed above and include the additional HadISD evaluation.
For resampling-based methods, the continuation horizon is $H=n$.
For methods producing multiple predictive components, CRPS~\citep{matheson1976scoring,gneiting2007strictly} and NLL are evaluated directly on the corresponding finite mixture, including the within-component variances.
The \texttt{raw} reference and LBANP on HadISD are evaluated using their single predictive distributions.

\begin{table}[htbp]
\centering
\caption{
Predictive performance on GP regression at $H=n$ across initial context sizes.
Lower values are better for CRPS and NLL.
Bold and underlined values denote the best and second-best reported results, respectively, excluding \texttt{raw}.
}
\label{tab:tnp_predictive_gp}
\scriptsize
\setlength{\tabcolsep}{4pt}
\renewcommand{\arraystretch}{1.05}
\resizebox{\linewidth}{!}{
\begin{tabular}{lcccccc|cccccc}
\toprule
& \multicolumn{6}{c}{RBF} & \multicolumn{6}{c}{Mat\'ern-$5/2$} \\
\cmidrule(lr){2-7}\cmidrule(lr){8-13}
& \multicolumn{2}{c}{$n=64$} & \multicolumn{2}{c}{$n=128$} & \multicolumn{2}{c}{$n=256$} & \multicolumn{2}{c}{$n=64$} & \multicolumn{2}{c}{$n=128$} & \multicolumn{2}{c}{$n=256$} \\
\cmidrule(lr){2-3}\cmidrule(lr){4-5}\cmidrule(lr){6-7}\cmidrule(lr){8-9}\cmidrule(lr){10-11}\cmidrule(lr){12-13}
Method & CRPS & NLL & CRPS & NLL & CRPS & NLL & CRPS & NLL & CRPS & NLL & CRPS & NLL \\
\midrule
\texttt{raw} & 0.067 & $-$0.725 & 0.062 & $-$0.797 & 0.059 & $-$0.836 & 0.075 & $-$0.629 & 0.065 & $-$0.750 & 0.061 & $-$0.808 \\
\midrule
\texttt{resample} & \textbf{0.067} & \textbf{$-$0.726} & \textbf{0.062} & \textbf{$-$0.797} & \textbf{0.059} & \textbf{$-$0.835} & \textbf{0.075} & \textbf{$-$0.628} & \textbf{0.065} & \textbf{$-$0.750} & \textbf{0.061} & \textbf{$-$0.808} \\
ANP & 0.070 & $-$0.671 & 0.066 & $-$0.724 & 0.064 & $-$0.750 & 0.079 & $-$0.570 & 0.069 & $-$0.670 & 0.065 & $-$0.725 \\
BANP & 0.070 & $-$0.679 & 0.066 & $-$0.725 & 0.064 & $-$0.747 & \underline{0.078} & $-$0.588 & 0.069 & $-$0.678 & 0.065 & $-$0.722 \\
MPANP & 0.070 & $-$0.668 & 0.066 & $-$0.719 & 0.065 & $-$0.729 & 0.079 & $-$0.567 & 0.069 & $-$0.664 & 0.067 & $-$0.698 \\
\midrule
Wrapper & \textbf{0.067} & \underline{$-$0.715} & \textbf{0.062} & \underline{$-$0.789} & \textbf{0.059} & \underline{$-$0.831} & \underline{0.078} & \underline{$-$0.605} & \underline{0.066} & \underline{$-$0.735} & \textbf{0.061} & \underline{$-$0.801} \\
\bottomrule
\end{tabular}}
\end{table}

\begin{table}[htbp]
\centering
\caption{
Predictive performance on MNIST completion at $H=n$ across random and block context patterns.
Lower values are better for CRPS and NLL.
Bold and underlined values denote the best and second-best reported results, respectively, excluding \texttt{raw}.
}
\label{tab:tnp_predictive_mnist}
\scriptsize
\setlength{\tabcolsep}{4pt}
\renewcommand{\arraystretch}{1.05}
\resizebox{\linewidth}{!}{
\begin{tabular}{lcccccc|cccccc}
\toprule
& \multicolumn{6}{c}{Random} & \multicolumn{6}{c}{Block} \\
\cmidrule(lr){2-7}\cmidrule(lr){8-13}
& \multicolumn{2}{c}{$n=16$} & \multicolumn{2}{c}{$n=64$} & \multicolumn{2}{c}{$n=192$} & \multicolumn{2}{c}{$n=16$} & \multicolumn{2}{c}{$n=64$} & \multicolumn{2}{c}{$n=192$} \\
\cmidrule(lr){2-3}\cmidrule(lr){4-5}\cmidrule(lr){6-7}\cmidrule(lr){8-9}\cmidrule(lr){10-11}\cmidrule(lr){12-13}
Method & CRPS & NLL & CRPS & NLL & CRPS & NLL & CRPS & NLL & CRPS & NLL & CRPS & NLL \\
\midrule
\texttt{raw} & 0.092 & $-$0.638 & 0.056 & $-$0.989 & 0.037 & $-$1.197 & 0.167 & 0.013 & 0.133 & $-$0.246 & 0.109 & $-$0.444 \\
\midrule
\texttt{resample} & 0.120 & $-$0.538 & 0.114 & $-$0.510 & 0.110 & $-$0.441 & 0.196 & 0.051 & 0.202 & 0.131 & 0.210 & 0.331 \\
ANP & \textbf{0.092} & \underline{$-$0.769} & 0.067 & $-$0.953 & 0.048 & $-$1.104 & \textbf{0.164} & \underline{$-$0.206} & 0.145 & \underline{$-$0.324} & 0.130 & \underline{$-$0.432} \\
BANP & \underline{0.093} & \textbf{$-$0.862} & 0.067 & \textbf{$-$1.006} & 0.047 & \underline{$-$1.132} & \underline{0.165} & \textbf{$-$0.410} & 0.148 & \textbf{$-$0.478} & 0.134 & \textbf{$-$0.522} \\
MPANP & \underline{0.093} & $-$0.720 & \underline{0.064} & $-$0.957 & \underline{0.045} & $-$1.131 & 0.166 & $-$0.105 & \underline{0.143} & $-$0.271 & \underline{0.126} & $-$0.411 \\
\midrule
Wrapper & 0.096 & $-$0.611 & \textbf{0.057} & \underline{$-$0.969} & \textbf{0.038} & \textbf{$-$1.180} & 0.174 & 0.086 & \textbf{0.138} & $-$0.184 & \textbf{0.113} & $-$0.390 \\
\bottomrule
\end{tabular}}
\end{table}

\begin{table}[htbp]
\centering
\caption{
Predictive performance on HadISD temperature prediction at $H=n$, in normalized units.
Lower values are better for CRPS and NLL.
Bold and underlined values denote the best and second-best results, respectively, excluding \texttt{raw}.
}
\label{tab:tnp_predictive_hadisd}
\scriptsize
\setlength{\tabcolsep}{4pt}
\renewcommand{\arraystretch}{1.05}
\resizebox{\linewidth}{!}{
\begin{tabular}{lcccccc|cccccc}
\toprule
& \multicolumn{6}{c}{Interpolation} & \multicolumn{6}{c}{Forecast} \\
\cmidrule(lr){2-7}\cmidrule(lr){8-13}
& \multicolumn{2}{c}{$n=128$} & \multicolumn{2}{c}{$n=512$} & \multicolumn{2}{c}{$n=1024$} & \multicolumn{2}{c}{$n=128$} & \multicolumn{2}{c}{$n=512$} & \multicolumn{2}{c}{$n=1024$} \\
\cmidrule(lr){2-3}\cmidrule(lr){4-5}\cmidrule(lr){6-7}\cmidrule(lr){8-9}\cmidrule(lr){10-11}\cmidrule(lr){12-13}
Method & CRPS & NLL & CRPS & NLL & CRPS & NLL & CRPS & NLL & CRPS & NLL & CRPS & NLL \\
\midrule
\texttt{raw} & 0.112 & $-$0.239 & 0.088 & $-$0.488 & 0.080 & $-$0.594 & 0.149 & 0.246 & 0.140 & 0.377 & 0.139 & 0.527 \\
\midrule
LBANP & \underline{0.116} & \underline{$-$0.206} & \underline{0.093} & \underline{$-$0.429} & \underline{0.086} & \underline{$-$0.513} & \textbf{0.148} & \textbf{0.142} & \textbf{0.140} & \textbf{0.239} & \underline{0.141} & \textbf{0.385} \\
Wrapper & \textbf{0.112} & \textbf{$-$0.239} & \textbf{0.088} & \textbf{$-$0.488} & \textbf{0.080} & \textbf{$-$0.594} & \underline{0.150} & \underline{0.225} & \underline{0.141} & \underline{0.332} & \textbf{0.139} & \underline{0.461} \\
\bottomrule
\end{tabular}}
\end{table}

\begin{table}[htbp]
\centering
\caption{
MNIST completion at $n=192$ and $H=n$, reported as mean $\pm$ SD over four independently trained model seeds.
These are the $n=192$ columns of \cref{tab:tnp_predictive_mnist} at higher precision.
Lower is better; bold marks the best non-\texttt{raw} mean.
}
\label{tab:app:tnp_mnist_sd}
\small
\setlength{\tabcolsep}{18pt}
\resizebox{\linewidth}{!}{
\begin{tabular}{lcccc}
\toprule
& \multicolumn{2}{c}{Random} & \multicolumn{2}{c}{Block} \\
\cmidrule(lr){2-3}\cmidrule(lr){4-5}
Method & CRPS & NLL & CRPS & NLL \\
\midrule
\texttt{raw} & 0.0371${}\pm{}$0.0000 & $-$1.197${}\pm{}$0.000 & 0.1087${}\pm{}$0.0008 & $-$0.444${}\pm{}$0.006 \\
\midrule
\texttt{resample} & 0.1096${}\pm{}$0.0683 & $-$0.441${}\pm{}$0.558 & 0.2100${}\pm{}$0.0455 & 0.331${}\pm{}$0.487 \\
ANP & 0.0482${}\pm{}$0.0005 & $-$1.104${}\pm{}$0.005 & 0.1295${}\pm{}$0.0009 & $-$0.432${}\pm{}$0.012 \\
BANP & 0.0471${}\pm{}$0.0008 & $-$1.132${}\pm{}$0.006 & 0.1338${}\pm{}$0.0005 & \textbf{$-$0.522${}\pm{}$0.021} \\
MPANP & 0.0450${}\pm{}$0.0002 & $-$1.131${}\pm{}$0.003 & 0.1257${}\pm{}$0.0016 & $-$0.411${}\pm{}$0.026 \\
\midrule
Wrapper & \textbf{0.0377${}\pm{}$0.0003} & \textbf{$-$1.180${}\pm{}$0.015} & \textbf{0.1125${}\pm{}$0.0009} & $-$0.390${}\pm{}$0.018 \\
\bottomrule
\end{tabular}}
\end{table}

\begin{table}[htbp]
\centering
\caption{
HadISD forecasting: \texttt{raw} versus Wrapper.
Scores are mean $\pm$ SD over four model seeds.
Differences are Wrapper minus \texttt{raw}, with paired $95\%$ confidence intervals obtained by resampling four-week evaluation blocks.
}
\label{tab:app:tnp_hadisd_sd}
\small
\setlength{\tabcolsep}{3pt}
\resizebox{\linewidth}{!}{
\begin{tabular}{lccc}
\toprule
Metric & $n=128$ & $n=512$ & $n=1024$ \\
\midrule
\texttt{raw} CRPS & 0.1494${}\pm{}$0.0137 & 0.1403${}\pm{}$0.0207 & 0.1393${}\pm{}$0.0226 \\
Wrapper CRPS & 0.1497${}\pm{}$0.0135 & 0.1405${}\pm{}$0.0201 & 0.1394${}\pm{}$0.0219 \\
\texttt{raw} NLL & 0.246${}\pm{}$0.222 & 0.377${}\pm{}$0.432 & 0.527${}\pm{}$0.567 \\
Wrapper NLL & 0.225${}\pm{}$0.209 & 0.332${}\pm{}$0.404 & 0.461${}\pm{}$0.528 \\
\midrule
$\Delta$CRPS [95\% CI] & $+$0.00034 [$+$0.00021, $+$0.00048] & $+$0.00024 [$+$0.00008, $+$0.00038] & $+$0.00013 [$-$0.00006, $+$0.00031] \\
$\Delta$NLL [95\% CI] & $-$0.021 [$-$0.025, $-$0.017] & $-$0.045 [$-$0.053, $-$0.038] & $-$0.066 [$-$0.077, $-$0.056] \\
\bottomrule
\end{tabular}}
\end{table}

\begin{table}[htbp]
\centering
\caption{
Paired CRPS comparison of Wrapper with the strongest of ANP, BANP, and MPANP in \cref{tab:main:tnp_predictive} ($n=64$, $H=n$).
Differences are Wrapper minus comparator, as a percentage of \texttt{raw} CRPS; negative values favor Wrapper.
The unit interval resamples independent evaluation units; the seed interval is a paired $t$ interval over the four seed means.
}
\label{tab:app:tnp_paired_ci}
\small
\setlength{\tabcolsep}{6pt}
\begin{tabular}{llcc}
\toprule
Setting & Comparator & Difference [unit 95\% CI] & Seed 95\% CI \\
\midrule
RBF & BANP & $-$3.19\% [$-$4.16, $-$2.22] & [$-$3.67, $-$2.72] \\
Mat\'ern-$5/2$ & BANP & $+$0.26\% [$-$1.18, $+$1.76] & [$-$0.15, $+$0.67] \\
MNIST random & MPANP & $-$12.73\% [$-$13.01, $-$12.46] & [$-$13.13, $-$12.33] \\
MNIST block & MPANP & $-$3.75\% [$-$3.97, $-$3.53] & [$-$5.24, $-$2.26] \\
\bottomrule
\end{tabular}
\end{table}

\FloatBarrier

\paragraph{Statistical reporting.}
\label{app:tnp_stats}
All TNP results average over four independently trained model seeds, and within each seed all methods are evaluated on the same evaluation units and continuation draws.
The \emph{unit} interval is a paired bootstrap over evaluation units ($10{,}000$ replicates), namely latent GP functions, MNIST test images, and four-week HadISD blocks, with the four seeds averaged within each unit.
The \emph{seed} interval is a paired $t$ interval over the four per-seed means.
\Cref{tab:app:tnp_mnist_sd,tab:app:tnp_hadisd_sd,tab:app:tnp_paired_ci} give seed standard deviations and paired intervals.

\paragraph{Results across context sizes.}
\cref{tab:tnp_predictive_gp,tab:tnp_predictive_mnist} extend the main-text comparison across initial context sizes.
On GP regression, \texttt{resample} closely tracks \texttt{raw} throughout, while Wrapper remains competitive and its gap from \texttt{raw} generally decreases as $n$ grows.
On MNIST, \texttt{resample} substantially degrades predictive quality across all context sizes, whereas Wrapper becomes increasingly competitive with more observed context and attains the lowest reported non-\texttt{raw} CRPS for both random and block completion at $n=64$ and $n=192$.
The learned neural process baselines remain stronger in several NLL comparisons, particularly at smaller context sizes.
At $n=192$, the paired CRPS difference between Wrapper and MPANP, the strongest baseline in CRPS, is $-19.64\%$ of \texttt{raw} CRPS ($95\%$ CI [$-19.99$, $-19.29$]) for random and $-12.09\%$ ([$-12.41$, $-11.78$]) for block completion, using the unit interval over test images (means in \cref{tab:app:tnp_mnist_sd}).
On HadISD (\cref{tab:tnp_predictive_hadisd}), Wrapper matches \texttt{raw} to the reported precision for interpolation and improves NLL over \texttt{raw} at all three forecasting context sizes while maintaining similar CRPS; LBANP nevertheless achieves lower forecasting NLL throughout.
The paired intervals in \cref{tab:app:tnp_hadisd_sd} resolve the forecasting NLL reductions at all three context sizes, while the CRPS changes are of order $10^{-4}$.
Overall, the context-size results support predictive-quality preservation rather than uniform improvement over the frozen forecaster.

\subsection{Uncertainty Calibration}
\label{app:tnp_coverage}
The repeated-context experiment in \cref{tab:main:tnp_coverage} follows the common Mahalanobis construction in \cref{app:coverage}, using the predictive mean as the scalar target.
For a fixed latent function $f$ and query $x$, we repeatedly sample observed contexts and observation noise while keeping the target $f(x)$ fixed.
For each repeated context, the $95\%$ region is constructed from the sample mean and unbiased sample variance of the terminal predictive-mean samples, without the predictive variance within each terminal Gaussian.
Writing $\hat\sigma^2$ for this sample variance, the reported region size is the average radius $\sqrt{\chi^2_{1,0.95}}\,\hat\sigma$.
We additionally report two exact GP references: \texttt{GP-Root} uses the posterior marginal of $f(x)$ at the observed context, whereas \texttt{GP-Cont} uses the distribution of the GP posterior mean after $H$ additional noisy observations.
Both references are evaluated from their exact Gaussian moments.
The primary coverage evaluation uses $H=n$ and $n\in\{64,128,256\}$ for both RBF and Matérn-$5/2$ tasks.
Each setting comprises 16 latent functions per kernel with repeated contexts per function, $S=256$ trajectories, and four model seeds.
Because repeated contexts share a latent function, intervals for coverage differences resample latent functions (16 functions, $10{,}000$ bootstrap draws).
With this function-level clustering, the Wrapper minus \texttt{resample} coverage difference is $+0.082$ [$+0.036$, $+0.121$] for RBF at $n=128$ and $+0.103$ [$+0.054$, $+0.146$] for RBF at $n=256$.

\paragraph{Coverage on independent contexts.}
\label{app:tnp_indep}
Because the repeated-context design above contains only 16 latent functions per kernel, we additionally evaluate coverage on $3{,}072$ independent contexts per setting.
Each context draws its own latent function, context, and query, and we use four model seeds and $S=256$ trajectories with $H=J=n$.
Wrapper uses the same scales as the other GP experiments.
Coverage is first averaged over seeds within each context, and paired differences use a bootstrap over contexts.

\begin{table}[htbp]
\centering
\caption{
Coverage of $f(x)$ by nominal $95\%$ regions on $3{,}072$ independent GP contexts per setting ($S=256$, $H=J=n$).
Entries are coverage $\pm$ SD over four model seeds.
The last row gives Wrapper minus \texttt{resample} with paired $95\%$ confidence intervals over contexts.
}
\label{tab:app:tnp_indep}
\small
\setlength{\tabcolsep}{4pt}
\begin{adjustbox}{max width=\linewidth}
\begin{tabular}{lcccc}
\toprule
Method & RBF $n=128$ & RBF $n=256$ & Mat\'ern-$5/2$ $n=128$ & Mat\'ern-$5/2$ $n=256$ \\
\midrule
\texttt{resample} & 0.819${}\pm{}$0.002 & 0.810${}\pm{}$0.005 & 0.796${}\pm{}$0.002 & 0.799${}\pm{}$0.004 \\
Wrapper & 0.871${}\pm{}$0.002 & 0.890${}\pm{}$0.002 & 0.863${}\pm{}$0.005 & 0.850${}\pm{}$0.003 \\
\midrule
Wrapper $-$ \texttt{resample} & $+$0.052 [0.040, 0.064] & $+$0.080 [0.068, 0.093] & $+$0.067 [0.055, 0.079] & $+$0.052 [0.039, 0.064] \\
\bottomrule
\end{tabular}
\end{adjustbox}
\end{table}

\Cref{tab:app:tnp_indep} shows that Wrapper improves the coverage of \texttt{resample} by $0.052$ to $0.080$ in all four settings, with all paired $95\%$ confidence intervals excluding zero.
The coverage gains observed in the repeated-context design at $n\in\{128,256\}$ therefore persist on independent contexts.

\subsection{Computational Cost}
\label{app:tnp_cost}
For $S$ trajectories and $J$ readouts, the wrapper requires $SJ$ auxiliary draws and at most $SJ$ forecaster evaluations at the query.
The update arithmetic costs $O(1)$ per step for the scalar Gaussian output and $O(K)$ for a $K$-class categorical output, since the inverse Fisher matrix of the minimal categorical parameterization has the structured form $\Lambda=\operatorname{diag}(p_1,\dots,p_{K-1})^{-1}+p_K^{-1}\mathbf 1\mathbf 1^\top$ and $\Lambda S$ can be computed without forming $\Lambda$.
The dominant cost is therefore that of generating the continuations, which predictive resampling incurs regardless of the wrapper.
\cref{tab:app:tnp_runtime} reports wall-clock times per context on a single NVIDIA A100 GPU.
Replaying the wrapper over $256$ trajectories adds $0.8$--$4.2\%$ to the time of the predictive resampling continuation.
Monte Carlo summaries of bounded functionals averaged over $S$ independent trajectories have root-mean-squared error of order $S^{-1/2}$, and \cref{prop:finite_rollout} bounds the finite-readout error.

\begin{table}[htbp]
\centering
\caption{
Wall-clock time per context (256 trajectories, $H=J=n$, RBF GP) on one A100 GPU, in seconds.
}
\label{tab:app:tnp_runtime}
\small
\setlength{\tabcolsep}{8pt}
\begin{tabular}{lccc}
\toprule
Component & $n=64$ & $n=128$ & $n=256$ \\
\midrule
Predictive resampling continuation & 0.336 & 1.467 & 7.023 \\
Wrapper replay & 0.014 & 0.028 & 0.055 \\
\bottomrule
\end{tabular}
\end{table}
\FloatBarrier

\subsection{Downstream Decision Utility}
\label{app:tnp_bo}

We provide the full Bayesian optimization protocol and results summarized in \cref{subsec:tnp_experiments}.
Following \citet{lee2023martingale}, the neural methods use the RBF-pretrained models on two one-dimensional benchmark functions.
The Forrester function~\citep{forrester2008engineering} and Gramacy--Lee function~\citep{gramacy2012cases} are
\[
f_{\rm F}(x)=(6x-2)^2\sin(12x-4),\quad x\in[0,1],
\qquad
f_{\rm GL}(x)=\frac{\sin(10\pi x)}{2x}+(x-1)^4,\quad x\in[0.5,2.5].
\]
Their minimizers are near $0.7572$ and $0.5486$, respectively.
Both input domains are mapped to $[-2,2]$ before being passed to the neural models.

\paragraph{Sequential evaluation.}
Every trial starts from the same 10 noiseless observations for all methods, followed by 50 acquisitions on a fixed candidate grid.
Outputs are standardized using the initial observations, and this transformation remains fixed throughout the trial.
At acquisition step $t$, let $f_t^{\min}$ be the best observed objective value and let $Y_t(x)$ have the method's current predictive distribution at candidate $x$.
Expected Improvement (EI) selects
\[
\label{eq:tnp_bo_ei}
\operatorname{EI}_t(x)=\E[(f_t^{\min}-Y_t(x))_+],
\qquad
x_{t+1}=\argmax_x\operatorname{EI}_t(x),
\]
where $(a)_+=\max\{a,0\}$.
The noiseless observation $(x_{t+1},f(x_{t+1}))$ is then appended to the context.
For Wrapper, EI is computed directly under the terminal Gaussian mixture in \cref{eq:gaussian-mixture}, using both variation across trajectories and the predictive variance of each component.
At each acquisition, the wrapper continuation horizon equals the current context size.
Its scale is calibrated offline on independent RBF GP tasks and remains fixed throughout the optimization episode.
GP uses EI with a Gaussian process surrogate, whereas \texttt{random} selects acquisition points randomly from the same candidate grid.
The evaluation comprises 100 paired trials per benchmark across four seeds.

\paragraph{Metrics.}
For $f^\star=\min_x f(x)$, simple regret after $t$ acquisitions is $r_t=f_t^{\min}-f^\star$.
We report the mean final regret $r_{50}$ and the mean cumulative regret-curve area,
\[
\label{eq:tnp_bo_area}
\mathrm{Area}=\sum_{t=0}^{50}r_t.
\]
Both quantities are computed in the native objective scale and averaged over the 100 paired trials, with lower values indicating better optimization.

\FloatBarrier

\paragraph{Results.}
GP, included as a reference, attains the lowest final regret and Area on both benchmarks (\cref{tab:main:tnp_bo}).
Among the neural forecasters, Wrapper achieves the lowest Area on Forrester, although several baselines attain lower final regret.
On Gramacy--Lee, it attains the lowest final regret and the second-lowest Area among them.
Relative to \texttt{raw}, Wrapper lowers the mean Area on both benchmarks, from $5.300$ to $2.434$ and from $7.584$ to $7.005$.
Thus, final performance and the speed of improvement along the optimization trajectory need not produce the same ranking.
These results complement the predictive and coverage evaluations by assessing decisions based on the full predictive mixture, without modifying the frozen forecaster.

\subsection{Martingale CLT Diagnostics}
\label{app:tnp_clt}

We examine sensitivity to the initial context size in the finite-sample diagnostics associated with \cref{thm:wrapper_clt}.
The RBF and Mat\'ern-$5/2$ GP evaluations use $n\in\{32,64,128,256,512,1024,2048\}$ and $H=8n$, keeping the continuation-to-context ratio fixed as $n$ increases.
The theorem concerns the unprojected natural-parameter update.
We retain the normalization $r_n$ from \cref{eq:r_n} and denote the forecaster's predictive variance by $\sigma_{n,j}^2$.

\paragraph{Moment condition.}
For $Y_{j+1}=\mu_{n,j}+\sigma_{n,j}\xi_{j+1}$ with $\xi_{j+1}\sim\gN(0,1)$, the standardized Gaussian score satisfies
\[
\left\|\Psi_{n,j}^{-1/2}S_{n,j+1}\right\|_2^2
=
\xi_{j+1}^2+\frac{(\xi_{j+1}^2-1)^2}{2}.
\]
Consequently,
\[
\E\left[\left\|\Psi_{n,j}^{-1/2}S_{n,j+1}\right\|_2^4\bgiven\gG_{n,j}\right]=28.
\]
The moment condition in \cref{assm:moment} therefore holds with $\delta=2$ and a state-independent bound, for every context size in this Gaussian construction.

\paragraph{Finite-$n$ martingale covariance.}
Let $C_0$ denote the observed context of size $n$ and define
\[
X_{n,H}=\frac{\lambda_{n,H}-\lambda_{n,0}}{r_n},
\qquad
A_{n,H}=\sum_{j=0}^{H-1}\gamma_{n,j}^2\Lambda_{n,j}.
\]
For the unprojected process, conditionally centered increments with covariance $\gamma_{n,j}^2\Lambda_{n,j}$ give the finite-horizon identity
\[
\label{eq:tnp_clt_covariance}
\operatorname{Cov}(X_{n,H}\mid C_0)
=
\frac{1}{r_n^2}\E[A_{n,H}\mid C_0].
\]
We estimate the two sides separately from the terminal displacements and accumulated predictable quadratic variations.
Writing $V_{n,H}=r_n^{-2}\E[A_{n,H}\mid C_0]$, let $V_{n,H}v_{n,k}=\omega_{n,k}v_{n,k}$ with unit eigenvectors and $\omega_{n,1}\geq\omega_{n,2}$.
The principal-variance comparison evaluates the empirical variance along each $v_{n,k}$ against the corresponding predictable variance $\omega_{n,k}$.

\begin{figure}[htbp]
    \centering
    \includegraphics[width=0.84\linewidth]{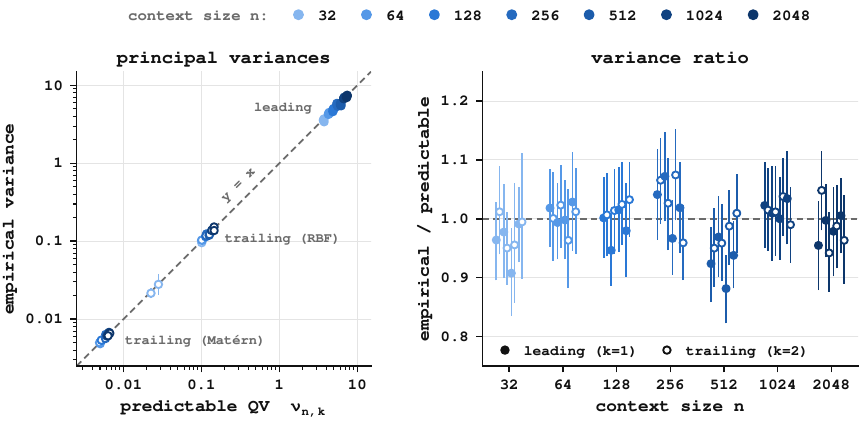}
    \caption{
    Finite-$n$ covariance diagnostics across initial context sizes, with $H=8n$.
    Left: empirical endpoint variances along the eigenvectors of the normalized expected predictable quadratic variation versus the corresponding eigenvalues.
    Leading and trailing denote the directions with the largest and smallest predictable principal variances.
    Right: empirical-to-predictable variance ratios across $n$.
    }
    \label{fig:tnp_clt_cov_qv}
\end{figure}

\cref{fig:tnp_clt_cov_qv} shows close agreement between the empirical and predictable principal variances despite their substantially different scales.
The variance ratios remain near one across the evaluated context sizes, supporting the finite-horizon covariance identity in \cref{eq:tnp_clt_covariance}.
\FloatBarrier

\paragraph{Gaussian shape across context sizes.}
For each $n$, we estimate $\widehat\Sigma_{n,H}$ from a separate subset of normalized terminal displacements and whiten held-out trajectories as $W_{n,H}^{(s)}=\widehat\Sigma_{n,H}^{-1/2}X_{n,H}^{(s)}$.
The held-out displacements are not empirically recentered.
Because the whitening uses the estimated covariance $\widehat\Sigma_{n,H}$, these shape diagnostics do not depend on the choice of normalization $r_n$.
Directional Q--Q curves compare their projected quantiles with the standard normal, while radial containment compares $\|W_{n,H}^{(s)}\|_2^2$ with a $\chi_2^2$ reference.
The latter is the fraction of held-out trajectories inside each reference ball, not the repeated-context coverage of a fixed latent target.

\begin{figure}[htbp]
    \centering
    \includegraphics[width=0.84\linewidth]{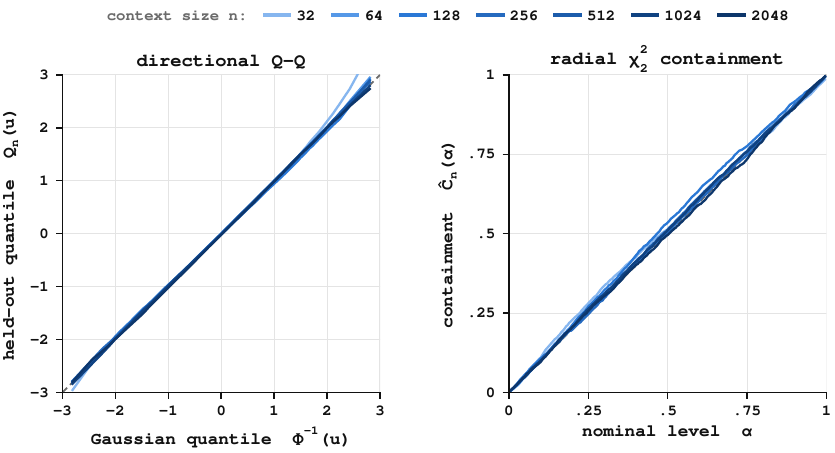}
    \caption{
    Held-out Gaussian-shape diagnostics across initial context sizes, with $H=8n$.
    Left: directional Q--Q curves after covariance whitening.
    Right: empirical radial containment against the $\chi_2^2$ reference.
    Colors distinguish $n\in\{32,64,128,256,512,1024,2048\}$.
    }
    \label{fig:tnp_clt_gaussian_shape}
\end{figure}

\cref{fig:tnp_clt_gaussian_shape} shows approximate agreement with the Gaussian reference across the evaluated context-size range.
The projected quantiles generally follow the reference line, and radial containment remains close to the nominal levels.
However, the normalized predictable quadratic variation does not stabilize to a common matrix over this range, even as the comparison extends to $n=2048$.
These context-size results are finite-horizon diagnostics: they support the finite-$n$ covariance identity and an approximately Gaussian endpoint shape, but they are not a verification of the common limiting covariance required by \cref{assm:vs}.
\FloatBarrier

\clearpage
\section{Gaussian Oracle with Continuation Drift}
\label{app:gauss_oracle}

Convergence and a martingale CLT do not by themselves imply calibrated uncertainty: calibration also requires appropriate centering and scale.
To examine what the wrapper's centering contributes when the true posterior is known, we use a conjugate Gaussian model in which parameters and data are sampled from the model itself.
The forecasters include the exact Bayesian posterior predictive and a deliberately incoherent variant whose continuation drifts.

\paragraph{Model and forecasters.}
We draw $\theta\sim\gN(0,1)$ and observations $y_i\mid\theta\sim\gN(\theta,1)$, with an observed context of size $n=64$.
After $k$ observations, the posterior is $\gN(m_k,v_k)$ with $v_k=(1+k)^{-1}$, and the posterior predictive is $\gN(m_k,1+v_k)$.
We consider three forecasters:
\begin{itemize}
    \item \emph{Coherent}: the exact posterior predictive, updated by Bayes' rule along each continuation.
    \item \emph{Continuation drift}: at the $j$th continuation step, the predictive mean is shifted to $m_{n+j}+2\sqrt{v_n}\,j/H$, so that it moves by two posterior standard deviations over the horizon. This forecaster is not coherent.
    \item \emph{Biased initial value}: an exact Bayesian forecaster under a misspecified prior mean, chosen so that its initial predictive mean is two posterior standard deviations away from $m_n$. It is coherent but wrongly initialized.
\end{itemize}
Each continuation appends $H=n$ draws from the forecaster, with one wrapper update per draw and $S=256$ trajectories per context.
Coverage is the frequency with which the nominal $95\%$ Mahalanobis region of \cref{app:coverage}, built from the $S$ terminal predictive means, contains the true $\theta$.
It is averaged over $10{,}000$ independent contexts, each with its own $\theta$ drawn from the prior.

\paragraph{Methods.}
\texttt{resample} uses the terminal predictive means of the continuation.
Wrapper is the projected update of \cref{subsec:proj-update} with the step-size rule in \cref{eq:step_size}, and DP-Wrapper is the fixed-precision variant of \cref{sec:dp-wrapper}.
For each wrapper, the scale $c$ is fixed on $1{,}000$ separate calibration contexts from the coherent model, so that the mean terminal variance matches the mean posterior variance $v_n$.
The resulting values are $c=1.333$ for Wrapper and $c=1.458$ for DP-Wrapper, and they are held fixed for all forecasters.
As references, we report the exact posterior $\gN(m_n,v_n)$ and the exact continuation law $\gN(m_n,v_n-v_{n+H})$ of the posterior mean.

\begin{table}[htbp]
\centering
\caption{
Conjugate Gaussian oracle ($n=H=64$, $S=256$, $10{,}000$ independent contexts per column, $\theta$ drawn from the prior).
Entries are empirical coverage of nominal $95\%$ regions for $\theta$, with the mean RMS radius in parentheses.
}
\label{tab:app:gauss_oracle}
\small
\setlength{\tabcolsep}{8pt}
\begin{tabular}{lccc}
\toprule
Method & Coherent & Continuation drift & Biased initial value \\
\midrule
Exact posterior & 0.944 (0.243) & 0.949 (0.243) & 0.947 (0.243) \\
Exact continuation & 0.836 (0.171) & 0.834 (0.171) & 0.828 (0.171) \\
\midrule
\texttt{resample} & 0.833 (0.171) & 0.109 (0.171) & 0.270 (0.171) \\
DP-Wrapper & 0.941 (0.243) & 0.943 (0.243) & 0.482 (0.242) \\
Wrapper & 0.938 (0.243) & 0.946 (0.248) & 0.481 (0.241) \\
\bottomrule
\end{tabular}
\end{table}

\paragraph{Results.}
\cref{tab:app:gauss_oracle} summarizes the results.
Under the coherent forecaster, \texttt{resample} reproduces the exact continuation law, which is narrower than the posterior because the continuation is finite, and both wrappers reach coverage close to that of the exact posterior.
Under continuation drift, the terminal mean of \texttt{resample} is shifted by about $0.32$ on average, and its coverage falls to $0.109$.
The wrappers remain centered at the initial prediction and keep coverage at $0.946$ (Wrapper) and $0.943$ (DP-Wrapper), close to the exact posterior ($0.949$).
This is the situation the wrapper is designed for: its conditional centering protects the uncertainty region from drift that accumulates along the continuation.

The wrapper does not correct an initial prediction that is itself wrong.
With a biased initial value, every method centered at the forecaster's prediction undercovers, with coverage between $0.27$ and $0.48$, while the exact posterior is unaffected.
The wrappers leave predictive scores essentially unchanged: the CRPS and NLL of their terminal mixtures differ from those of the initial predictive by at most $10^{-4}$ and $10^{-3}$, respectively.

\clearpage
\section{TabPFN Experiments}
\label{app:tabpfn}

This section supplements \cref{subsec:tabpfn_experiments} with model and dataset details, the calibration of the wrapper scale, stability, predictive, and coverage results, results with the default TabPFN, martingale CLT diagnostics, ablations, and proofs of the propositions.
We use the minimal categorical natural parameters defined
in Section~\ref{sec:methods}.
Let $C_N^{(\ell)}$ denote the terminal context of trajectory $\ell\in\{1,\dots,L\}$ after
$N$ additional observations, and let $M$ be the number
of wrapper updates determined by the readout schedule.
For a fixed query $x^\star$, we write
\[
\eta_{N,k}^{(\ell)}
=h_k(C_N^{(\ell)},x^\star),
\qquad
\theta_{N,k}^{(\ell)}
=\log\frac{q_{\mathrm{TabMGP}}^{(\ell)}(k\mid x^\star)}
               {q_{\mathrm{TabMGP}}^{(\ell)}(K\mid x^\star)},
\qquad
\lambda_{M,k}^{(\ell)}
=\log\frac{q_{\mathrm{wrapper}}^{(\ell)}(k\mid x^\star)}
               {q_{\mathrm{wrapper}}^{(\ell)}(K\mid x^\star)},
\quad k<K.
\]
Here, $\eta_N^{(\ell)}$ is the terminal natural parameter of \texttt{resample}, $\theta_N^{(\ell)}$ is the natural parameter of the TabMGP predictive at the query, and $\lambda_M^{(\ell)}$ is the terminal wrapper natural parameter.
The \texttt{raw} baseline uses the initial forecaster
prediction without continuation.

\subsection{Models and Datasets}
\label{app:pfn_model}
\label{subsec:pfn_model}

\paragraph{Model}
We fine-tune the pretrained TabPFN-3.5 classifier on
synthetic context--query episodes using observed class
labels for both context inputs and query supervision.
Validation evaluates predictions against the known
ground-truth conditional PMFs $q^\star$:
\[
\mathcal L_{\mathrm{valid}}
=
\frac1{|\mathcal Q|}
\sum_{x\in\mathcal Q}
\mathrm{KL}\!\left(
q^\star(\cdot\mid x)
\,\middle\|\,
q_{\mathrm{TabPFN}}(\cdot\mid x,C)
\right),
\qquad
\mathcal L_{\mathrm{train}}
=
-\frac1{|\mathcal Q|}
\sum_{(x,y)\in\mathcal Q}
\log q_{\mathrm{TabPFN}}(y\mid x,C).
\]
Each epoch contains 20 independently generated episodes per data-generating process (DGP), with context sizes cycled over $\{50,100,200,500\}$ and 64 query points per episode.
We train for at most 75 epochs using AdamW with a constant learning rate of $10^{-5}$, weight decay $0.01$, and gradient-norm clipping at $1.0$.
Validation is performed every 100 optimizer updates on a fixed independently generated set containing four episodes per DGP--context-size combination and 128 queries per episode.
We retain the checkpoint with the lowest mean validation KL, averaged equally across DGP--context-size combinations.
Training stops after eight consecutive validation checks without an improvement exceeding $10^{-5}$.

\paragraph{Dataset}
Our synthetic benchmarks are designed to distinguish recognition of class structure from recovery of the full conditional distribution.
The rule-based setups define an explicit class rule $g(x)$ and apply symmetric label noise:
\[
q_k^\star(x)=
\begin{cases}
1-\varepsilon, & k=g(x),\\
\varepsilon/(K-1), & k\neq g(x),
\end{cases}
\qquad \varepsilon=0.49.
\]
The remaining setups define smooth conditional probabilities using logistic, mixture-CDF, softmax, or Gaussian-mixture constructions. Table~\ref{tab:datasets} shows the exact datasets and applied hyperparameters.
The real-data benchmarks span different domains and include both approximately linear and more complex nonlinear classification structure.

\begin{table*}[t]
\centering
\small
\setlength{\tabcolsep}{4pt}
\renewcommand{\arraystretch}{1.25}

\begin{tabularx}{\textwidth}{
    >{\raggedright\arraybackslash}p{0.12\textwidth}
    >{\raggedright\arraybackslash}p{0.23\textwidth}
    >{\raggedright\arraybackslash}X
}
\hline
Group & Dataset & Data construction or task description \\
\hline

Synthetic: rule-based
& Axis bins
& \(X^\star\sim\mathrm{Unif}([-1,1]^D)\).
  \newline
  \(g(x)=\min\{K,\,1+\lfloor K(x_1+1)/2\rfloor\}\). \\

& Coordinate argmax
& \(X^\star\sim\mathcal{N}(0,I_D)\).
  \newline
  \(g(x)=\operatorname*{arg\,max}_{1\leq k\leq K}x_k\). \\

& Disjoint boxes
& \(J\sim\mathrm{Unif}\{1,\ldots,K\}\), \(X^\star=a_J+U\).
  \newline
  \(U\sim\mathrm{Unif}([-0.25,0.25]^D)\).
  \newline
  \(a_k=3(k-(K+1)/2)e_1\).
  \newline
  \(g(x)=\operatorname*{arg\,min}_k\|x-a_k\|_2\). \\

& Linear argmax
& \(X^\star\sim\mathcal{N}(0,I_D)\),
  \(g(x)=\operatorname*{arg\,max}_k w_k^\top x\).
  \newline
  \(w_k=(\cos\phi_k,\sin\phi_k,0,\ldots,0)^\top\).
  \newline
  \(\phi_k=2\pi(k-1)/K\). \\

& One-hot copy
& \(J\sim\mathrm{Unif}\{1,\ldots,K\}\), \(X^\star=e_J+U\).
  \newline
  \(U\sim\mathrm{Unif}([-0.1,0.1]^D)\).
  \newline
  \(g(x)=\operatorname*{arg\,max}_{1\leq k\leq K}x_k\). \\

\hline
Synthetic: smooth
& Logistic
& \(X^\star\sim\mathrm{Unif}([-1,1]^D)\).
  \newline
  \(\beta_j\overset{\mathrm{iid}}{\sim}\mathrm{Unif}[-2,3]\),
  \(p(x)=\sigma(\beta^\top x)\).
  \newline
  \(q^\star(x)=(1-p(x),p(x))\). \\

& Mixture-CDF ($K=2$)
& \(X^\star\sim\mathrm{Unif}([-1,1]^D)\).
  \newline
  \(\beta_j\overset{\mathrm{iid}}{\sim}\mathrm{Unif}[-2,3]\).
  \newline
  \(p(x)=0.7\Phi(\beta^\top x+1)+0.3\Phi(\beta^\top x-2)\).
  \newline
  \(q^\star(x)=(1-p(x),p(x))\). \\

& Softmax
& \(X^\star\sim\mathcal{N}(0,I_D)\).
  \newline
  \(\widetilde\beta_k\overset{\mathrm{iid}}{\sim}
    \mathcal{N}(0,(1.5^2/D)I_D)\).
  \newline
  \(\beta_k=\widetilde\beta_k-K^{-1}\sum_j\widetilde\beta_j\).
  \newline
  \(\displaystyle
    q_k^\star(x)=
    \frac{\exp(\beta_k^\top x)}
         {\sum_j\exp(\beta_j^\top x)}\). \\

& GMM (\(K=8\))
& \(J\sim\mathrm{Unif}\{1,\ldots,K\}\).
  \newline
  \(X^\star\mid J=k\sim\mathcal{N}(\mu_k,I_D)\).
  \newline
  The means form a centered, randomly oriented regular simplex,
  with \(\|\mu_k-\mu_j\|_2=2.5\) for \(k\neq j\).
  \newline
  \(\displaystyle
    q_k^\star(x)=
    \frac{\exp(-\|x-\mu_k\|_2^2/2)}
         {\sum_j\exp(-\|x-\mu_j\|_2^2/2)}\). \\

\hline
Real
& Blood (OpenML~1464)
& Blood-donation classification. \\
& MONK's Problems 2 (OpenML~334)
& Classification based on combinations of categorical attributes. \\
& Page Blocks (OpenML~30)
& Document-layout block classification. \\
& Phoneme (OpenML~1489)
& Speech-phoneme classification. \\
& Satimage (OpenML~182)
& Satellite-image land-cover classification. \\
& Vehicle (OpenML~54)
& Vehicle classification from silhouette features. \\
& Waveform 5000 (OpenML~60)
& Waveform-class recognition. \\
& Wine (OpenML~40498)
& Wine classification from chemical measurements. \\
& Yeast (OpenML~181)
& Protein-localization classification. \\
\hline
\end{tabularx}

\caption{
Synthetic constructions and real-data benchmarks. The default rollout setup is $(C,B,R,L)=(50,10,500,100)$, where $C$ is the initial context size, $B$ the block size between readouts, $R$ the number of appended observations, and $L$ the number of trajectories. Softmax, GMM, and the real datasets use $C=200$, and $D$ denotes the covariate dimension.}
\label{tab:datasets}
\end{table*}

\paragraph{Motivation for fine-tuning.}
The default TabPFN exhibits substantial initial prediction
error together with limited variation across predictive
rollouts, motivating fine-tuning.
For a fixed query, we define
\[
\bar q_\eta
:=\frac1L\sum_{\ell=1}^{L}q_{\eta_N^{(\ell)}},
\qquad
K_{\mathrm{init}}
:=D_{\mathrm{KL}}(q^\star\|q_{\eta_0}),
\qquad
K_{\mathrm{term}}
:=D_{\mathrm{KL}}(q^\star\|\bar q_\eta),
\qquad
D_\eta
:=\frac1L\sum_{\ell=1}^{L}
D_{\mathrm{KL}}\!\left(q_{\eta_N^{(\ell)}}\middle\|\bar q_\eta\right).
\]
Table~\ref{tab:finetuning_diagnostics} summarizes these
quantities, averaged over the 100 queries of one initial context per task.
The combination of initial error and limited rollout
dispersion is consistent with uncertainty regions that
fail to encompass the true parameter.
Correspondingly, Table~\ref{tab:default_coverage}
shows severe undercoverage for $\eta$.
Although $\theta$ achieves high coverage in several
settings, it often requires substantially larger regions.

Fine-tuning reduces initial KL across all reported datasets
and increases rollout dispersion in all but One-hot copy.
Table~\ref{tab:finetuned_coverage} shows substantial
improvements in $\eta$ coverage and markedly smaller
$\theta$ regions.
The wrapper achieves coverage near or above the nominal
$0.95$ level in most settings, although performance is
not uniformly improved. These comparisons support fine-tuning as a
means of improving the starting predictor and its
resampling uncertainty, without attributing coverage
improvements to initial KL divergence alone.
Fine-tuning changes the common forecaster shared by all methods. The wrapper itself requires no training.
\Cref{app:tabpfn_default} shows that, with the default TabPFN, the wrapper still improves predictive NLL on two synthetic tasks and coverage on One-hot copy, while poor initial predictions limit coverage on Linear argmax for every method.

\begin{table*}[t]
\centering
\captionsetup{font=small,skip=4pt}

\caption{Initial and terminal prediction error and rollout
dispersion of $\eta$ before and after fine-tuning.
D and F denote default and fine-tuned TabPFN, respectively.
Coverage is that of the $A=16$ directional region for $\eta$
(\cref{app:epistemic_frequentist}), which differs slightly from the
Mahalanobis coverage in \cref{tab:default_coverage,tab:finetuned_coverage}.}
\label{tab:finetuning_diagnostics}

{\small
\setlength{\tabcolsep}{5pt}
\begin{adjustbox}{max width=\textwidth}
\begin{tabular}{lcccccccc}
\toprule
& \multicolumn{2}{c}{Initial KL}
& \multicolumn{2}{c}{Terminal KL}
& \multicolumn{2}{c}{Dispersion}
& \multicolumn{2}{c}{Coverage} \\
\cmidrule(lr){2-3}
\cmidrule(lr){4-5}
\cmidrule(lr){6-7}
\cmidrule(lr){8-9}
Dataset & D & F & D & F & D & F & D & F \\
\midrule
Mixture-CDF ($K=2$)
& 0.1132 & 0.0769 & 0.0886 & 0.0824
& 0.0074 & 0.0471 & 0.3100 & 0.7600 \\
Logistic ($K=2$)
& 0.1708 & 0.0716 & 0.1082 & 0.0583
& 0.0099 & 0.0454 & 0.3100 & 0.8500 \\
Axis bins
& 0.2620 & 0.0775 & 0.4092 & 0.3089
& 0.0114 & 0.0994 & 0.0000 & 0.8000 \\
Coordinate argmax
& 0.4179 & 0.2536 & 0.4050 & 0.3083
& 0.0240 & 0.0999 & 0.0000 & 0.6900 \\
Disjoint boxes
& 0.2525 & 0.0044 & 0.3729 & 0.0294
& 0.0116 & 0.0597 & 0.0000 & 1.0000 \\
Linear argmax
& 0.3437 & 0.1995 & 0.3315 & 0.3262
& 0.0245 & 0.1033 & 0.0000 & 0.6100 \\
One-hot copy
& 0.2687 & 0.0040 & 0.2805 & 0.0003
& 0.0701 & 0.0049 & 0.3700 & 1.0000 \\
Softmax
& 0.1249 & 0.1216 & 0.1390 & 0.1147
& 0.0289 & 0.0731 & 0.1800 & 0.6000 \\
\bottomrule
\end{tabular}
\end{adjustbox}
}

\bigskip

\begin{minipage}[t]{0.49\textwidth}
\centering
\captionof{table}{Coverage and region size with default
TabPFN.}
\label{tab:default_coverage}

\scriptsize
\setlength{\tabcolsep}{2.5pt}
\begin{adjustbox}{max width=\linewidth}
\begin{tabular}{lcccccc}
\toprule
& \multicolumn{2}{c}{$\lambda$}
& \multicolumn{2}{c}{$\eta$}
& \multicolumn{2}{c}{$\theta$} \\
\cmidrule(lr){2-3}
\cmidrule(lr){4-5}
\cmidrule(lr){6-7}
Dataset & Rate & Size & Rate & Size & Rate & Size \\
\midrule
Mixture-CDF ($K=2$)
& 0.550 & 1.359 & 0.310 & 0.680
& \textbf{1.000} & \textbf{12.789} \\
Logistic ($K=2$)
& 0.460 & 1.475 & 0.310 & 0.738
& 0.500 & 28.837 \\
Axis bins
& 0.310 & 1.907 & 0.000 & 0.953
& 0.570 & 64.500 \\
Coordinate argmax
& 0.350 & 2.938 & 0.000 & 1.469
& \textbf{1.000} & \textbf{27.700} \\
Disjoint boxes
& 0.160 & 1.779 & 0.000 & 0.889
& \textbf{1.000} & \textbf{42.796} \\
Linear argmax
& 0.260 & 2.795 & 0.000 & 1.398
& \textbf{1.000} & \textbf{142.037} \\
One-hot copy
& \textbf{0.970} & \textbf{4.636}
& 0.340 & 2.318
& \underline{1.000} & \underline{55.010} \\
Softmax
& 0.800 & 3.239 & 0.110 & 1.619
& \textbf{0.990} & \textbf{4.050} \\
\bottomrule
\end{tabular}
\end{adjustbox}
\end{minipage}
\hfill
\begin{minipage}[t]{0.49\textwidth}
\centering
\captionof{table}{Coverage and region size with fine-tuned
TabPFN.}
\label{tab:finetuned_coverage}

\scriptsize
\setlength{\tabcolsep}{2.5pt}
\begin{adjustbox}{max width=\linewidth}
\begin{tabular}{lcccccc}
\toprule
& \multicolumn{2}{c}{$\lambda$}
& \multicolumn{2}{c}{$\eta$}
& \multicolumn{2}{c}{$\theta$} \\
\cmidrule(lr){2-3}
\cmidrule(lr){4-5}
\cmidrule(lr){6-7}
Dataset & Rate & Size & Rate & Size & Rate & Size \\
\midrule
Mixture-CDF ($K=2$)
& 0.890 & 3.702 & 0.760 & 1.851
& 0.880 & 2.947 \\
Logistic ($K=2$)
& \underline{1.000} & \underline{3.486}
& 0.850 & 1.743
& \textbf{1.000} & \textbf{2.802} \\
Axis bins
& \textbf{1.000} & \textbf{4.581}
& 0.810 & 2.290 & 0.800 & 4.339 \\
Coordinate argmax
& \textbf{0.960} & \textbf{4.580}
& 0.690 & 2.290 & 0.930 & 4.657 \\
Disjoint boxes
& \underline{1.000} & \underline{2.999}
& \textbf{1.000} & \textbf{1.500}
& 0.670 & 3.594 \\
Linear argmax
& \textbf{0.960} & \textbf{4.402}
& 0.630 & 2.201 & 0.890 & 4.505 \\
One-hot copy
& \underline{0.990} & \underline{2.838}
& \textbf{1.000} & \textbf{1.419}
& 1.000 & 4.128 \\
Softmax
& \textbf{0.990} & \textbf{4.721}
& 0.610 & 2.360 & 0.830 & 2.959 \\
\bottomrule
\end{tabular}
\end{adjustbox}
\end{minipage}

\medskip
{\scriptsize
For the coverage tables, bold and underline indicate
the smallest and second-smallest Size among methods
with empirical Rate $\ge0.94$, respectively.
}

\end{table*}

\subsection{Calibration of the Wrapper Update Scale}
\label{app:calibration_c}

In \cref{eq:step_size}, \(c\) controls the global scale of the wrapper updates.
In our original evaluation, \(c=2\) was selected from \(\{0.5,1,2,4\}\) using separate validation data.
Alternatively, \(c\) can be set through the ratio \(\rho\) of the wrapper dispersion to the terminal forecaster dispersion. We use \(\rho=4\), chosen by the coverage--size trade-off on held-out calibration data.

Because \(c\) enters the step size multiplicatively and the wrapper does not alter the continuation or the auxiliary draws, the terminal wrapper parameter is affine in \(c\).
For a reference scale \(c_0>0\),
\[
\lambda_M^{(\ell)}(c)
=
\lambda_0+\frac{c}{c_0}
\bigl(\lambda_M^{(\ell)}(c_0)-\lambda_0\bigr),
\]
so a single rollout ensemble at \(c_0\) determines the wrapper for every \(c\).
For \(L\) trajectories, define the wrapper and terminal forecaster dispersions
\[
V_\lambda(c)
:=\frac{1}{L}\sum_{\ell=1}^{L}
\bigl\|\lambda_M^{(\ell)}(c)-\bar\lambda_M(c)\bigr\|_2^2,
\qquad
V_\eta
:=\frac{1}{L}\sum_{\ell=1}^{L}
\bigl\|\eta_N^{(\ell)}-\bar\eta_N\bigr\|_2^2,
\]
where bars denote ensemble means.
Then \(V_\lambda(c)=(c/c_0)^2V_\lambda(c_0)\), so the scale
\[
c_\rho
=
c_0\sqrt{\frac{\rho V_\eta}{V_\lambda(c_0)}}
\qquad\text{satisfies}\qquad
V_\lambda(c_\rho)=\rho V_\eta .
\]
Since the RMS ellipsoid radius of \cref{app:coverage} scales with the square root of the trace of the covariance, \(\rho=4\) gives a wrapper region with twice the RMS radius of the \texttt{resample} region.
In the independent-context evaluations of \cref{app:tabpfn_indep}, \(V_\eta\) and \(V_\lambda(c_0)\) are averaged over 30 separate calibration contexts, giving one scale per task and checkpoint.
\Cref{app:tabpfn_default} additionally selects \(\rho\) using only observed calibration labels.

\subsection{Experimental Details}
\label{app:exp_detail_pfn}

For each rollout trajectory, we fix $100$ query points
and update their auxiliary natural parameters jointly
online at each readout, monitoring stability over the rollout.
At termination, we evaluate predictive performance and
uncertainty quantification using the terminal samples
across trajectories, separately for each query.
Each setup in \cref{tab:predictive-all,tab:default_coverage,tab:finetuned_coverage} uses a single initial context with 100 query points.
The reported coverage is therefore the fraction of the 100 queries of that context whose true natural parameter lies in the region, conditional on the initial context, rather than an average over independently sampled contexts.
Coverage across independent initial contexts is reported in \cref{app:tabpfn_indep}.

\paragraph{Stability}
We examine finite-rollout behavior motivated by Theorems~\ref{thm:natural_parameter_martingale} and~\ref{thm:unconstrained_wrapper_dist_convergence} in the categorical setting.
The former establishes almost-sure convergence of the wrapper natural parameter and conditional centering, $\mathbb{E}[\lambda_\infty\mid\mathcal{G}_0]=\lambda_0$, while the latter establishes convergence of the induced distributions in total variation.

For $L$ rollout trajectories initialized from the same context, we evaluate
\[
\begin{aligned}
\widehat C_m^\lambda(W)
&:=
\frac{1}{L}\sum_{\ell=1}^{L}
\max_{m\leq r<s\leq m+W}
\frac{\|\lambda_r^{(\ell)}-\lambda_s^{(\ell)}\|_1}{d},\\
\widehat U_m^\lambda
&:=
\frac{1}{d}
\left\|
\frac{1}{L}\sum_{\ell=1}^{L}\lambda_m^{(\ell)}
-\lambda_0
\right\|_1,\\
\widehat C_m^q(W)
&:=
\frac{1}{L}\sum_{\ell=1}^{L}
\max_{m\leq r<s\leq m+W}
D_{\mathrm{TV}}\!\left(
q_{\lambda_r^{(\ell)}},
q_{\lambda_s^{(\ell)}}
\right),
\end{aligned}
\]
where $d=K-1$ and $W\geq1$ is the local window length. We fix $W=1$ for convenience.
The corresponding diagnostics can also be computed for the base forecaster $\eta_m^{(\ell)}$.

\begin{figure}[t]
    \centering
    \includegraphics[width=\linewidth]{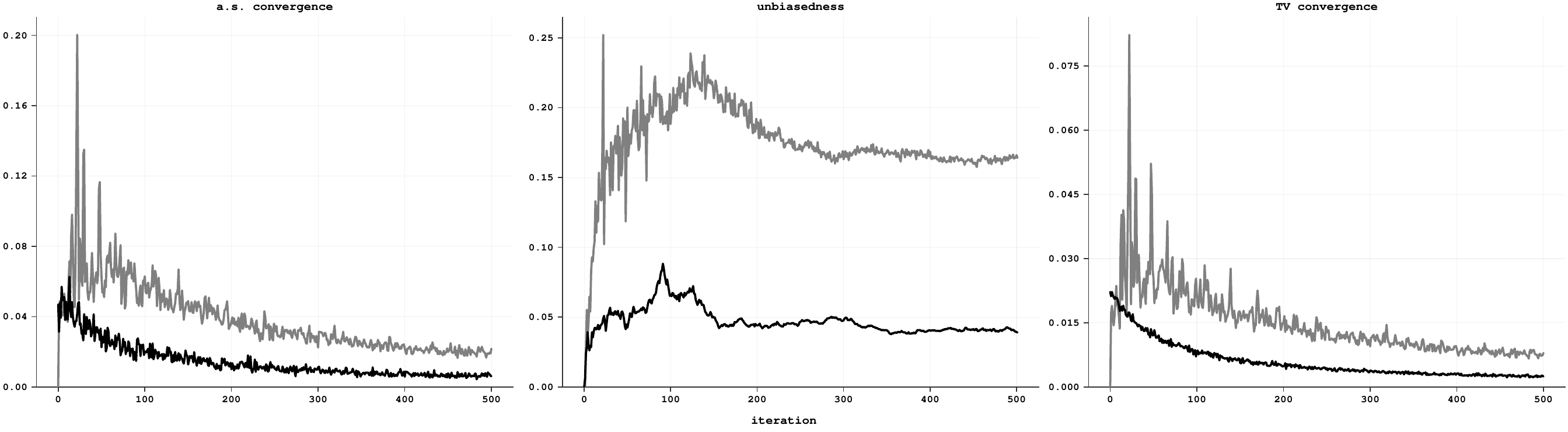}
    \caption{
    Finite-rollout stability of the wrapper natural parameter
    $\lambda$ (black) and the base forecaster natural parameter
    $\eta$ (gray).
    The terminal TabMGP readout $\theta$ is omitted because it is defined only after completion of the rollout.
    From left to right, the panels show the local variation $\widehat C_m^\lambda(W)$ in natural-parameter space (a.s.\ convergence), the ensemble-centering error (unbiasedness), and the local variation $\widehat C_m^q(W)$ in probability space (TV convergence) along the rollout, for one query of Coordinate argmax with block size $B=1$ and $W=1$.
    }
    \label{fig:represent_stab}
\end{figure}

Figure~\ref{fig:represent_stab} shows a representative comparison.
The wrapper exhibits decreasing local variation in both natural parameter and probability spaces, together with a smaller ensemble-centering error than the base forecaster.
These observations are consistent with the martingale convergence and centering in \cref{thm:natural_parameter_martingale} and the distributional convergence in \cref{thm:unconstrained_wrapper_dist_convergence}.

The centering error admits the decomposition
\[
\frac1L\sum_{\ell=1}^{L}\lambda_m^{(\ell)}-\lambda_0
=
\underbrace{
\frac1L\sum_{\ell=1}^{L}
\left(\lambda_m^{(\ell)}-\lambda_\infty^{(\ell)}\right)
}_{\text{finite-rollout error}}
+
\underbrace{
\frac1L\sum_{\ell=1}^{L}\lambda_\infty^{(\ell)}
-\mathbb E[\lambda_\infty\mid\mathcal G_0]
}_{\text{Monte Carlo error}},
\]
where
$\mathbb E[\lambda_\infty\mid\mathcal G_0]=\lambda_0$.
The first term vanishes as $m\to\infty$, while the second
vanishes as $L\to\infty$. Figure~\ref{fig:represent_stab} illustrates this decomposition. A nonzero residual
at fixed $L$ therefore need not indicate a violation of centering.

\paragraph{Predictive Performance}

For each construction $a\in\{\lambda,\eta,\theta\}$, let $a_i^{(\ell)}$ denote the terminal natural parameter for target $i$ on trajectory $\ell$.
We form the ensemble predictive distribution
\[
\bar q_{a,i}
:=
\frac{1}{L}\sum_{\ell=1}^{L}q_{a_i^{(\ell)}}.
\]
All predictive metrics are evaluated on this ensemble distribution in probability space rather than averaged over individual trajectory predictions.

We report classification accuracy and negative log likelihood (NLL). For the synthetic tasks, the true PMF $q_i^\star$ additionally allows us to report $D_{\mathrm{KL}}(q_i^\star\Vert\bar q_{a,i})$ as a measure of recovery.

Table~\ref{tab:predictive-all} compares the ensemble predictors on synthetic and real datasets with the wrapper dispersion fixed at $\rho=4$.
Across the evaluated settings, the wrapper remains close to the base forecaster in predictive performance and improves over \texttt{resample} and TabMGP in several settings.

\begin{table*}[t]
\centering
\caption{Ensemble predictive performance on synthetic and real
datasets with $\rho=4$.
Each metric is ranked separately within each row: higher accuracy and lower NLL and KL are preferred.
Bold and underline indicate the best and second-best results among methods other than \texttt{raw}, respectively.
For synthetic datasets, KL is measured against the known conditional PMF, whereas for real datasets it is measured against the fixed reference-context TabPFN prediction.
}
\label{tab:predictive-all}

\label{exp:synthetic-rho4:predictive:1}
\label{exp:real-rho4:predictive:1}

\begingroup
\textbf{Synthetic datasets}\par\smallskip
\begingroup
\small
\setlength{\tabcolsep}{5pt}
\renewcommand{\arraystretch}{1.15}
\begin{adjustbox}{max width=\linewidth}
\begin{tabular}{lcccccccccccc}
\toprule
& \multicolumn{3}{c}{\texttt{raw}}
& \multicolumn{3}{c}{\texttt{resample}}
& \multicolumn{3}{c}{TabMGP}
& \multicolumn{3}{c}{Wrapper} \\
\cmidrule(lr){2-4}
\cmidrule(lr){5-7}
\cmidrule(lr){8-10}
\cmidrule(lr){11-13}
Dataset
& Acc. & NLL & KL
& Acc. & NLL & KL
& Acc. & NLL & KL
& Acc. & NLL & KL \\
\midrule
Mixture-CDF ($K=2$)
& 0.810 & 0.476 & 0.077
& 0.780 & \textbf{0.478} & \underline{0.082}
& \textbf{0.810} & \underline{0.480} & \textbf{0.078}
& \underline{0.800} & 0.484 & 0.101 \\
Logistic ($K=2$)
& 0.750 & 0.464 & 0.072
& \textbf{0.750} & \textbf{0.443} & \textbf{0.058}
& \underline{0.740} & \underline{0.457} & \underline{0.068}
& \textbf{0.750} & 0.484 & 0.086 \\
Axis bins
& 0.460 & 1.716 & 0.078
& \underline{0.280} & \underline{1.934} & \underline{0.309}
& 0.180 & 2.062 & 0.453
& \textbf{0.450} & \textbf{1.745} & \textbf{0.108} \\
Coordinate argmax
& 0.290 & 1.899 & 0.254
& 0.210 & \underline{1.930} & \underline{0.308}
& \underline{0.230} & 1.981 & 0.347
& \textbf{0.310} & \textbf{1.916} & \textbf{0.282} \\
Disjoint boxes
& 0.410 & 1.839 & 0.004
& \textbf{0.410} & \textbf{1.828} & \underline{0.029}
& \underline{0.170} & 2.131 & 0.418
& \textbf{0.410} & \underline{1.845} & \textbf{0.018} \\
Linear argmax
& 0.320 & 1.869 & 0.199
& \underline{0.200} & \underline{2.005} & \underline{0.326}
& 0.180 & 2.068 & 0.387
& \textbf{0.320} & \textbf{1.878} & \textbf{0.208} \\
One-hot copy
& 0.410 & 1.838 & 0.004
& \textbf{0.410} & \underline{1.846} & \textbf{0.000}
& \textbf{0.410} & 1.893 & 0.012
& \textbf{0.410} & \textbf{1.839} & \underline{0.006} \\
Softmax
& 0.360 & 1.790 & 0.122
& \textbf{0.350} & \underline{1.791} & \underline{0.115}
& \textbf{0.350} & \textbf{1.783} & \textbf{0.114}
& \underline{0.340} & 1.827 & 0.139 \\
\bottomrule
\end{tabular}
\end{adjustbox}
\par
\endgroup

\par
\endgroup

\vspace{1em}

\begingroup
\textbf{Real datasets}\par\smallskip
\begingroup
\small
\setlength{\tabcolsep}{5pt}
\renewcommand{\arraystretch}{1.15}
\begin{adjustbox}{max width=\linewidth}
\begin{tabular}{lcccccccccccc}
\toprule
& \multicolumn{3}{c}{\texttt{raw}}
& \multicolumn{3}{c}{\texttt{resample}}
& \multicolumn{3}{c}{TabMGP}
& \multicolumn{3}{c}{Wrapper} \\
\cmidrule(lr){2-4}
\cmidrule(lr){5-7}
\cmidrule(lr){8-10}
\cmidrule(lr){11-13}
Dataset
& Acc. & NLL & KL
& Acc. & NLL & KL
& Acc. & NLL & KL
& Acc. & NLL & KL \\
\midrule
blood
& 0.730 & 0.545 & 0.015
& \textbf{0.750} & \textbf{0.541} & \textbf{0.009}
& \underline{0.730} & \underline{0.546} & \underline{0.019}
& \underline{0.730} & 0.552 & \underline{0.019} \\
monks\_problems\_2
& 1.000 & 0.054 & 0.007
& \textbf{1.000} & \textbf{0.104} & \textbf{0.036}
& \underline{0.620} & 0.679 & 0.537
& \textbf{1.000} & \underline{0.106} & \underline{0.041} \\
page\_blocks
& 0.930 & 0.325 & 0.173
& 0.900 & 0.524 & 0.364
& \textbf{0.960} & \textbf{0.309} & \textbf{0.183}
& \underline{0.930} & \underline{0.388} & \underline{0.232} \\
phoneme
& 0.890 & 0.346 & 0.102
& \underline{0.860} & \underline{0.365} & \underline{0.120}
& 0.780 & 0.479 & 0.216
& \textbf{0.890} & \textbf{0.361} & \textbf{0.110} \\
satimage
& 0.910 & 0.333 & 0.149
& \underline{0.860} & \underline{0.476} & \underline{0.261}
& 0.850 & 0.490 & 0.291
& \textbf{0.910} & \textbf{0.399} & \textbf{0.208} \\
vehicle
& 0.730 & 0.467 & 0.141
& \underline{0.730} & 0.648 & 0.306
& \textbf{0.750} & \underline{0.500} & \underline{0.187}
& 0.720 & \textbf{0.487} & \textbf{0.159} \\
waveform\_5000
& 0.850 & 0.401 & 0.093
& \underline{0.830} & \textbf{0.423} & \textbf{0.118}
& 0.730 & 0.490 & 0.173
& \textbf{0.840} & \underline{0.444} & \underline{0.139} \\
wine
& 0.530 & 1.310 & 0.291
& \underline{0.520} & 1.397 & 0.372
& 0.500 & \textbf{1.275} & \textbf{0.275}
& \textbf{0.530} & \underline{1.377} & \underline{0.347} \\
yeast
& 0.590 & 1.297 & 0.130
& 0.560 & 1.484 & 0.267
& \underline{0.580} & \textbf{1.329} & \underline{0.177}
& \textbf{0.590} & \underline{1.354} & \textbf{0.172} \\
\bottomrule
\end{tabular}
\end{adjustbox}
\par
\endgroup

\par
\endgroup

\end{table*}

\subsubsection{Frequentist Evaluation of Epistemic Uncertainty}
\label{app:epistemic_frequentist}

Let $\{a^{(\ell)}\}_{\ell=1}^{L}$ denote the terminal samples for $a\in\{\lambda,\eta,\theta\}$, and $a^\star$ denote the natural parameter corresponding to the true class probabilities.
Through the ensemble mean $\hat\mu_a$ and a positive-definite covariance estimate $\hat\Sigma_a$, we construct an uncertainty region, and test whether it contains $a^\star$. \Cref{tab:synthetic-coverage} reports the coverage of the resulting Mahalanobis regions of \cref{app:coverage}. The substantial undercoverage of $\eta$ in several settings motivates a more detailed examination of the directions in which its uncertainty region fails.

\paragraph{Directional Gaussian Regions}
We consider a finite collection of unit vectors $v_1,\ldots,v_A\in\mathbb S^{d-1}$ shared across methods.
For a candidate natural parameter $z$, define
\[
u_a(z)
=
\hat\Sigma_a^{-1/2}(z-\hat\mu_a),
\qquad
M_A(u)
=
\max_{1\leq r\leq A}
|v_r^\top u|.
\]
Each projection measures the standardized discrepancy along one selected direction, and the maximum imposes a joint constraint over all selected directions.

We calibrate this constraint by
\[
G\sim\mathcal N(0,I_d),
\qquad
c_{A,0.95}
=
Q_{0.95}\!\left(
\max_{1\leq r\leq A}|v_r^\top G|
\right),
\]
where $Q_{0.95}$ denotes the $0.95$ quantile.
Using a cutoff estimated by this simulation,
we define the directional region and its size as
\[
\mathcal C_{a,A}^{\mathrm{dir}}
:=
\left\{z:M_A(u_a(z))\le c_{A,0.95}\right\},
\qquad
\operatorname{Size}_{\mathrm{dir}}
:=
\frac1A\sum_{r=1}^{A}
\frac{2c_{A,0.95}}
{\|\hat\Sigma_a^{-1/2}v_r\|_2}.
\]
Note that the size measures the mean thickness,
not the volume or overall radius of the intersection.

\begin{restatable}[Exact Gaussian calibration]{prop}{gaussianCalibration}
\label{prop:directional_gaussian_calibration}
Let $G\sim\mathcal N(0,I_d)$, and let $v_1,\ldots,v_A$
be fixed unit vectors.
For the exact Gaussian quantile $c_{A,0.95}$,
\[
\Pr\!\left(
\max_{r\leq A}|v_r^\top G|
\leq c_{A,0.95}
\right)
=
0.95.
\]
\end{restatable}

\begin{restatable}[Mahalanobis limit]{prop}{mahalanobisLimit}
\label{prop:directional_mahalanobis_limit}
Fix $\mu\in\mathbb R^d$ and $\Sigma\succ0$.
Suppose that, as $A\to\infty$, the sequence of
unit-vector sets satisfies
\[
\inf_{\|u\|_2=1}
\max_{r\leq A}|v_r^\top u|
\longrightarrow 1.
\]
Then
$c_{A,0.95}\longrightarrow\sqrt{\chi^2_{d,0.95}}$,
and the regions
\[
\left\{
z:
\max_{r\leq A}
|v_r^\top\Sigma^{-1/2}(z-\mu)|
\leq c_{A,0.95}
\right\}
\]
converge in Hausdorff distance to the Mahalanobis ellipsoid
\[
\left\{
z:
(z-\mu)^\top\Sigma^{-1}(z-\mu)
\leq\chi^2_{d,0.95}
\right\}.
\]
\end{restatable}
\begin{restatable}[Directional coverage]{prop}{directionalCoverage}
\label{prop:directional_coverage}
Let $d\ge1$ and let $v_1,\ldots,v_d$ form an orthonormal basis of $\mathbb R^d$.
For $r>d$, generate
\[
g_r\overset{\mathrm{iid}}{\sim}\mathcal N(0,I_d),
\qquad
v_r:=\frac{g_r}{\|g_r\|_2}.
\]
For each $A$, use the first $A$ directions and define
\[
\kappa_A
:=
\inf_{\|u\|_2=1}\max_{1\le r\le A}|v_r^\top u|.
\]
Then $\kappa_A\to1$ almost surely.
\end{restatable}

Proposition~\ref{prop:directional_gaussian_calibration}
holds for every finite $A$, including linearly dependent
direction sets. The condition $\kappa_A\to1$ in
Proposition~\ref{prop:directional_mahalanobis_limit} establishes convergence of the
regions and their cutoffs. Proposition~\ref{prop:directional_coverage} shows that the direction sampling we use satisfies the assumption of Proposition~\ref{prop:directional_mahalanobis_limit}. Proofs are provided in Section
\ref{app:proof_directional_properties}.

Table~\ref{exp:pfn_mahal} reports Mahalanobis
and directional Gaussian coverage for
$A\in\{1,5,16,64\}$.
The Mahalanobis region is a joint region for the full $(K-1)$-dimensional natural-parameter vector, and each directional region imposes simultaneous constraints along all $A$ selected directions, so both are stricter than single-direction coverage.
The sharp coverage deterioration of $\eta$ across several
multiclass datasets exposes its failure to provide reliable
joint uncertainty quantification.
While $\theta$ maintains coverage more consistently,
$\lambda$ generally achieves higher joint coverage,
demonstrating stronger empirical uncertainty quantification
in the evaluated settings.

\begin{table*}[t]
\centering
\caption{Coverage (Rate) and region size (Size) of nominal $95\%$ regions: Mahalanobis regions (top) and directional Gaussian regions with $A\in\{1,5,16,64\}$ (lower panels). Size is the RMS ellipsoid radius for Mahalanobis regions and the mean slab thickness in natural-parameter space for directional regions, so the two are not directly comparable. Bold and underline indicate the smallest and second-smallest Size among methods with Rate $\geq0.94$.}
\label{exp:synthetic-rho4:coverage:1}
\label{exp:synthetic-rho4:coverage:2}
\label{exp:synthetic-rho4:coverage:3}
\label{exp:synthetic-rho4:coverage:4}
\label{exp:pfn_mahal}
\label{tab:synthetic-coverage}
\label{exp:synthetic-rho4:coverage:5}
\begingroup
\footnotesize
\setlength{\tabcolsep}{3pt}
\renewcommand{\arraystretch}{1.12}
\begin{minipage}[t]{0.49\textwidth}
\centering
\textbf{Mahalanobis}\par\smallskip
\begin{adjustbox}{max width=\linewidth}
\begin{tabular}{lcccccc}
\toprule
 & \multicolumn{2}{c}{$\lambda$} & \multicolumn{2}{c}{$\eta$} & \multicolumn{2}{c}{$\theta$} \\
\cmidrule(lr){2-3}
\cmidrule(lr){4-5}
\cmidrule(lr){6-7}
Dataset & Rate & Size & Rate & Size & Rate & Size \\
\midrule
Mixture-CDF (K=2) & 0.890 & 3.702 & 0.760 & 1.851 & 0.880 & 2.947 \\
Logistic (K=2) & \underline{1.000} & \underline{3.486} & 0.850 & 1.743 & \textbf{1.000} & \textbf{2.802} \\
Axis bins & \textbf{1.000} & \textbf{4.581} & 0.810 & 2.290 & 0.800 & 4.339 \\
Coordinate argmax & \textbf{0.960} & \textbf{4.580} & 0.690 & 2.290 & 0.930 & 4.657 \\
Disjoint boxes & \underline{1.000} & \underline{2.999} & \textbf{1.000} & \textbf{1.500} & 0.670 & 3.594 \\
Linear argmax & \textbf{0.960} & \textbf{4.402} & 0.630 & 2.201 & 0.890 & 4.505 \\
One-hot copy & \underline{0.990} & \underline{2.838} & \textbf{1.000} & \textbf{1.419} & 1.000 & 4.128 \\
Softmax & \textbf{0.990} & \textbf{4.721} & 0.610 & 2.360 & 0.830 & 2.959 \\
\bottomrule
\end{tabular}

\end{adjustbox}
\end{minipage}
\par\vspace{1em}
\begin{minipage}[t]{0.49\textwidth}
\centering
\textbf{$A=1$}\par\smallskip
\begin{adjustbox}{max width=\linewidth}
\begin{tabular}{lcccccc}
\toprule
 & \multicolumn{2}{c}{$\lambda$} & \multicolumn{2}{c}{$\eta$} & \multicolumn{2}{c}{$\theta$} \\
\cmidrule(lr){2-3}
\cmidrule(lr){4-5}
\cmidrule(lr){6-7}
Dataset & Rate & Size & Rate & Size & Rate & Size \\
\midrule
Mixture-CDF (K=2) & 0.890 & 7.397 & 0.760 & 3.699 & 0.880 & 5.888 \\
Logistic (K=2) & \underline{1.000} & \underline{6.965} & 0.850 & 3.483 & \textbf{1.000} & \textbf{5.599} \\
Axis bins & \textbf{1.000} & \textbf{8.752} & 0.870 & 4.431 & \underline{0.960} & \underline{8.949} \\
Coordinate argmax & 0.890 & 8.745 & 0.860 & 4.476 & 0.930 & 9.858 \\
Disjoint boxes & \underline{1.000} & \underline{5.583} & \textbf{1.000} & \textbf{1.980} & 0.920 & 7.140 \\
Linear argmax & \textbf{1.000} & \textbf{8.353} & 0.850 & 3.951 & \underline{0.940} & \underline{9.205} \\
One-hot copy & \underline{1.000} & \underline{5.323} & \textbf{1.000} & \textbf{1.412} & 1.000 & 7.985 \\
Softmax & 0.920 & 8.278 & 0.710 & 4.507 & 0.820 & 5.960 \\
\bottomrule
\end{tabular}

\end{adjustbox}
\end{minipage}\hfill
\begin{minipage}[t]{0.49\textwidth}
\centering
\textbf{$A=5$}\par\smallskip
\begin{adjustbox}{max width=\linewidth}
\begin{tabular}{lcccccc}
\toprule
 & \multicolumn{2}{c}{$\lambda$} & \multicolumn{2}{c}{$\eta$} & \multicolumn{2}{c}{$\theta$} \\
\cmidrule(lr){2-3}
\cmidrule(lr){4-5}
\cmidrule(lr){6-7}
Dataset & Rate & Size & Rate & Size & Rate & Size \\
\midrule
Mixture-CDF (K=2) & 0.890 & 7.397 & 0.760 & 3.699 & 0.880 & 5.888 \\
Logistic (K=2) & \underline{1.000} & \underline{6.965} & 0.850 & 3.483 & \textbf{1.000} & \textbf{5.599} \\
Axis bins & \textbf{1.000} & \textbf{5.880} & 0.820 & 2.369 & 0.910 & 5.467 \\
Coordinate argmax & \textbf{0.940} & \textbf{5.895} & 0.700 & 2.479 & 0.920 & 5.848 \\
Disjoint boxes & \underline{1.000} & \underline{3.799} & \textbf{1.000} & \textbf{1.178} & 0.870 & 4.575 \\
Linear argmax & \textbf{0.950} & \textbf{5.681} & 0.740 & 2.250 & 0.910 & 5.632 \\
One-hot copy & \underline{0.950} & \underline{3.649} & \textbf{1.000} & \textbf{0.959} & 1.000 & 4.917 \\
Softmax & \textbf{0.950} & \textbf{5.406} & 0.600 & 2.971 & 0.680 & 3.754 \\
\bottomrule
\end{tabular}

\end{adjustbox}
\end{minipage}
\par\vspace{1em}
\begin{minipage}[t]{0.49\textwidth}
\centering
\textbf{$A=16$}\par\smallskip
\begin{adjustbox}{max width=\linewidth}
\begin{tabular}{lcccccc}
\toprule
 & \multicolumn{2}{c}{$\lambda$} & \multicolumn{2}{c}{$\eta$} & \multicolumn{2}{c}{$\theta$} \\
\cmidrule(lr){2-3}
\cmidrule(lr){4-5}
\cmidrule(lr){6-7}
Dataset & Rate & Size & Rate & Size & Rate & Size \\
\midrule
Mixture-CDF (K=2) & 0.890 & 7.397 & 0.760 & 3.699 & 0.880 & 5.888 \\
Logistic (K=2) & \underline{1.000} & \underline{6.965} & 0.850 & 3.483 & \textbf{1.000} & \textbf{5.599} \\
Axis bins & \textbf{1.000} & \textbf{5.698} & 0.800 & 2.012 & 0.850 & 5.083 \\
Coordinate argmax & \textbf{0.960} & \textbf{5.713} & 0.690 & 2.210 & 0.900 & 5.401 \\
Disjoint boxes & \underline{1.000} & \underline{3.673} & \textbf{1.000} & \textbf{1.124} & 0.750 & 4.299 \\
Linear argmax & \textbf{0.950} & \textbf{5.514} & 0.610 & 2.095 & 0.910 & 5.302 \\
One-hot copy & \underline{0.980} & \underline{3.486} & \textbf{1.000} & \textbf{0.953} & 1.000 & 4.616 \\
Softmax & \textbf{0.940} & \textbf{5.129} & 0.600 & 2.914 & 0.740 & 3.558 \\
\bottomrule
\end{tabular}

\end{adjustbox}
\end{minipage}\hfill
\begin{minipage}[t]{0.49\textwidth}
\centering
\textbf{$A=64$}\par\smallskip
\begin{adjustbox}{max width=\linewidth}
\begin{tabular}{lcccccc}
\toprule
 & \multicolumn{2}{c}{$\lambda$} & \multicolumn{2}{c}{$\eta$} & \multicolumn{2}{c}{$\theta$} \\
\cmidrule(lr){2-3}
\cmidrule(lr){4-5}
\cmidrule(lr){6-7}
Dataset & Rate & Size & Rate & Size & Rate & Size \\
\midrule
Mixture-CDF (K=2) & 0.890 & 7.397 & 0.760 & 3.699 & 0.880 & 5.888 \\
Logistic (K=2) & \underline{1.000} & \underline{6.965} & 0.850 & 3.483 & \textbf{1.000} & \textbf{5.599} \\
Axis bins & \textbf{1.000} & \textbf{5.932} & 0.800 & 2.019 & 0.850 & 5.236 \\
Coordinate argmax & \underline{0.980} & \underline{5.969} & 0.710 & 2.171 & \textbf{0.940} & \textbf{5.465} \\
Disjoint boxes & \underline{1.000} & \underline{3.831} & \textbf{1.000} & \textbf{1.113} & 0.720 & 4.473 \\
Linear argmax & \textbf{0.960} & \textbf{5.765} & 0.610 & 2.073 & 0.880 & 5.441 \\
One-hot copy & \underline{0.990} & \underline{3.672} & \textbf{1.000} & \textbf{0.971} & 1.000 & 4.682 \\
Softmax & \textbf{0.950} & \textbf{5.291} & 0.640 & 3.000 & 0.830 & 3.642 \\
\bottomrule
\end{tabular}

\end{adjustbox}
\end{minipage}
\endgroup
\end{table*}

\paragraph{Directional Failure Analysis}
The $A=16$ directional region summarizes joint coverage, but does not indicate how many selected directions are violated when coverage fails.
We therefore define the directional failure count
\[
N_{\mathrm{fail},a}
=
\sum_{r=1}^{16}
\mathbf 1\!\left\{
|v_r^\top u_a(a^\star)|>c_{16,0.95}
\right\}.
\]
The event $N_{\mathrm{fail},a}=0$ is equivalent to $a^\star\in\mathcal C_{a,16}^{\mathrm{dir}}$, so its empirical frequency equals the $A=16$ joint coverage rate.
$N_{\mathrm{fail},a}=1$ indicates a violation along a single selected direction, whereas larger counts indicate simultaneous violations across multiple directions.

Table~\ref{exp:failureA16} shows that, on Coordinate argmax and Linear argmax, most failures of $\eta$ involve multiple directions rather than a single projection, whereas $\lambda$ has at most $0.03$ multiple-direction failures on every task. Taken together with Table~\ref{tab:synthetic-coverage}, these results show that single-direction coverage need not translate into joint coverage across multiple directions.

\begin{table*}[t]
\centering
\caption{Distribution of the directional failure count $N_{\mathrm{fail},a}$ with $A=16$ for each method, as fractions of the queries. The column $0$ equals the $A=16$ joint coverage, and the directions are not independent.}
\label{exp:failureA16}
\small
\setlength{\tabcolsep}{5pt}
\renewcommand{\arraystretch}{1.15}
\begin{adjustbox}{max width=\textwidth}
\begin{tabular}{lccccccccccccccc}
\toprule
 & \multicolumn{5}{c}{$\lambda$} & \multicolumn{5}{c}{$\eta$} & \multicolumn{5}{c}{$\theta$} \\
\cmidrule(lr){2-6}
\cmidrule(lr){7-11}
\cmidrule(lr){12-16}
Dataset & 0 & 1 & 2 & 3 & $\geq4$ & 0 & 1 & 2 & 3 & $\geq4$ & 0 & 1 & 2 & 3 & $\geq4$ \\
\midrule
Axis bins & 1.000 & 0.000 & 0.000 & 0.000 & 0.000 & 0.800 & 0.150 & 0.010 & 0.000 & 0.040 & 0.850 & 0.100 & 0.020 & 0.030 & 0.000 \\
Coordinate argmax & 0.960 & 0.020 & 0.020 & 0.000 & 0.000 & 0.690 & 0.110 & 0.120 & 0.040 & 0.040 & 0.900 & 0.060 & 0.010 & 0.030 & 0.000 \\
Disjoint boxes & 1.000 & 0.000 & 0.000 & 0.000 & 0.000 & 1.000 & 0.000 & 0.000 & 0.000 & 0.000 & 0.750 & 0.120 & 0.110 & 0.010 & 0.010 \\
Linear argmax & 0.950 & 0.020 & 0.000 & 0.020 & 0.010 & 0.610 & 0.120 & 0.100 & 0.050 & 0.120 & 0.910 & 0.050 & 0.020 & 0.010 & 0.010 \\
One-hot copy & 0.980 & 0.020 & 0.000 & 0.000 & 0.000 & 1.000 & 0.000 & 0.000 & 0.000 & 0.000 & 1.000 & 0.000 & 0.000 & 0.000 & 0.000 \\
Softmax & 0.940 & 0.060 & 0.000 & 0.000 & 0.000 & 0.600 & 0.270 & 0.060 & 0.040 & 0.030 & 0.740 & 0.200 & 0.050 & 0.010 & 0.000 \\
\bottomrule
\end{tabular}
\end{adjustbox}
\end{table*}

\subsection{Coverage on Independent Contexts}
\label{app:tabpfn_indep}

The coverage results in \cref{tab:default_coverage,tab:finetuned_coverage,tab:synthetic-coverage} condition on a single initial context per setup.
To evaluate coverage across independently sampled contexts, each evaluation context draws a fresh data-generating process, an initial context, and 100 query points.
We use the fine-tuned TabPFN with the rollout settings of \cref{tab:datasets} ($C=50$, $B=10$, $R=500$, so $J=51$ wrapper updates) and 100 continuation trajectories per context.
The wrapper scale is fixed for each task from 30 separate calibration contexts with $\rho=4$ (\cref{app:calibration_c}) and then held fixed across 100 evaluation contexts.
Coverage is first averaged over the 100 queries within each context, and paired $95\%$ confidence intervals are computed across contexts.
\Cref{tab:app:tabpfn_indep} reports the results.

\begin{table}[htbp]
\centering
\caption{
Coverage of nominal $95\%$ Mahalanobis regions on 100 independent contexts per task (fine-tuned TabPFN, 100 queries and 100 trajectories per context).
The last column gives Wrapper minus \texttt{resample} with paired $95\%$ confidence intervals across contexts.
}
\label{tab:app:tabpfn_indep}
\small
\setlength{\tabcolsep}{6pt}
\begin{tabular}{lccc}
\toprule
Task & \texttt{resample} & Wrapper & Difference [95\% CI] \\
\midrule
Axis bins & 0.546 & 0.934 & $+$0.388 [$+$0.341, $+$0.436] \\
Coordinate argmax & 0.635 & 0.952 & $+$0.317 [$+$0.291, $+$0.344] \\
Linear argmax & 0.491 & 0.953 & $+$0.462 [$+$0.431, $+$0.493] \\
Mixture-CDF ($K=2$) & 0.755 & 0.895 & $+$0.141 [$+$0.127, $+$0.154] \\
\bottomrule
\end{tabular}
\end{table}

\paragraph{Controls for scale and centering.}
Because Wrapper regions are larger than \texttt{resample} regions, we compare against controls with comparable region size on Linear argmax.
Writing $\eta^{(\ell)}$ for the terminal \texttt{resample} parameters and $\bar\eta$ for their ensemble mean, \emph{scale-only resample} uses $\bar\eta+2(\eta^{(\ell)}-\bar\eta)$ and \emph{recentered-and-rescaled resample} uses $\lambda_0+2(\eta^{(\ell)}-\bar\eta)$, where the factor $2$ matches the twofold RMS radius implied by $\rho=4$.
The \emph{initial-output Wrapper} applies the wrapper recursion with the same scale, but replaces every readout by the initial predictive $q_0$, so it uses no information from the continuation.
\Cref{tab:app:tabpfn_controls} shows that, at comparable radius, Wrapper improves coverage over recentered-and-rescaled resample by $4.8$ percentage points (paired $95\%$ CI [$3.6$, $6.0$]) and over the initial-output Wrapper by $3.5$ percentage points ([$2.7$, $4.4$]).
On this task, the readouts along the continuation therefore contribute to coverage beyond scale and centering.

\begin{table}[htbp]
\centering
\caption{
Linear argmax (fine-tuned TabPFN, 100 independent contexts): coverage of nominal $95\%$ Mahalanobis regions and mean RMS ellipsoid radius.
}
\label{tab:app:tabpfn_controls}
\small
\setlength{\tabcolsep}{10pt}
\begin{tabular}{lcc}
\toprule
Method & Coverage & Radius \\
\midrule
\texttt{resample} & 0.491 & 2.070 \\
Scale-only resample & 0.911 & 4.140 \\
Recentered-and-rescaled resample & 0.906 & 4.140 \\
Initial-output Wrapper & 0.918 & 4.173 \\
Wrapper & 0.953 & 4.164 \\
\bottomrule
\end{tabular}
\end{table}

\paragraph{Directional coverage and fine-tuning seeds.}
On the same independent contexts, the simultaneous coverage of the $64$-direction region of \cref{app:epistemic_frequentist} for Linear argmax is $94.8\%$ for Wrapper and $48.6\%$ for \texttt{resample}.
With three fine-tuning seeds, evaluated on $30$ independent contexts with $50$ paths each, Wrapper coverage on Axis bins is $95.1\%$, $96.4\%$, and $94.9\%$, compared with $57.0\%$, $68.5\%$, and $71.9\%$ for \texttt{resample}.

\subsection{Default TabPFN}
\label{app:tabpfn_default}

The experiments above use a fine-tuned forecaster and a fixed dispersion ratio.
Here we use the default TabPFN and select the scale using only observed labels, without access to the true conditional distribution.
We consider $\rho\in\{0,0.25,0.5,1,2,4,8,16\}$, where $\rho=0$ recovers the \texttt{raw} forecaster, and compute the corresponding $c$ from the dispersion of terminal natural parameters on the calibration contexts (\cref{app:calibration_c}).
The ratio is selected by minimizing the NLL of the ensemble predictive distribution $\bar q_\lambda$ on observed calibration labels.
As a calibration baseline, we apply temperature scaling to \texttt{raw}, using the same calibration labels and selection criterion.
For this label-based selection (\cref{tab:app:tabpfn_scale_real,tab:app:tabpfn_default_nll}), we use 30 calibration contexts and 100 evaluation contexts with 100 trajectories each.

\paragraph{Real datasets.}
\Cref{tab:app:tabpfn_scale_real} reports two real datasets.
On Phoneme, the selection recovers \texttt{raw} by choosing $\rho=0$, that is, $c=0$.
On Satimage, the selected $\rho=0.25$ ($c=5.53$) gives nonzero dispersion of the terminal wrapper parameters, and the paired confidence intervals for its NLL difference from \texttt{raw} and from temperature-scaled \texttt{raw} both contain zero.
The same $\rho$ is selected with 10, 20, or 30 calibration contexts.
Once the calibration trajectories are generated, selecting the scales and temperatures for both datasets takes 36 seconds on a CPU.
Predictive scores alone cannot identify parameter uncertainty (\cref{prop:pred_nonident}), so these results show that the scale can be selected from observed data at low cost, not that the selected dispersion is calibrated.

\begin{table}[htbp]
\centering
\caption{
Default TabPFN on real datasets with the scale selected by NLL on observed calibration labels.
Differences are Wrapper minus comparator in NLL, with paired $95\%$ confidence intervals from bootstrapping test examples.
}
\label{tab:app:tabpfn_scale_real}
\small
\setlength{\tabcolsep}{6pt}
\begin{tabular}{lccc}
\toprule
Dataset & Selected $\rho$ & $\Delta$NLL vs.\ \texttt{raw} & $\Delta$NLL vs.\ temperature-scaled \texttt{raw} \\
\midrule
Phoneme & 0 & 0 & $+$0.0003 [$-$0.0004, 0.0011] \\
Satimage & 0.25 & $+$0.00004 [$-$0.00003, 0.00011] & $+$0.0001 [$-$0.0004, 0.0006] \\
\bottomrule
\end{tabular}
\end{table}

\paragraph{Synthetic tasks.}
\Cref{tab:app:tabpfn_default_nll} applies the same procedure to two synthetic tasks with the default TabPFN.
On both tasks, Wrapper reduces predictive NLL relative to \texttt{raw} and to temperature-scaled \texttt{raw}, with paired confidence intervals that exclude zero, without fine-tuning and without access to the true conditional distribution during scale selection.
The selected ratios are $\rho=16$ for Linear argmax and $\rho=2$ for One-hot copy, whereas on the real datasets the selection stays at or close to \texttt{raw}.
The NLL reductions are $0.018$ and $0.016$ relative to \texttt{raw} and $0.008$ and $0.005$ relative to temperature-scaled \texttt{raw}, respectively.

\begin{table}[htbp]
\centering
\caption{
Default TabPFN on synthetic tasks with the scale selected by NLL on observed calibration labels.
Differences are Wrapper minus comparator in NLL, with paired $95\%$ confidence intervals from bootstrapping contexts.
}
\label{tab:app:tabpfn_default_nll}
\small
\setlength{\tabcolsep}{6pt}
\begin{tabular}{lccc}
\toprule
Task & Selected $\rho$ & $\Delta$NLL vs.\ \texttt{raw} & $\Delta$NLL vs.\ temperature-scaled \texttt{raw} \\
\midrule
Linear argmax & 16 & $-$0.0176 [$-$0.0245, $-$0.0109] & $-$0.0081 [$-$0.0121, $-$0.0041] \\
One-hot copy & 2 & $-$0.0160 [$-$0.0231, $-$0.0094] & $-$0.0053 [$-$0.0081, $-$0.0027] \\
\bottomrule
\end{tabular}
\end{table}

\paragraph{Default versus fine-tuned forecaster.}
To separate the role of fine-tuning from that of the wrapper, \cref{tab:app:tabpfn_default_ft} compares default and fine-tuned TabPFN with the fixed ratio $\rho=4$ of \cref{app:calibration_c}. This comparison is a separate evaluation from that of \cref{tab:app:tabpfn_indep}, so its fine-tuned Linear argmax entries differ slightly.
On Linear argmax, the poor initial predictions of the default TabPFN leave both \texttt{resample} ($0.4\%$) and Wrapper ($26.9\%$) far below the nominal level.
After fine-tuning improves the common forecaster, Wrapper reaches $97.7\%$ while \texttt{resample} reaches $52.0\%$.
Fine-tuning is not necessary for a large coverage gain, however: on One-hot copy, Wrapper raises coverage from $47.8\%$ to $97.0\%$ with the default TabPFN.
With the NLL-selected ratio $\rho=2$ instead of $\rho=4$, Wrapper still raises default One-hot copy coverage from $47.8\%$ to $83.3\%$, a paired gain of $35.5$ percentage points ($95\%$ CI [$28.7$, $42.0$]), with RMS radii of $2.83$ and $3.97$, respectively.
On fine-tuned One-hot copy, \texttt{resample} already covers well with a small region, and Wrapper does not improve on it.
Fine-tuning in our synthetic experiments therefore improves the common starting forecaster rather than being a prerequisite for the wrapper.

\begin{table}[htbp]
\centering
\caption{
Coverage of nominal $95\%$ Mahalanobis regions and mean RMS ellipsoid radius (coverage / radius) with default and fine-tuned TabPFN at $\rho=4$.
}
\label{tab:app:tabpfn_default_ft}
\small
\setlength{\tabcolsep}{8pt}
\begin{tabular}{llcc}
\toprule
Task & Forecaster & \texttt{resample} & Wrapper \\
\midrule
Linear argmax & default & 0.004 / 1.30 & 0.269 / 2.74 \\
Linear argmax & fine-tuned & 0.520 / 2.03 & 0.977 / 4.17 \\
One-hot copy & default & 0.478 / 2.83 & 0.970 / 5.61 \\
One-hot copy & fine-tuned & 0.988 / 1.09 & 0.956 / 3.00 \\
\bottomrule
\end{tabular}
\end{table}
\FloatBarrier

\subsection{Finite-Rollout Diagnostics for the Martingale CLT}
\label{app:tabpfn_clt}

Theorem~\ref{thm:wrapper_clt} establishes asymptotic normality of the limiting natural parameter for fixed $c$, under a uniform conditional-moment bound and convergence of the normalized predictable quadratic variation to a deterministic positive semidefinite matrix.
We assess finite-sample counterparts of these assumptions and the resulting Gaussian approximation.
We evaluated Mixture-CDF $(K=2)$ datasets with initial context sizes and additional rollout sizes $(n,R)=(100,8000),(200,8000),(400,8000)$, where each of them corresponds to $J=1+R/10$ updates.
The query, data-generating mechanism, and update configuration are held fixed across context sizes.

\begin{figure*}[t]
\centering

\begin{subfigure}{0.75\textwidth}
    \centering
    \IfFileExists{figure/clt/clt1.pdf}{
        \includegraphics[width=\linewidth]{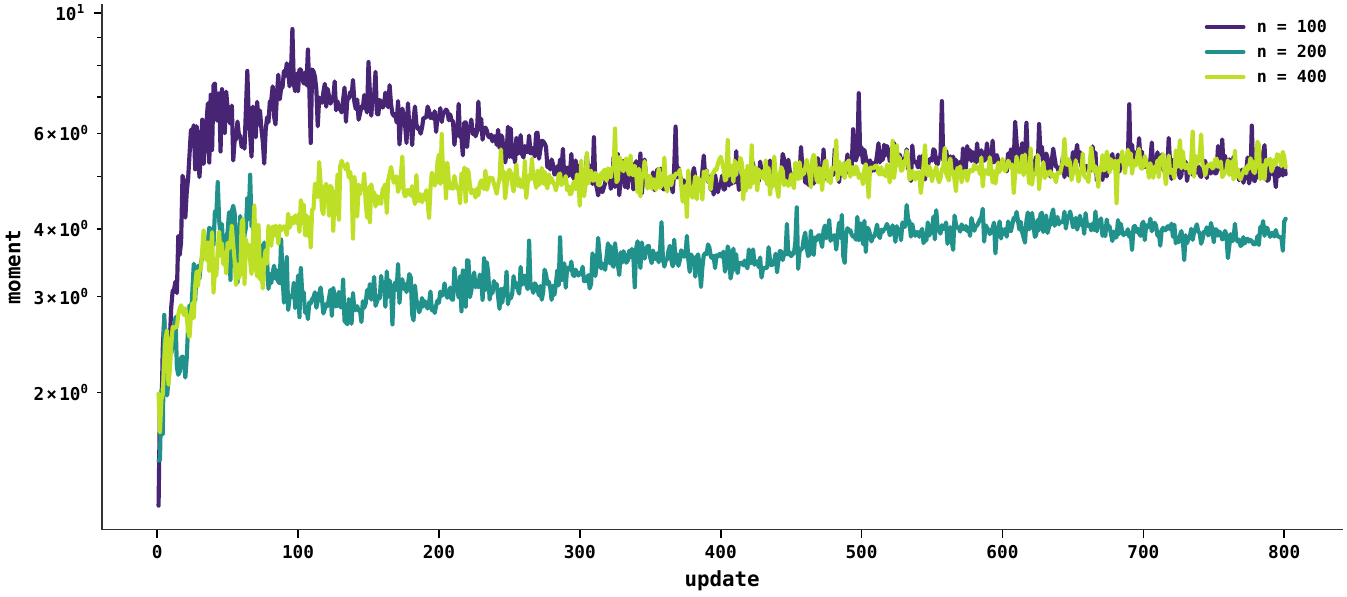}
    }{
        \fbox{\parbox[c][3cm][c]{0.95\linewidth}{
            \centering \texttt{clt1.pdf}
        }}
    }
    \caption{Conditional moment bound.}
    \label{fig:clt_1}
\end{subfigure}

\medskip

\begin{subfigure}{0.75\textwidth}
    \centering
    \IfFileExists{figure/clt/clt2.pdf}{
        \includegraphics[width=\linewidth]{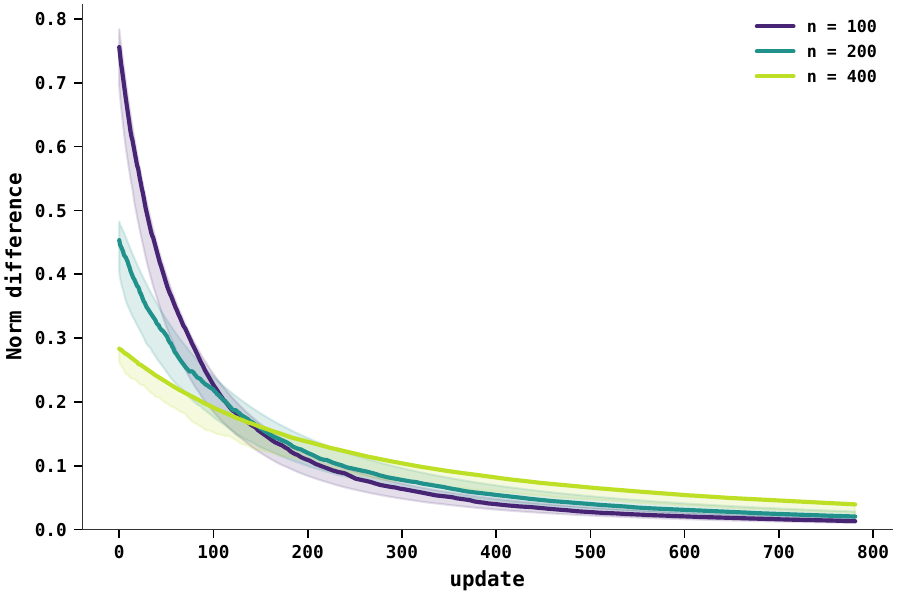}
    }{
        \fbox{\parbox[c][3cm][c]{0.95\linewidth}{
            \centering \texttt{clt2.pdf}
        }}
    }
    \caption{Quadratic-variation stability.}
    \label{fig:clt_2}
\end{subfigure}

\medskip

\begin{subfigure}{0.75\textwidth}
    \centering
    \IfFileExists{figure/clt/clt3.pdf}{
        \includegraphics[width=\linewidth]{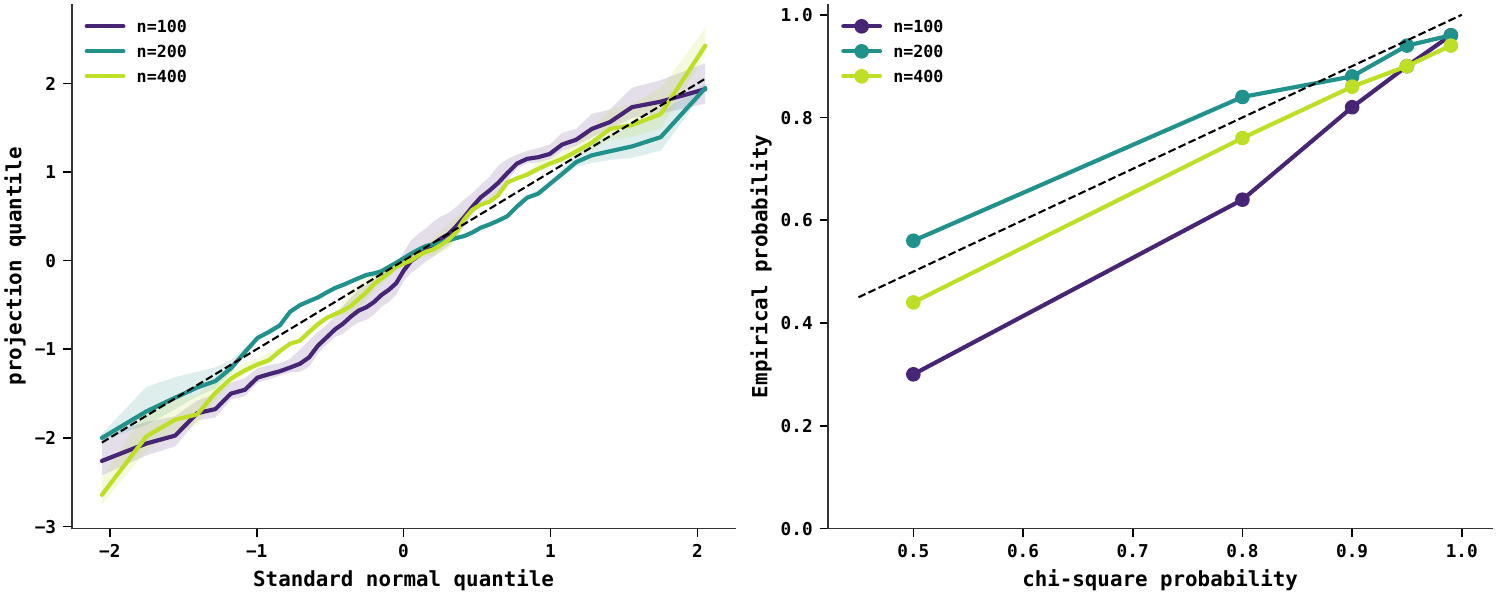}
    }{
        \fbox{\parbox[c][3cm][c]{0.95\linewidth}{
            \centering \texttt{clt3.pdf}
        }}
    }
    \caption{Gaussian-shape diagnostics.}
    \label{fig:clt_3}
\end{subfigure}

\caption{Finite-rollout diagnostics for the assumptions
and Gaussian approximation of Theorem~\ref{thm:wrapper_clt}.}
\label{fig:clt}

\vspace{-3pt}
\end{figure*}

\paragraph{Conditional moment bound.}
We set $\delta=1$ and evaluate the conditional third moment by summing over the categorical support:
\[
m_{n,j}^{(\ell)}
:=
\sum_{k=1}^{K} p_{n,j,k}^{(\ell)}
\left\|
\bigl(\Psi_{n,j}^{(\ell)}\bigr)^{-1/2}
\left(T(k)-p_{n,j,1:K-1}^{(\ell)}\right)
\right\|_2^{3},
\]
where $p_{n,j}^{(\ell)}$ is the predictive probability used for sampling, $T(k)=e_k\in\mathbb R^{K-1}$ for
$k<K$, $T(K)=0$, and
\[
\Psi_{n,j}^{(\ell)}
=
\operatorname{diag}\!\left(p_{n,j,1:K-1}^{(\ell)}\right)
-
p_{n,j,1:K-1}^{(\ell)}
\bigl(p_{n,j,1:K-1}^{(\ell)}\bigr)^\top.
\]
Figure~\ref{fig:clt_1} reports the maximum across paths at each saved update.
This calculation is exact for each recorded predictive state, but does not establish a uniform bound over
unobserved states or infinite horizons.

\paragraph{Quadratic-variation stability.}
For each path, we reconstruct
\[
V_{n,J}^{(\ell)}
:=
\frac1{r_n^2}
\sum_{j=0}^{J-1}
\bigl(\gamma_{n,j}^{(\ell)}\bigr)^2
\Lambda_{n,j}^{(\ell)},
\qquad
\Lambda_{n,j}^{(\ell)}
=\bigl(\Psi_{n,j}^{(\ell)}\bigr)^{-1}.
\]
Each matrix is positive semidefinite by construction.
Since the available context sizes are limited to
$n\in\{100,200,400\}$, they do not permit a conclusive
assessment of convergence to a common deterministic
matrix as $n$ increases.
Instead, we examine stabilization with increasing
rollout horizon at each fixed $n$, using
\[
H_{n,j}^{(\ell)}(W)
:=
\left\|
V_{n,j+W}^{(\ell)}-V_{n,j}^{(\ell)}
\right\|_F.
\]
Figure~\ref{fig:clt_2} reports the path median and
10--90\% quantiles of this local matrix difference.
The decreasing differences indicate finite-rollout
stabilization at each fixed $n$.
This is a finite-horizon diagnostic rather than a verification of \cref{assm:vs}: fixed-window stability does not establish
an infinite-horizon limit or a common covariance
limit across context sizes.

\paragraph{Gaussian-shape diagnostics.}
We assess the finite-rollout Gaussian approximation using directional Q--Q plots and chi-square radial containment.
For each context size $n$, we split the rollout paths into $I_{train}$ and $I_{eval}$. Then, define
\[
Z_n^{(\ell)}
:=\frac{\lambda_{n,J}^{(\ell)}-\lambda_{n,0}}{r_n},
\qquad
\widehat\Sigma_n
:=\widehat{\operatorname{Cov}}_{\ell\in I_{\mathrm{train}}}
\!\left(Z_n^{(\ell)}\right),
\qquad
U_n^{(\ell)}
:=\widehat\Sigma_n^{-1/2}Z_n^{(\ell)}.
\]
The covariance is estimated from training paths, and whitening is applied to held-out evaluation paths without subtracting their empirical mean.
Because the whitening uses $\widehat\Sigma_n$, these diagnostics do not depend on the normalization $r_n$ and assess the endpoint shape at each fixed $n$.

For fixed unit directions $v_1,\ldots,v_{A}$, let $\widehat F_{n,r}^{-1}(u)$ denote the empirical quantile of $v_r^\top U_n^{(\ell)}$ over evaluation paths.
The first panel compares
\[
\overline{\mathcal Q}_n(u)
:=
\frac1{A}
\sum_{r=1}^{A}
\widehat F_{n,r}^{-1}(u)
\qquad\text{with}\qquad
\Phi^{-1}(u),
\]
using the same directions across context sizes.
For binary outcomes, $d=1$, we use only $v_1=1$.

Under the standard Gaussian reference, $\|U_n\|_2^2\sim\chi_d^2$, motivating
\[
\widehat C_n(1-\alpha)
:=
\frac1{|I_{eval}|}
\sum_{\ell\in I_{eval}}
\mathbf1\!\left\{
\|U_n^{(\ell)}\|_2^2
\le \chi^2_{d,1-\alpha}
\right\},
\]
which is compared with $1-\alpha$.
These methods assess directional Gaussian shape and radial agreement as shown in Figure~\ref{fig:clt_3}.

\subsection{Ablation Study}
\label{app:ablation}

We examine the effects of block size, initial context size, the number of rollout paths, and rollout length in the setup described above.

\paragraph{Block Size}
\label{app:ablation_block}

\begin{figure*}[t]
\centering
\textbf{B=1}\par\smallskip
\includegraphics[width=0.98\textwidth]{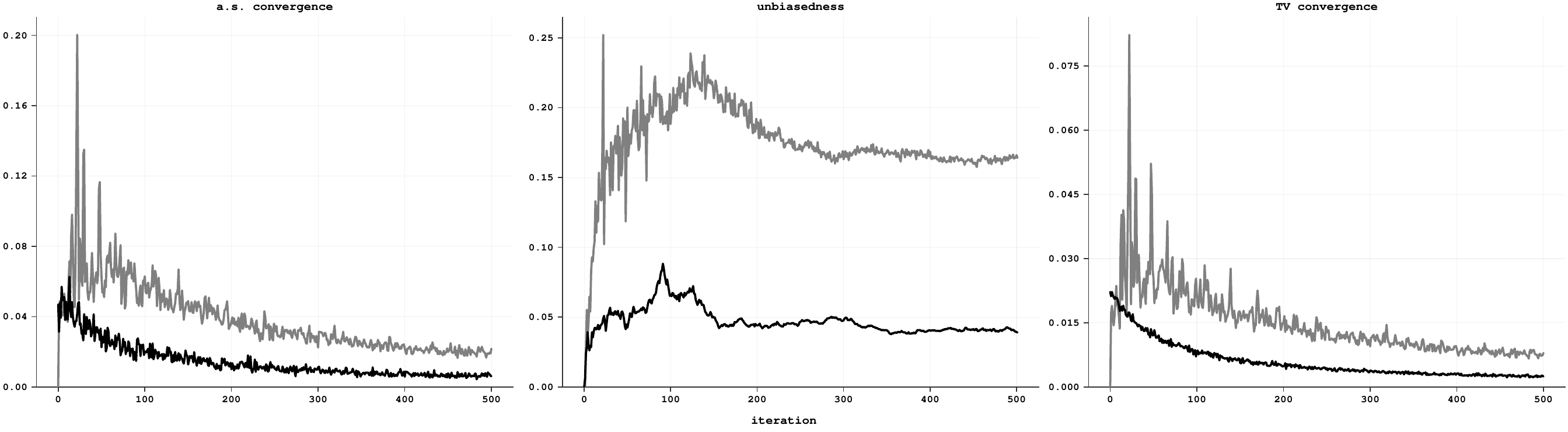}
\par\vspace{0.6em}
\textbf{B=5}\par\smallskip
\includegraphics[width=0.98\textwidth]{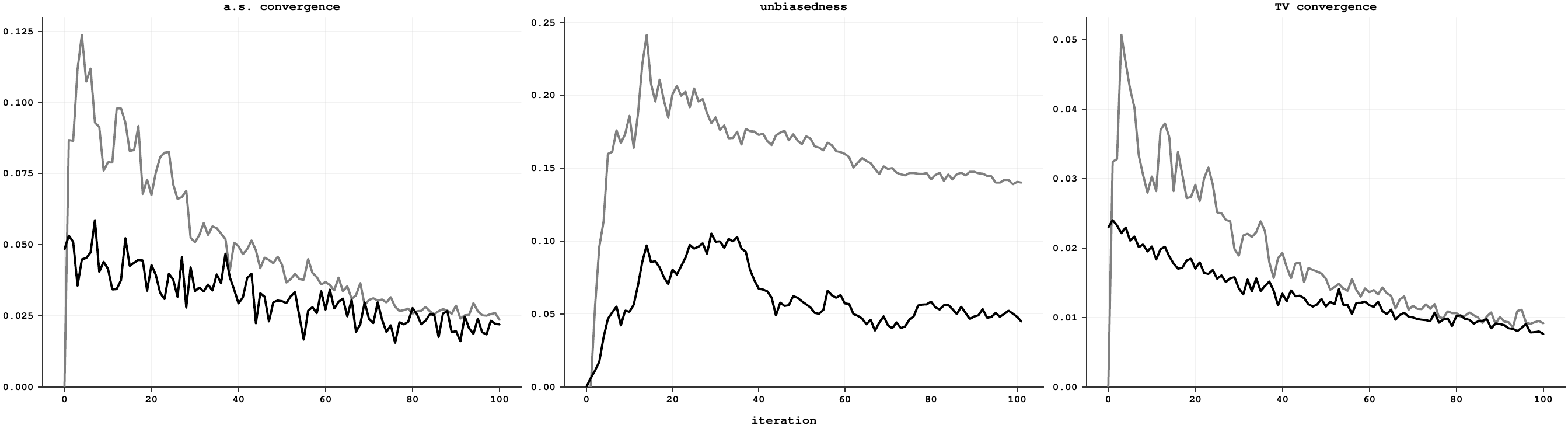}
\par\vspace{0.6em}
\textbf{B=10}\par\smallskip
\includegraphics[width=0.98\textwidth]{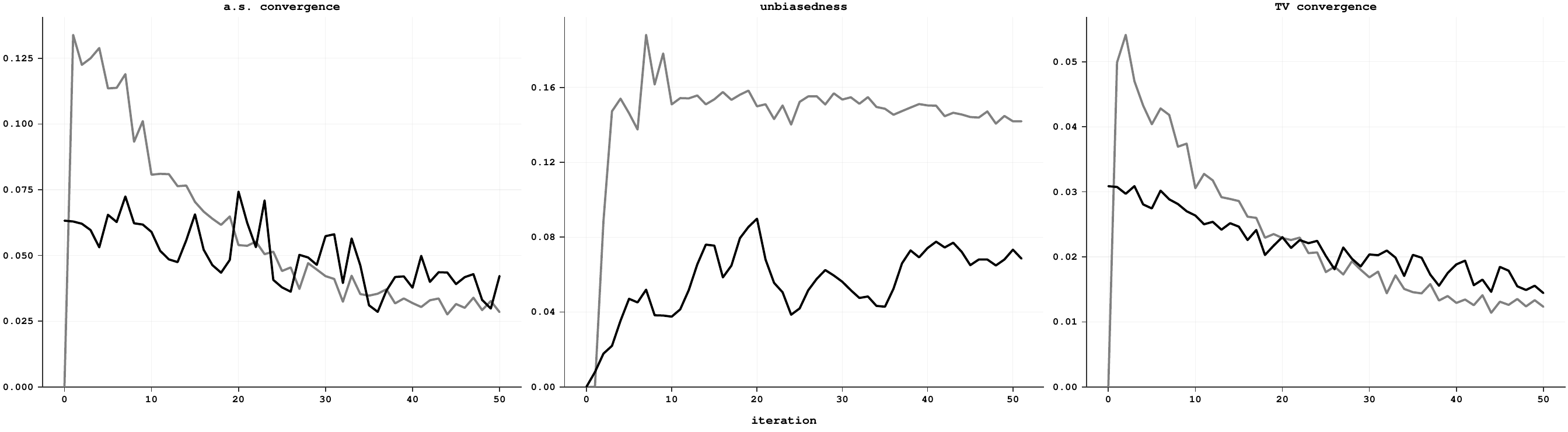}
\par\vspace{0.6em}
\textbf{B=20}\par\smallskip
\includegraphics[width=0.98\textwidth]{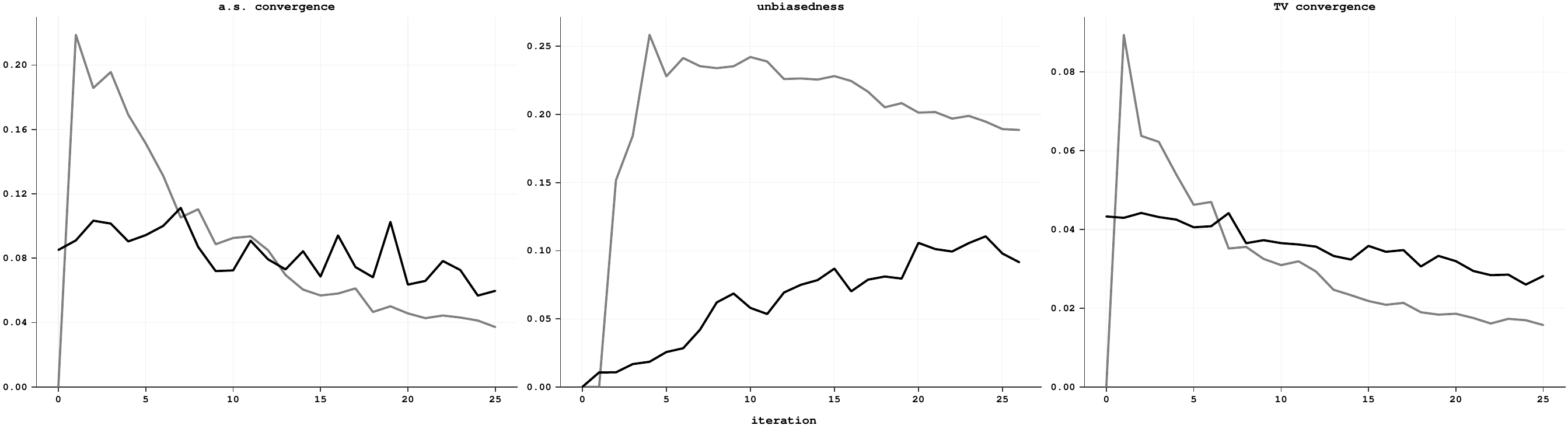}
\caption{
Stability diagnostics for coordinate argmax across block sizes.
Each row corresponds to one block-size setting.
Black curves denote $\lambda$ and gray curves denote $\eta$ when available.
The panels show local natural parameter variation, ensemble centering error, and local variation in probability space.
}
\label{exp:abl-block:stability:coordinate_argmax}
\end{figure*}

Figure~\ref{exp:abl-block:stability:coordinate_argmax} compares the stability diagnostics across block sizes. Across the block sizes, the diagnostics remain broadly similar, indicating that the observed wrapper behavior is not highly sensitive to the update frequency.
Table~\ref{exp:abl-block:ablation:multiclass-coordinate-argmax-7507c5} reports predictive performance with Mahalanobis and directional Gaussian coverage.

\paragraph{Initial Context Size}
\label{app:ablation_context}

\begin{figure*}[t]
\centering
\textbf{C=50}\par\smallskip
\includegraphics[width=0.98\textwidth]{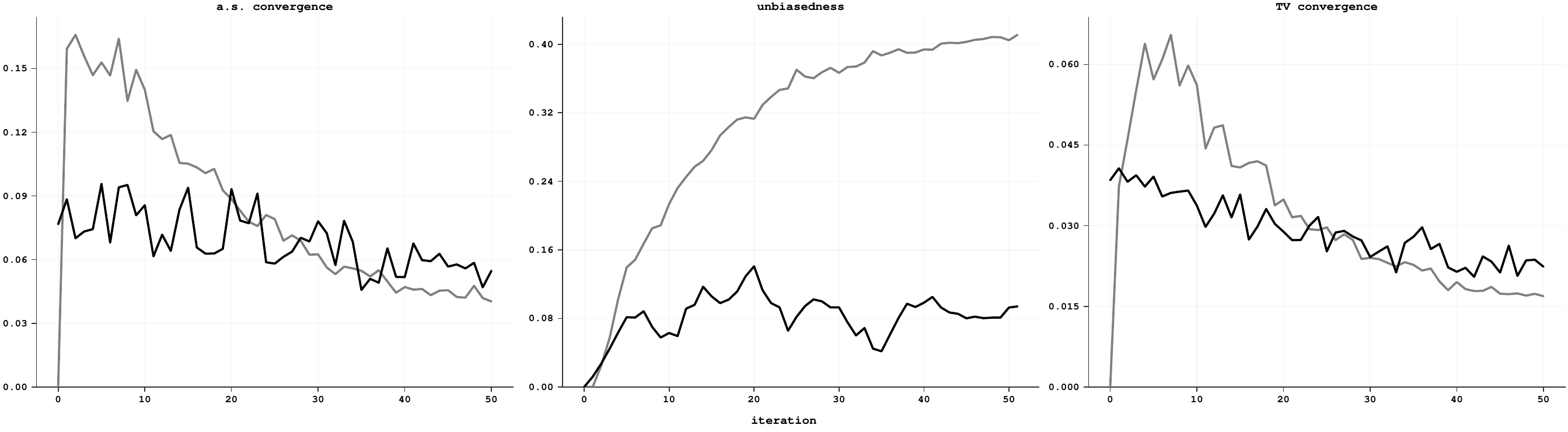}
\par\vspace{0.6em}
\textbf{C=200}\par\smallskip
\includegraphics[width=0.98\textwidth]{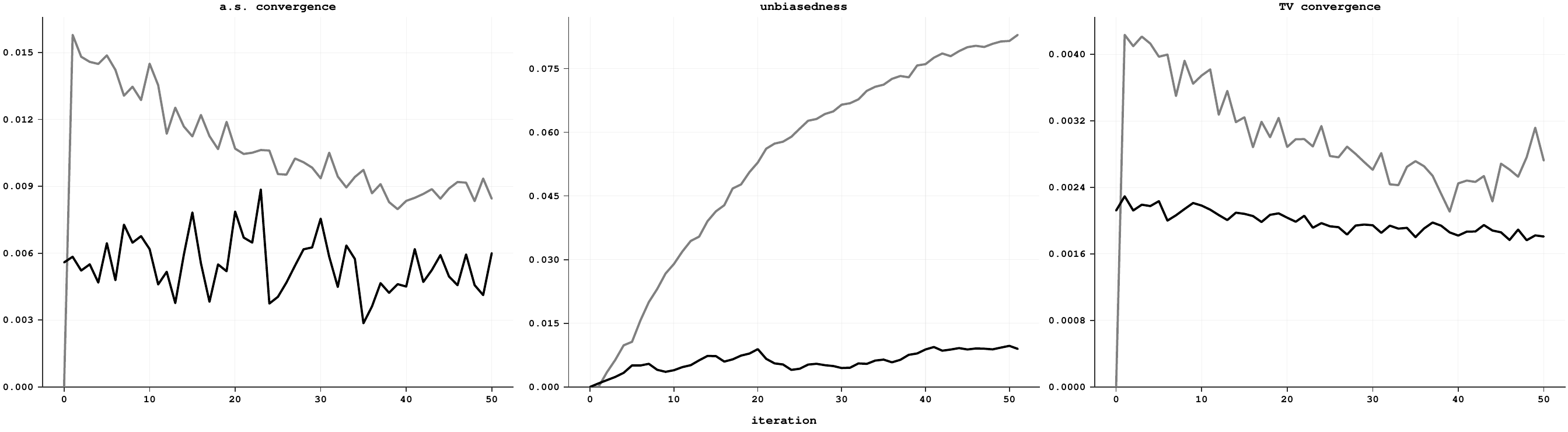}
\par\vspace{0.6em}
\textbf{C=400}\par\smallskip
\includegraphics[width=0.98\textwidth]{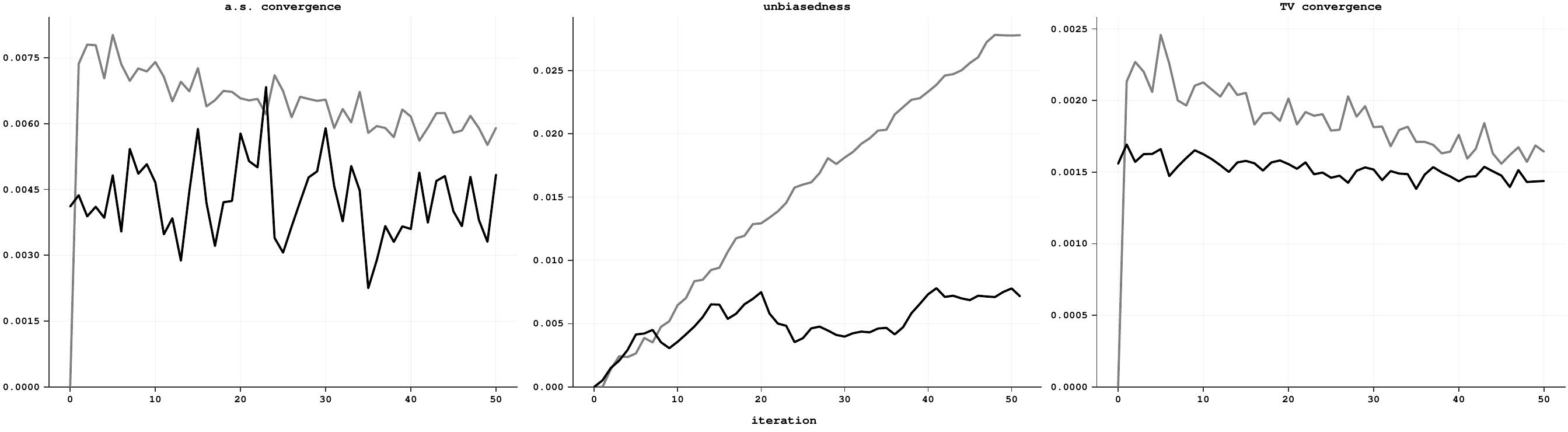}
\caption{
Stability diagnostics for multiclass axis bins across initial context sizes.
Each row corresponds to one context-size setting.
Black curves denote $\lambda$ and gray curves denote $\eta$ when available.
The panels show local natural parameter variation, ensemble centering error, and local variation in probability space.
}
\label{exp:abl-context:stability:axis_bins}
\end{figure*}

Figure~\ref{exp:abl-context:stability:axis_bins} compares the stability diagnostics across context sizes.
The separate rows show how the amount of initial information affects subsequent local variation and ensemble centering without overlaying trajectories from different contexts.
Table~\ref{exp:abl-context:ablation:multiclass-axis-bins-4fef99} reports predictive performance together with Mahalanobis and directional Gaussian coverage.

\begin{table*}[t]
\centering
\small

\newcommand{\ablpanel}[3]{%
    \begin{minipage}[t]{#1}
    \centering
    \textbf{#2}\par\vspace{0.5em}
    \begin{adjustbox}{max width=\linewidth}
    \input{#3}
    \end{adjustbox}
    \end{minipage}%
}

    \begin{minipage}[t]{0.24\linewidth}
    \centering
    \textbf{Predictive performance}\par\vspace{0.5em}
    \begin{adjustbox}{max width=\linewidth}
    \begin{tabular}{lccc}
\toprule
 & \multicolumn{3}{c}{$\lambda$} \\
\cmidrule(lr){2-4}
 & Acc. & NLL & KL \\
\midrule
C=50 & 0.340 & 1.893 & 0.240 \\
C=200 & 0.415 & 1.821 & 0.032 \\
C=400 & 0.430 & 1.807 & 0.021 \\
\bottomrule
\end{tabular}

    \end{adjustbox}
    \end{minipage}%

\hfill
    \begin{minipage}[t]{0.24\linewidth}
    \centering
    \textbf{Mahalanobis}\par\vspace{0.5em}
    \begin{adjustbox}{max width=\linewidth}
    \begin{tabular}{lcc}
\toprule
 & \multicolumn{2}{c}{$\lambda$} \\
\cmidrule(lr){2-3}
 & Rate & Size \\
\midrule
C=50 & 0.970 & 3.865 \\
C=200 & 0.860 & 0.835 \\
C=400 & 0.835 & 0.619 \\
\bottomrule
\end{tabular}

    \end{adjustbox}
    \end{minipage}%

\hfill
    \begin{minipage}[t]{0.24\linewidth}
    \centering
    \textbf{$A=1$}\par\vspace{0.5em}
    \begin{adjustbox}{max width=\linewidth}
    \begin{tabular}{lcc}
\toprule
 & \multicolumn{2}{c}{$\lambda$} \\
\cmidrule(lr){2-3}
 & Rate & Size \\
\midrule
C=50 & 0.960 & 7.481 \\
C=200 & 0.980 & 1.592 \\
C=400 & 1.000 & 1.175 \\
\bottomrule
\end{tabular}

    \end{adjustbox}
    \end{minipage}%

\hfill
    \begin{minipage}[t]{0.24\linewidth}
    \centering
    \textbf{$A=5$}\par\vspace{0.5em}
    \begin{adjustbox}{max width=\linewidth}
    \begin{tabular}{lcc}
\toprule
 & \multicolumn{2}{c}{$\lambda$} \\
\cmidrule(lr){2-3}
 & Rate & Size \\
\midrule
C=50 & 0.890 & 4.985 \\
C=200 & 0.880 & 1.040 \\
C=400 & 0.840 & 0.774 \\
\bottomrule
\end{tabular}

    \end{adjustbox}
    \end{minipage}%

\par\vspace{1em}

    \begin{minipage}[t]{0.27\linewidth}
    \centering
    \textbf{$A=16$}\par\vspace{0.5em}
    \begin{adjustbox}{max width=\linewidth}
    \begin{tabular}{lcc}
\toprule
 & \multicolumn{2}{c}{$\lambda$} \\
\cmidrule(lr){2-3}
 & Rate & Size \\
\midrule
C=50 & 0.900 & 4.814 \\
C=200 & 0.875 & 0.997 \\
C=400 & 0.870 & 0.737 \\
\bottomrule
\end{tabular}

    \end{adjustbox}
    \end{minipage}%

\hfill
    \begin{minipage}[t]{0.27\linewidth}
    \centering
    \textbf{$A=64$}\par\vspace{0.5em}
    \begin{adjustbox}{max width=\linewidth}
    \begin{tabular}{lcc}
\toprule
 & \multicolumn{2}{c}{$\lambda$} \\
\cmidrule(lr){2-3}
 & Rate & Size \\
\midrule
C=50 & 0.955 & 5.012 \\
C=200 & 0.855 & 1.032 \\
C=400 & 0.870 & 0.766 \\
\bottomrule
\end{tabular}

    \end{adjustbox}
    \end{minipage}%

\hfill
    \begin{minipage}[t]{0.42\linewidth}
    \centering
    \textbf{Failure count ($A=16$)}\par\vspace{0.5em}
    \begin{adjustbox}{max width=\linewidth}
    \begin{tabular}{lccccc}
\toprule
 & \multicolumn{5}{c}{$\lambda$} \\
\cmidrule(lr){2-6}
 & 0 & 1 & 2 & 3 & $\geq4$ \\
\midrule
C=50 & 0.900 & 0.075 & 0.020 & 0.005 & 0.000 \\
C=200 & 0.875 & 0.020 & 0.010 & 0.020 & 0.075 \\
C=400 & 0.870 & 0.050 & 0.025 & 0.000 & 0.055 \\
\bottomrule
\end{tabular}

    \end{adjustbox}
    \end{minipage}%

\caption{
Initial context size ablation on multiclass axis bins.
The table reports predictive performance, Mahalanobis
coverage, directional Gaussian coverage for
$A\in\{1,5,16,64\}$, and directional failure counts at $A=16$.
Rows compare settings of a single task, so no highlighting is applied.
Each row averages two initial contexts, so the $C=50$ row differs from the single-context Axis bins entries in \cref{tab:finetuned_coverage,tab:predictive-all}.
}
\label{exp:abl-context:ablation:multiclass-axis-bins-4fef99}

\par\vspace{2em}

    \begin{minipage}[t]{0.24\linewidth}
    \centering
    \textbf{Predictive performance}\par\vspace{0.5em}
    \begin{adjustbox}{max width=\linewidth}
    \begin{tabular}{lccc}
\toprule
 & \multicolumn{3}{c}{$\lambda$} \\
\cmidrule(lr){2-4}
 & Acc. & NLL & KL \\
\midrule
B=1 & 0.280 & 1.917 & 0.279 \\
B=5 & 0.300 & 1.909 & 0.279 \\
B=10 & 0.310 & 1.916 & 0.282 \\
B=20 & 0.290 & 1.913 & 0.278 \\
\bottomrule
\end{tabular}

    \end{adjustbox}
    \end{minipage}%

\hfill
    \begin{minipage}[t]{0.24\linewidth}
    \centering
    \textbf{Mahalanobis}\par\vspace{0.5em}
    \begin{adjustbox}{max width=\linewidth}
    \begin{tabular}{lcc}
\toprule
 & \multicolumn{2}{c}{$\lambda$} \\
\cmidrule(lr){2-3}
 & Rate & Size \\
\midrule
B=1 & 0.950 & 4.542 \\
B=5 & 0.960 & 4.498 \\
B=10 & 0.960 & 4.580 \\
B=20 & 0.970 & 4.553 \\
\bottomrule
\end{tabular}

    \end{adjustbox}
    \end{minipage}%

\hfill
    \begin{minipage}[t]{0.24\linewidth}
    \centering
    \textbf{$A=1$}\par\vspace{0.5em}
    \begin{adjustbox}{max width=\linewidth}
    \begin{tabular}{lcc}
\toprule
 & \multicolumn{2}{c}{$\lambda$} \\
\cmidrule(lr){2-3}
 & Rate & Size \\
\midrule
B=1 & 0.890 & 8.683 \\
B=5 & 0.900 & 8.547 \\
B=10 & 0.890 & 8.745 \\
B=20 & 0.900 & 8.708 \\
\bottomrule
\end{tabular}

    \end{adjustbox}
    \end{minipage}%

\hfill
    \begin{minipage}[t]{0.24\linewidth}
    \centering
    \textbf{$A=5$}\par\vspace{0.5em}
    \begin{adjustbox}{max width=\linewidth}
    \begin{tabular}{lcc}
\toprule
 & \multicolumn{2}{c}{$\lambda$} \\
\cmidrule(lr){2-3}
 & Rate & Size \\
\midrule
B=1 & 0.920 & 5.843 \\
B=5 & 0.930 & 5.802 \\
B=10 & 0.940 & 5.895 \\
B=20 & 0.960 & 5.880 \\
\bottomrule
\end{tabular}

    \end{adjustbox}
    \end{minipage}%

\par\vspace{1em}

    \begin{minipage}[t]{0.27\linewidth}
    \centering
    \textbf{$A=16$}\par\vspace{0.5em}
    \begin{adjustbox}{max width=\linewidth}
    \begin{tabular}{lcc}
\toprule
 & \multicolumn{2}{c}{$\lambda$} \\
\cmidrule(lr){2-3}
 & Rate & Size \\
\midrule
B=1 & 0.960 & 5.635 \\
B=5 & 0.950 & 5.643 \\
B=10 & 0.960 & 5.713 \\
B=20 & 0.970 & 5.679 \\
\bottomrule
\end{tabular}

    \end{adjustbox}
    \end{minipage}%

\hfill
    \begin{minipage}[t]{0.27\linewidth}
    \centering
    \textbf{$A=64$}\par\vspace{0.5em}
    \begin{adjustbox}{max width=\linewidth}
    \begin{tabular}{lcc}
\toprule
 & \multicolumn{2}{c}{$\lambda$} \\
\cmidrule(lr){2-3}
 & Rate & Size \\
\midrule
B=1 & 0.960 & 5.894 \\
B=5 & 0.960 & 5.898 \\
B=10 & 0.980 & 5.969 \\
B=20 & 0.970 & 5.935 \\
\bottomrule
\end{tabular}

    \end{adjustbox}
    \end{minipage}%

\hfill
    \begin{minipage}[t]{0.42\linewidth}
    \centering
    \textbf{Failure count ($A=16$)}\par\vspace{0.5em}
    \begin{adjustbox}{max width=\linewidth}
    \begin{tabular}{lccccc}
\toprule
 & \multicolumn{5}{c}{$\lambda$} \\
\cmidrule(lr){2-6}
 & 0 & 1 & 2 & 3 & $\geq4$ \\
\midrule
B=1 & 0.960 & 0.010 & 0.020 & 0.010 & 0.000 \\
B=5 & 0.950 & 0.030 & 0.010 & 0.010 & 0.000 \\
B=10 & 0.960 & 0.020 & 0.020 & 0.000 & 0.000 \\
B=20 & 0.970 & 0.030 & 0.000 & 0.000 & 0.000 \\
\bottomrule
\end{tabular}

    \end{adjustbox}
    \end{minipage}%

\caption{
Block size ablation on multiclass coordinate argmax.
The table reports predictive performance, Mahalanobis
coverage, directional Gaussian coverage for
$A\in\{1,5,16,64\}$, and directional failure counts at $A=16$.
Rows compare settings of a single task, so no highlighting is applied.
}
\label{exp:abl-block:ablation:multiclass-coordinate-argmax-7507c5}

\end{table*}

\paragraph{Number of Rollout Paths}
\label{app:ablation_path}

\begin{figure*}[t]
\centering
\textbf{$L=100$}\par\smallskip
\includegraphics[width=0.98\textwidth]{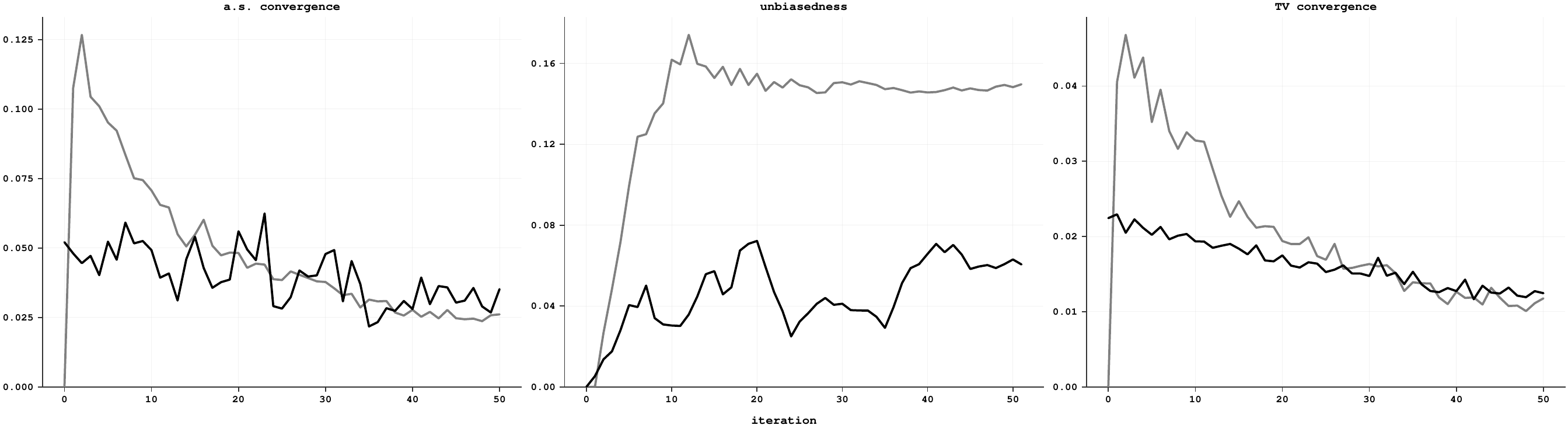}
\par\vspace{0.6em}
\textbf{$L=200$}\par\smallskip
\includegraphics[width=0.98\textwidth]{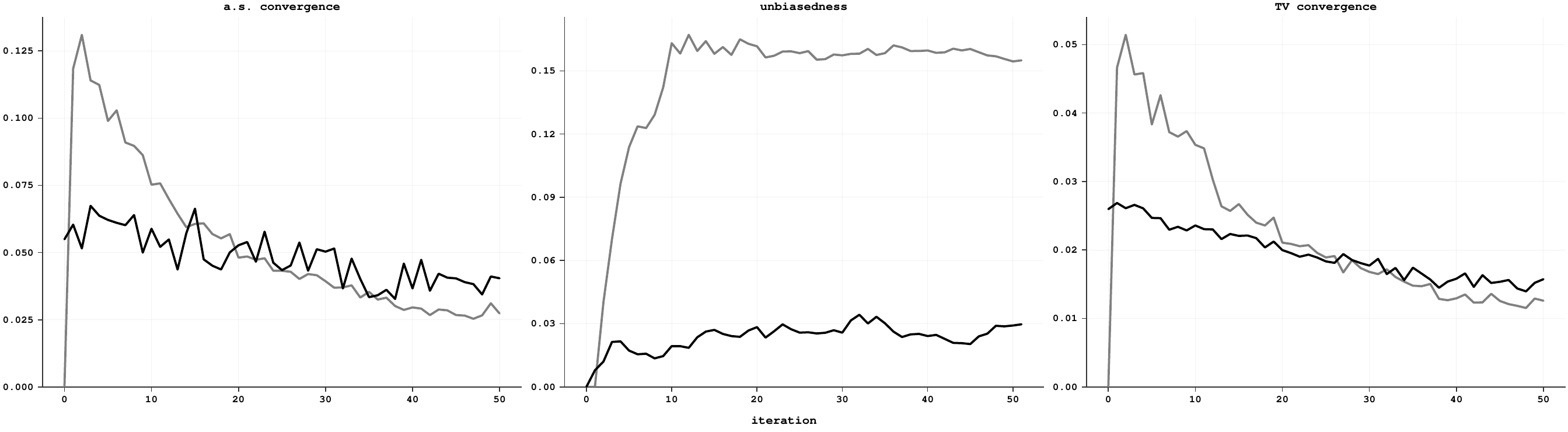}
\par\vspace{0.6em}
\textbf{$L=400$}\par\smallskip
\includegraphics[width=0.98\textwidth]{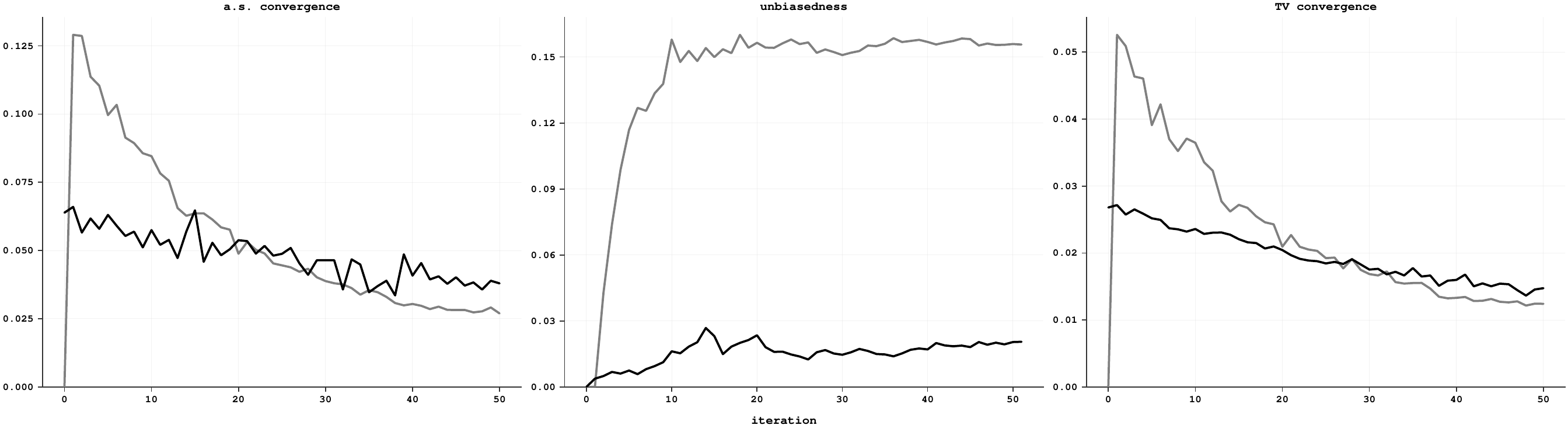}
\caption{Stability diagnostics for Linear argmax across numbers $L$ of rollout paths. Each row corresponds to one setting of $L$ and shows a single query. Black curves denote $\lambda$ and gray curves denote $\eta$ when available. The panels show local natural parameter variation, ensemble centering error, and local variation in probability space.}
\label{exp:abl-path:stability:linear_argmax}
\end{figure*}

Figure~\ref{exp:abl-path:stability:linear_argmax} shows broadly similar local variation across the three path counts.
Increasing $L$ reduces fluctuations in the estimated diagnostics, reflecting more precise Monte Carlo estimation rather than stronger convergence of individual trajectories.
The ensemble centering error of $\lambda$ also decreases with more paths, consistent with reduced sampling variation around its conditional mean.
In contrast, the displacement of $\eta$ remains visible across the evaluated path counts.

\paragraph{Rollout Length}
\label{app:ablation_rollout}

\begin{figure*}[t]
\centering
\textbf{$R=500$}\par\smallskip
\includegraphics[width=0.98\textwidth]{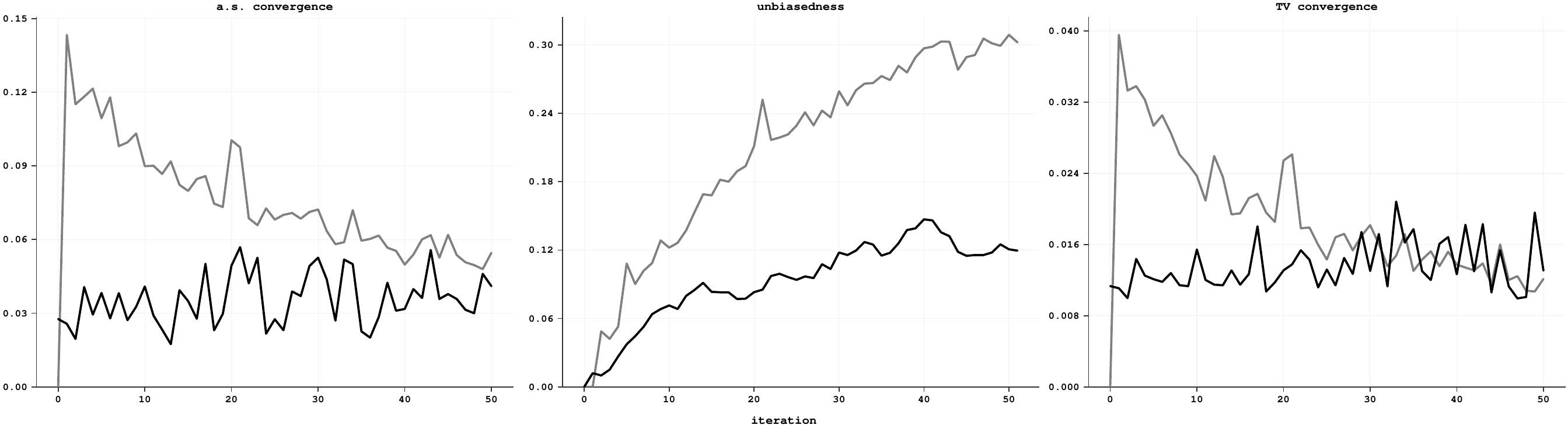}
\par\vspace{0.6em}
\textbf{$R=1000$}\par\smallskip
\includegraphics[width=0.98\textwidth]{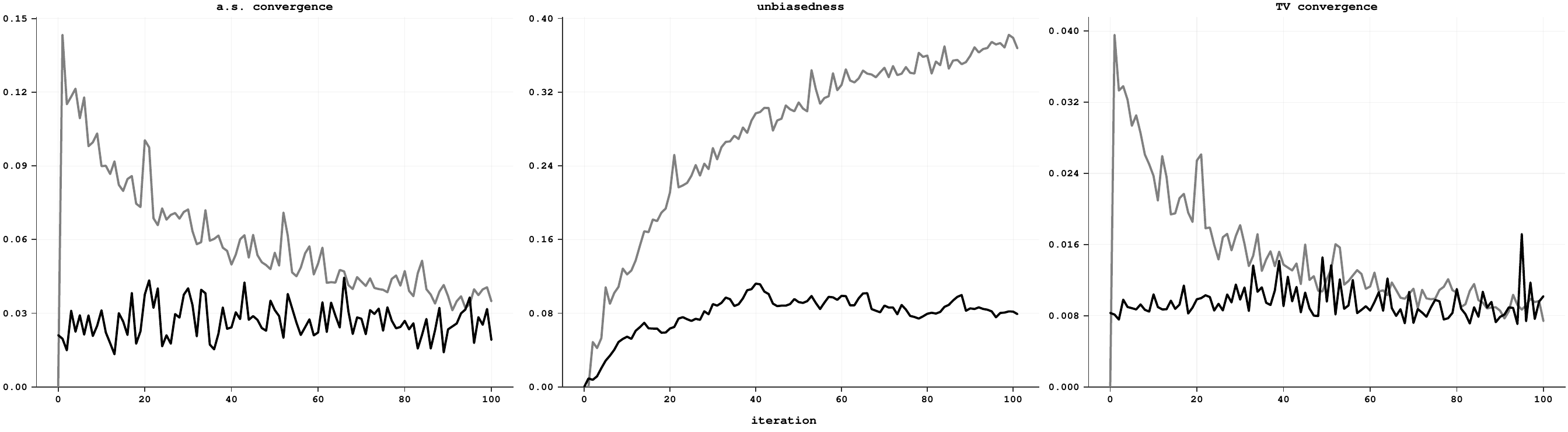}
\par\vspace{0.6em}
\textbf{$R=1500$}\par\smallskip
\includegraphics[width=0.98\textwidth]{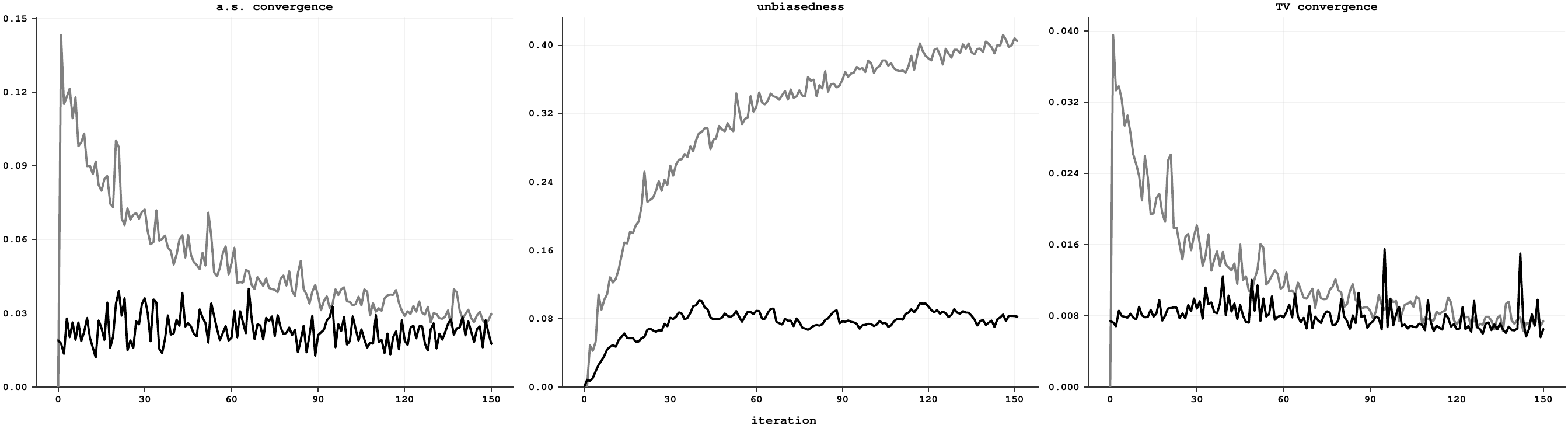}
\caption{Stability diagnostics for GMM ($K=8$) across numbers $R$ of appended observations with $C=200$. Each row corresponds to one setting of $R$ and shows a single query. Black curves denote $\lambda$ and gray curves denote $\eta$ when available. The panels show local natural parameter variation, ensemble centering error, and local variation in probability space.}
\label{exp:abl-rollout:stability:gmm}
\end{figure*}

Figure~\ref{exp:abl-rollout:stability:gmm} shows that $\lambda$ maintains relatively small local variation in both natural parameter and probability space across the evaluated horizons.
Extending the rollout preserves this behavior, although the local variation remains stochastic rather than decreasing monotonically.
The ensemble centering error shows a clearer difference: the displacement of $\eta$ continues to increase over longer rollouts, whereas that of $\lambda$ remains substantially smaller.
Because the number of rollout paths is fixed, a nonzero empirical centering error remains compatible with the wrapper's conditional centering property.
These results provide finite-rollout evidence of sustained local stability and controlled empirical mean displacement.

\FloatBarrier
\subsection{Proofs of Propositions}
\label{app:proof_directional_properties}

\paragraph{Proposition~\ref{prop:directional_gaussian_calibration}}
\label{app:proof_directional_gaussian}

\begin{proof}
Define
\[
M_A(u)
:=
\max_{1\leq r\leq A}|v_r^\top u|,
\qquad
F_A(t)
:=
\Pr\{M_A(G)\leq t\},
\]
where $G\sim\mathcal N(0,I_d)$.
Because each $v_r$ is a unit vector, $v_r^\top G\sim\mathcal N(0,1)$.
For any $t\geq0$,
\[
\{M_A(G)=t\}
\subseteq
\bigcup_{r=1}^{A}
\{|v_r^\top G|=t\}.
\]
Each event on the right has probability zero, and therefore
\[
\Pr\{M_A(G)=t\}=0.
\]
Hence $F_A$ is continuous.
Moreover, $F_A(0)=0$ and $F_A(t)\to1$ as $t\to\infty$.
Therefore, the exact $0.95$ quantile $c_{A,0.95}$ satisfies
\[
\Pr\{M_A(G)\leq c_{A,0.95}\}=0.95.
\]
No independence between the projections is required.
\end{proof}

\paragraph{Proposition~\ref{prop:directional_mahalanobis_limit}}
\label{app:proof_directional_mahalanobis}

\begin{proof}
Let
\[
\kappa_A
:=
\inf_{\|u\|_2=1}M_A(u),
\qquad
R
:=
\sqrt{\chi^2_{d,0.95}}.
\]
By assumption, $\kappa_A\to1$.
Since each $v_r$ is a unit vector, by positive homogeneity and the Cauchy--Schwarz inequality,
\[
\kappa_A\|u\|_2
\leq
M_A(u)
\leq
\|u\|_2
\]
for every $u\in\mathbb R^d$.
Applying these inequalities to $G\sim\mathcal N(0,I_d)$ and using monotonicity of quantiles yields
\[
\kappa_A R
\leq
c_{A,0.95}
\leq
R,
\]
because $\|G\|_2^2\sim\chi_d^2$.
Since $\kappa_A\to1$, $c_{A,0.95}\longrightarrow R$.
Let
\[
B_2
:=
\{u:\|u\|_2\leq1\},
\qquad
\mathcal W_A
:=
\{u:M_A(u)\leq c_{A,0.95}\}.
\]
For all sufficiently large $A$, $\kappa_A>0$, and
\[
c_{A,0.95}B_2
\subseteq
\mathcal W_A
\subseteq
\frac{c_{A,0.95}}{\kappa_A}B_2.
\]
Together with the quantile bounds, this gives
\[
\kappa_A R B_2
\subseteq
\mathcal W_A
\subseteq
\frac{R}{\kappa_A}B_2.
\]
Consequently,
\[
d_{\mathrm H}(\mathcal W_A,RB_2)
\leq
R\left(\kappa_A^{-1}-1\right)
\longrightarrow0.
\]

Define the corresponding natural-parameter region
\[
\mathcal R_A
:=
\mu+\Sigma^{1/2}\mathcal W_A
\]
and the limiting ellipsoid
\[
\mathcal E
:=
\mu+R\Sigma^{1/2}B_2
=
\left\{
z:
(z-\mu)^\top\Sigma^{-1}(z-\mu)
\leq R^2
\right\}.
\]
Translation leaves Hausdorff distance unchanged, and a linear map is Lipschitz with constant equal to its operator norm.
Therefore,
\[
d_{\mathrm H}(\mathcal R_A,\mathcal E)
\leq
\|\Sigma^{1/2}\|_{\mathrm{op}}
d_{\mathrm H}(\mathcal W_A,RB_2)
\leq
R\|\Sigma^{1/2}\|_{\mathrm{op}}
\left(\kappa_A^{-1}-1\right)
\longrightarrow0.
\]
This proves Hausdorff convergence to the $95\%$ Mahalanobis ellipsoid.
\end{proof}

\paragraph{Proposition~\ref{prop:directional_coverage}}
\begin{proof}
Let $\mathbb S^{d-1}:=\{u:\|u\|_2=1\}$.
By rotational invariance of the standard Gaussian, the appended directions are independent and uniformly distributed on $\mathbb S^{d-1}$.

We first show that these directions are almost surely dense. For any nonempty open subset $U\subseteq\mathbb S^{d-1}$, its sampling probability $q_U:=\Pr(v_{d+1}\in U)$ is positive.
Independence gives
\[
\Pr\!\left(v_{d+m}\notin U
\text{ for }m=1,\ldots,N\right)
=(1-q_U)^N\longrightarrow0.
\]
Thus, $U$ is visited with probability one.
The sphere has a countable base of open sets.
Taking the intersection of the probability-one events that each nonempty base set is visited shows that, almost surely, the appended sequence is dense.

Fix a realization on this event and let $\varepsilon\in(0,1)$.
Density implies that the open spherical balls of radius $\varepsilon$ centered at the sampled directions cover $\mathbb S^{d-1}$.
By compactness, finitely many of these balls suffice.
Let $A_\varepsilon$ be the largest index among their centers.
Since directions are retained as $A$ increases, for every $A\ge A_\varepsilon$ and every unit vector $u$, there exists $r\le A$ such that
\[
\|v_r-u\|_2<\varepsilon.
\]
Because both vectors have unit norm,
\[
v_r^\top u
=1-\frac12\|v_r-u\|_2^2
>1-\frac{\varepsilon^2}{2}.
\]
Consequently,
\[
\max_{r\le A}|v_r^\top u|
\ge1-\frac{\varepsilon^2}{2}
\]
uniformly over all unit vectors $u$.
Taking the infimum over $u$ and applying Cauchy--Schwarz for the upper bound yields
\[
1-\frac{\varepsilon^2}{2}
\le\kappa_A\le1,
\qquad A\ge A_\varepsilon.
\]
Since $\varepsilon$ is arbitrary, $\kappa_A\to1$ on this probability-one event.
\end{proof}

\clearpage
\section{Black-Box API Experiments}
\label{app:jev}

This section supplements \cref{subsec:jev_experiments}, which applies the wrapper to a forecaster that is reachable only through a commercial API: Jev (model \texttt{jev-1.14.0}) by TypeSafe~\citep{typesafe2026jev}, a decision model that returns typed probabilities for yes/no, multiple-choice and ordinal-score questions about a textual state.
We have no access to its weights, logits or training procedure.
Each answer is a categorical distribution, so the categorical wrapper of \cref{sec:methods} applies without modification and needs nothing beyond API calls.

\subsection{Setup}
\label{app:jev:setup}

\paragraph{Forecaster interface.}
The state passed to Jev contains a fixed task description followed by the records of the context, with genuine records first and generated continuation records after them.
Jev takes a textual state and a list of questions in a single request and returns one distribution per question.
Each query of a controlled task is posed as a separate question about the same state, so one request per continuation step gives the predictions at all four queries.
Jev returns probabilities on a grid of $0.01$ that include exact zeros and ones.
We therefore floor every probability at $\varepsilon=0.005$ (half the grid spacing) and renormalize, which keeps the natural parameters $\eta_k=\log\{p(k\given C,x)/p(K\given C,x)\}$ finite.
The endpoint is stochastic: repeated calls with the same input return slightly different probabilities.
The initial response at $C_0$ is therefore requested once and shared by all methods, and every continuation step is a separate call.

\paragraph{Continuations and Wrapper.}
Continuations are generated by predictive resampling as in \cref{eq:pred_resampling}, except that the covariate of the next record is drawn uniformly from the query identities of the task (controlled tasks) or from an unlabeled pool of cases (generator worlds and RAGTruth).
Its outcome is drawn from Jev's predictive distribution at the current context, and the new record is appended to the state.
For each task we generate $S$ continuation paths of horizon $H$ and read out the forecaster at $J=9$ equally spaced times $t_j\in\{0,H/8,\dots,H\}$.
The categorical wrapper is updated with \cref{eq:wrapper_param_update} and the step size \cref{eq:step_size}, where $n$ is the number of genuine records and $b_j=\log(e+n+j)$.
Auxiliary responses are enumerated exactly for $K=2$ ($2^9$ branches per path) and drawn by Monte Carlo for $K=4$. No auxiliary response is added to the state.
The terminal parameters $\lambda_J$ over paths and auxiliary draws induce a law over the predictive parameter $\theta$.
Here $\theta$ is $P(\text{yes})$ for binary questions, the probability vector for four-way choices, and the expected level $\sum_{k=0}^{3}k\,p_k$ for ordinal scores.

\paragraph{Scale.}
For the controlled tasks and the generator worlds, the constant $c$ in \cref{eq:step_size} is chosen on separate development tasks with known ground-truth probabilities $p^\star$ by minimizing the parameter CRPS (the energy score for probability vectors).
It is frozen before any test result is computed.
This gives $c=4$ for the binary controlled tasks, $c=32$ for the four-level tasks, and $c=4$, $24$ and $4$ for the three generator worlds.

\paragraph{Baselines.}
All methods use the same initial response and the continuation bank, and none uses test labels.
\texttt{raw} is the point prediction $\theta(p_0)$.
\texttt{resample} is the law of the terminal forecaster outputs $\theta(p_H)$ across the $S$ paths, as in \cref{sec:experiments}.
\texttt{recenter} shifts the terminal natural parameters of \texttt{resample} so that their mean equals $\eta_0$.

\paragraph{Evaluation.}
We follow the three questions of \cref{sec:experiments}.
(i) \emph{Drift.} For each query, the ensemble-centering error at the end of the continuation is $\Vert S^{-1}\sum_{s}\eta_H^{(s)}-\eta_0\Vert_2$ for \texttt{resample}, where $\eta_H^{(s)}$ is the terminal forecaster natural parameter on path $s$, and $\Vert S^{-1}\sum_{s}\lambda_J^{(s)}-\lambda_0\Vert_2$ for Wrapper with one auxiliary draw per path, as in \cref{sec:experiments}.
We also test, for each query, whether the path mean differs from the initial natural parameter (Hotelling's $T^2$ test at level $0.05$; a $t$ test for binary questions).
A centered ensemble rejects for about $5\%$ of queries, whereas systematic drift rejects more often.
(ii) \emph{Prediction quality.} We report the NLL and Brier score of the predictive distribution on held-out outcomes: $p_0$ for \texttt{raw}, the average of the terminal forecaster predictives for \texttt{resample}, and the predictive mixture of the terminal wrappers for Wrapper.
(iii) \emph{Uncertainty.} We score each parameter law against $p^\star$ with the CRPS for scalar $\theta$ and the energy score for probability vectors~\citep{gneiting2007strictly}.
For a point prediction these reduce to $|\hat\theta-\theta^\star|$ and $\Vert\hat p-p^\star\Vert_2$.
We also report the coverage and width of central intervals and the interval score $\mathrm{IS}_\alpha(l,u;\theta^\star)=(u-l)+\tfrac{2}{\alpha}(l-\theta^\star)_+ +\tfrac{2}{\alpha}(\theta^\star-u)_+$. For probability vectors, these are averaged over classes.
Levels are means over test queries.
Paired differences first average the per-query differences within each task (controlled tasks) or episode (generator worlds) and then average over tasks or episodes. Their intervals come from a paired bootstrap over tasks or episodes with $10{,}000$ resamples, and their $p$-values are Holm-corrected over the comparisons reported for each task family.

\subsection{Tasks}
\label{app:jev:tasks}

\paragraph{Controlled tasks with known probabilities.}
We construct three task families in which $p^\star$ is known exactly.
Each task has four query identities and $n=32$ genuine records.
\begin{itemize}
\item \emph{Binary defect:} each of four machines has a defect-free probability $\theta_g\sim\mathrm{Beta}(2,2)$.
\item \emph{Binary logistic:} the outcome probability follows a logistic model in two binary features, $p^\star=\sigma(\beta_0+\beta_1x_1+\beta_2x_2)$ with $\beta_0\sim\gN(0,0.5^2)$ and $\beta_1,\beta_2\sim\gN(0,1)$.
\item \emph{Four-level severity:} each of four production lines has probabilities $\theta_g\sim\mathrm{Dir}(2,2,2,2)$ over four ordered severity levels, asked once as a four-way choice and once as an ordinal score.
\end{itemize}
We use $S=256$ paths for the binary families and $S=128$ for the four-level family, with $H=32$.
The test sets contain $200$, $200$ and $100$ tasks with four queries each.

\paragraph{Generator worlds.}
We also use three generator worlds of ProbabilityBench~\citep{dai2026probabilitybench}: paper review, covert transfer and financial default.
Each produces textual cases together with the generator's probability $p^\star$ of a binary outcome, which Jev answers as a yes/no question.
The test queries are the $500$ released medium-difficulty test cases of each world.
They are grouped into $63$ episodes of eight queries (four in the last episode).
The queries in an episode share one context of $n=8$ labeled reference cases and one continuation bank, and continuation inputs are drawn from an unlabeled pool of freshly generated cases.
We use $S=128$ and $H=16$, and the scale is tuned on $25$ development episodes per world.
By construction of the generators, $22.6\%$, $46.2\%$ and $29.8\%$ of the test $p^\star$ are exactly $0$ or $1$.
Every law considered here is supported in the open interval $(0,1)$, so none of them can cover these values, and coverage is bounded by $0.774$, $0.538$ and $0.702$, respectively.

\paragraph{RAGTruth.}
\label{app:jev:ragtruth}
To examine drift on real data, we also use the question-answering part of RAGTruth~\citep{niu2024ragtruth}, a corpus of responses of several language models to retrieval-augmented prompts with human-annotated hallucination spans.
We keep only responses annotated as good quality and label a response as hallucinated if it contains at least one annotated span.
Jev judges whether a response contains a hallucination with respect to its source, once as a two-way choice and once as a yes/no question.
Each of the $150$ official test sources forms an episode whose four queries are four responses to that source, with a context of $n=4$ labeled reference responses from training sources.
Continuation inputs are drawn from the responses of the remaining training sources, and we use $S=128$ paths with $H=8$, so the forecaster is read out at every step.
RAGTruth provides observed labels but no $p^\star$, so we use it for drift only.
The scale is chosen by the NLL of observed labels on $100$ separate calibration sources, which gives $c=4$ for the choice question and $c=2$ for the yes/no question.

\subsection{Results}
\label{app:jev:results}

\begin{table}[t]
\centering
\caption{Drift along the continuation. Centering error: mean over test queries of the distance between the ensemble mean of the terminal natural parameters and the initial natural parameter (\texttt{resample}: forecaster; Wrapper: one auxiliary draw per path). Significant shift: fraction of queries whose path mean differs from the initial natural parameter at level $0.05$; a centered ensemble gives about $5\%$.}
\label{tab:jev:drift}
\small
\setlength{\tabcolsep}{10pt}
\begin{tabular}{lcccc}
\toprule
 & \multicolumn{2}{c}{Centering error} & \multicolumn{2}{c}{Significant shift} \\
\cmidrule(lr){2-3}\cmidrule(lr){4-5}
Family & \texttt{resample} & Wrapper & \texttt{resample} & Wrapper \\
\midrule
Binary defect      & 0.094 & \textbf{0.032} & 57.0\% & \textbf{6.0\%} \\
Binary logistic    & 0.111 & \textbf{0.030} & 65.7\% & \textbf{4.4\%} \\
Four-level, choice & 1.094 & \textbf{0.402} & 99.5\% & \textbf{12.8\%} \\
Four-level, score  & 1.099 & \textbf{0.405} & 99.5\% & \textbf{9.8\%} \\
Paper review       & 0.269 & \textbf{0.119} & 81.0\% & \textbf{6.0\%} \\
Covert transfer    & \textbf{0.214} & 0.681 & 65.2\% & \textbf{7.0\%} \\
Financial default  & 0.274 & \textbf{0.119} & 81.4\% & \textbf{7.4\%} \\
\midrule
RAGTruth QA, choice & 0.251 & \textbf{0.162} & 87.7\% & \textbf{7.3\%} \\
RAGTruth QA, yes/no & 0.156 & \textbf{0.083} & 89.3\% & \textbf{7.0\%} \\
\bottomrule
\end{tabular}
\end{table}

\paragraph{Drift along the continuation.}
As with the open forecasters in \cref{sec:experiments}, Jev's predictions drift under its own generated observations.
\Cref{tab:jev:drift} shows that the ensemble mean of \texttt{resample} moves away from the initial prediction in every family, with a significant shift for $57$--$99.5\%$ of queries.
Wrapper stays centered at the initial prediction.
Its centering error is $1.5$--$3.7$ times smaller than that of \texttt{resample} in every setting except covert transfer.
Its shift is significant for only $4.4$--$7.4\%$ of queries on the binary families, the generator worlds and RAGTruth, close to the $5\%$ expected from Monte Carlo variation alone, and for $9.8$--$12.8\%$ on the four-level tasks.
In the covert-transfer world, the large tuned scale ($c=24$) inflates the Monte Carlo error of a single auxiliary draw per path, but the shift is significant for only $7.0\%$ of queries.
With the exact enumeration of auxiliary responses used for the reported binary Wrapper laws, the mean of the Wrapper law in natural-parameter space equals $\eta_0$ exactly (\cref{thm:natural_parameter_martingale}).

\begin{table}[t]
\centering
\caption{Prediction quality on held-out outcomes (NLL / Brier score, mean over test queries, lower is better).}
\label{tab:jev:predictive}
\small
\setlength{\tabcolsep}{10pt}
\begin{tabular}{lccc}
\toprule
Family & \texttt{raw} & \texttt{resample} & Wrapper \\
\midrule
Binary defect      & 0.645 / 0.220 & 0.637 / 0.219 & 0.638 / 0.219 \\
Binary logistic    & 0.577 / 0.189 & 0.573 / 0.190 & 0.571 / 0.188 \\
Four-level, choice & 1.703 / 0.820 & 1.826 / 0.871 & 1.399 / 0.757 \\
Four-level, score  & 1.705 / 0.858 & 1.887 / 0.918 & 1.395 / 0.761 \\
Paper review       & 0.387 / 0.119 & 0.422 / 0.131 & 0.429 / 0.132 \\
Covert transfer    & 0.716 / 0.259 & 0.708 / 0.256 & 0.686 / 0.247 \\
Financial default  & 0.477 / 0.156 & 0.491 / 0.159 & 0.503 / 0.164 \\
\bottomrule
\end{tabular}
\end{table}

\paragraph{Prediction quality.}
Consistent with its small drift, Wrapper preserves the predictive quality of \texttt{raw} (\cref{tab:jev:predictive}).
On all four controlled tasks, Wrapper lowers the NLL and Brier score of \texttt{raw}, whereas \texttt{resample} increases them on the four-level tasks, where its drift is largest.
On the generator worlds, the NLL of Wrapper stays within $0.05$ nats of that of \texttt{raw}, and these changes are of the same order as those produced by \texttt{resample}.

\paragraph{Uncertainty.}
With the center preserved and predictive quality largely retained, Wrapper improves the uncertainty about the predictive parameter.
\Cref{tab:jev:controlled,tab:jev:controlled-diff} show that, on all four controlled tasks, Wrapper attains a lower score than \texttt{raw}, \texttt{resample} and \texttt{recenter}, and a lower interval score than \texttt{resample} and \texttt{recenter}.
Its improvement over \texttt{recenter} indicates that the gain is not explained by recentering the resampled outputs at the initial prediction alone.
On the binary families, Wrapper raises the $95\%$ coverage from $0.80$ and $0.74$ (\texttt{resample}) to $0.88$ and $0.85$, with moderately wider intervals.
On the four-level tasks, \texttt{resample} often misses $p^\star$ (coverage $0.58$ and $0.61$).
Wrapper's intervals there are wide, and its much lower interval score comes from avoiding the miss penalties that dominate the interval score of \texttt{resample}.
On these tasks, Wrapper also improves on resampling that is both recentered and rescaled by a dispersion factor tuned with the same development rule (Holm-adjusted $p=0.0016$ for both).

\begin{table}[t]
\centering
\caption{Parameter-law metrics on the controlled tasks (mean over test queries; lower is better for the score and the interval score). The score is the CRPS of $P(\text{yes})$ for the binary families, the energy score of the probability vector for the four-level choice, and the CRPS of the expected level ($0$--$3$) for the four-level score. Coverage, width and interval score refer to central $95\%$ intervals (averaged over classes for the choice).}
\label{tab:jev:controlled}
\small
\setlength{\tabcolsep}{20pt}
\resizebox{\linewidth}{!}{
\begin{tabular}{llcccc}
\toprule
Family & Method & Score $\downarrow$ & Coverage & Width & IS$_{0.05}$ $\downarrow$ \\
\midrule
Binary defect      & \texttt{raw}      & 0.1158 & --    & --    & --    \\
                   & \texttt{resample} & 0.0861 & 0.796 & 0.349 & 0.846 \\
                   & \texttt{recenter} & 0.0859 & 0.784 & 0.349 & 0.852 \\
                   & Wrapper           & \textbf{0.0847} & 0.881 & 0.435 & \textbf{0.734} \\
\midrule
Binary logistic    & \texttt{raw}      & 0.1067 & --    & --    & --    \\
                   & \texttt{resample} & 0.0821 & 0.740 & 0.308 & 0.970 \\
                   & \texttt{recenter} & 0.0809 & 0.750 & 0.307 & 0.958 \\
                   & Wrapper           & \textbf{0.0790} & 0.851 & 0.390 & \textbf{0.819} \\
\midrule
Four-level, choice & \texttt{raw}      & 0.3635 & --    & --    & --    \\
                   & \texttt{resample} & 0.3600 & 0.578 & 0.402 & 2.537 \\
                   & \texttt{recenter} & 0.2848 & 0.684 & 0.453 & 1.934 \\
                   & Wrapper           & \textbf{0.2490} & 0.998 & 0.867 & \textbf{0.869} \\
\midrule
Four-level, score  & \texttt{raw}      & 0.4581 & --    & --    & --    \\
                   & \texttt{resample} & 0.4680 & 0.608 & 1.171 & 6.965 \\
                   & \texttt{recenter} & 0.3761 & 0.725 & 1.303 & 4.645 \\
                   & Wrapper           & \textbf{0.2866} & 1.000 & 2.699 & \textbf{2.699} \\
\bottomrule
\end{tabular}
}
\end{table}

\begin{table}[t]
\centering
\caption{Paired differences on the controlled tasks (Wrapper minus comparator; negative favors Wrapper), with $95\%$ task-cluster bootstrap intervals. All differences have Holm-adjusted $p\le 0.009$ within their family.}
\label{tab:jev:controlled-diff}
\small
\setlength{\tabcolsep}{10pt}
\resizebox{\linewidth}{!}{
\begin{tabular}{lcccc}
\toprule
 & \multicolumn{2}{c}{vs.\ \texttt{resample}} & vs.\ \texttt{recenter} & vs.\ \texttt{raw} \\
\cmidrule(lr){2-3}\cmidrule(lr){4-4}\cmidrule(lr){5-5}
Family & Score & IS$_{0.05}$ & Score & Score \\
\midrule
Binary defect & $-$0.0015 & $-$0.111 & $-$0.0012 & $-$0.031 \\
 & {\footnotesize[$-$0.0025, $-$0.0004]} & {\footnotesize[$-$0.180, $-$0.043]} & {\footnotesize[$-$0.0019, $-$0.0005]} & {\footnotesize[$-$0.033, $-$0.029]} \\[2pt]
Binary logistic & $-$0.0030 & $-$0.151 & $-$0.0019 & $-$0.028 \\
 & {\footnotesize[$-$0.0042, $-$0.0019]} & {\footnotesize[$-$0.229, $-$0.070]} & {\footnotesize[$-$0.0025, $-$0.0012]} & {\footnotesize[$-$0.030, $-$0.026]} \\[2pt]
Four-level, choice & $-$0.111 & $-$1.67 & $-$0.036 & $-$0.115 \\
 & {\footnotesize[$-$0.118, $-$0.104]} & {\footnotesize[$-$1.86, $-$1.49]} & {\footnotesize[$-$0.039, $-$0.033]} & {\footnotesize[$-$0.121, $-$0.108]} \\[2pt]
Four-level, score & $-$0.182 & $-$4.27 & $-$0.090 & $-$0.172 \\
 & {\footnotesize[$-$0.201, $-$0.162]} & {\footnotesize[$-$5.33, $-$3.26]} & {\footnotesize[$-$0.102, $-$0.077]} & {\footnotesize[$-$0.190, $-$0.153]} \\[2pt]
\bottomrule
\end{tabular}
}
\end{table}

On the generator worlds, \cref{tab:jev:generator,tab:jev:generator-diff} show the same pattern in all three worlds.
Wrapper lowers the CRPS relative to \texttt{raw} by $0.063$--$0.179$ and relative to \texttt{resample} by $0.035$--$0.099$, and it also improves on \texttt{recenter}.
\texttt{resample} produces narrow intervals that rarely contain $p^\star$ ($90\%$ coverage $0.04$--$0.19$).
Wrapper roughly doubles the coverage in the paper-review and financial-default worlds.
In the covert-transfer world, the tuned scale $c=24$ makes its intervals span nearly the whole unit interval, so its coverage reaches the bound of $0.538$ but carries little information.

\begin{table}[t]
\centering
\caption{Parameter-law metrics on the generator worlds (mean over the $500$ test queries of each world, lower is better for CRPS and the interval score). CRPS is computed for the outcome probability against the generator's $p^\star$. Coverage, width and interval score refer to central $90\%$ intervals.}
\label{tab:jev:generator}
\small
\setlength{\tabcolsep}{20pt}
\resizebox{\linewidth}{!}{
\begin{tabular}{llcccc}
\toprule
World & Method & CRPS $\downarrow$ & Coverage & Width & IS$_{0.1}$ $\downarrow$ \\
\midrule
Paper review      & \texttt{raw}      & 0.1985 & --    & --    & --    \\
                  & \texttt{resample} & 0.1712 & 0.190 & 0.397 & 2.266 \\
                  & \texttt{recenter} & 0.1549 & 0.180 & 0.368 & 2.004 \\
                  & Wrapper           & \textbf{0.1360} & 0.360 & 0.761 & \textbf{1.072} \\
\midrule
Covert transfer   & \texttt{raw}      & 0.4142 & --    & --    & --    \\
                  & \texttt{resample} & 0.3347 & 0.036 & 0.479 & 4.165 \\
                  & \texttt{recenter} & 0.3334 & 0.046 & 0.466 & 4.214 \\
                  & Wrapper           & \textbf{0.2363} & 0.538 & 1.000 & \textbf{1.000} \\
\midrule
Financial default & \texttt{raw}      & 0.2327 & --    & --    & --    \\
                  & \texttt{resample} & 0.2080 & 0.184 & 0.293 & 2.895 \\
                  & \texttt{recenter} & 0.1945 & 0.174 & 0.273 & 2.688 \\
                  & Wrapper           & \textbf{0.1589} & 0.368 & 0.787 & \textbf{1.142} \\
\bottomrule
\end{tabular}
}
\end{table}

\begin{table}[t]
\centering
\caption{Paired differences on the generator worlds (Wrapper minus comparator; negative favors Wrapper), with $95\%$ episode-cluster bootstrap intervals over $63$ episodes. All differences have Holm-adjusted $p\le 0.001$ within their world, the smallest value attainable with this bootstrap.}
\label{tab:jev:generator-diff}
\small
\setlength{\tabcolsep}{10pt}
\resizebox{\linewidth}{!}{
\begin{tabular}{lcccc}
\toprule
 & \multicolumn{2}{c}{vs.\ \texttt{resample}} & vs.\ \texttt{recenter} & vs.\ \texttt{raw} \\
\cmidrule(lr){2-3}\cmidrule(lr){4-4}\cmidrule(lr){5-5}
World & CRPS & IS$_{0.1}$ & CRPS & CRPS \\
\midrule
Paper review & $-$0.035 & $-$1.19 & $-$0.019 & $-$0.063 \\
 & {\footnotesize[$-$0.039, $-$0.031]} & {\footnotesize[$-$1.31, $-$1.07]} & {\footnotesize[$-$0.022, $-$0.016]} & {\footnotesize[$-$0.068, $-$0.057]} \\[2pt]
Covert transfer & $-$0.099 & $-$3.17 & $-$0.098 & $-$0.179 \\
 & {\footnotesize[$-$0.108, $-$0.090]} & {\footnotesize[$-$3.39, $-$2.96]} & {\footnotesize[$-$0.108, $-$0.088]} & {\footnotesize[$-$0.189, $-$0.169]} \\[2pt]
Financial default & $-$0.049 & $-$1.74 & $-$0.035 & $-$0.073 \\
 & {\footnotesize[$-$0.055, $-$0.043]} & {\footnotesize[$-$1.96, $-$1.53]} & {\footnotesize[$-$0.040, $-$0.030]} & {\footnotesize[$-$0.080, $-$0.067]} \\[2pt]
\bottomrule
\end{tabular}
}
\end{table}

\paragraph{A label-free scale.}
The scale above uses development tasks with known $p^\star$.
As a variant that uses neither labels nor $p^\star$, we also set the scale for each query separately from its own continuation bank, using the dispersion ratio $\rho=4$ from the TabPFN experiments (\cref{app:calibration_c}) without re-tuning.
That is, $c$ is chosen so that the variance of Wrapper's terminal natural parameter equals $\rho$ times the variance of the terminal forecaster natural parameters in the query's own bank.
Because this scale depends on the continuation bank, it is not $\gG_0$-measurable, and \cref{thm:natural_parameter_martingale} does not apply to it as stated.
With this rule, Wrapper still lowers the CRPS in all three worlds, by $0.060$--$0.128$ relative to \texttt{raw} and by $0.033$--$0.049$ relative to \texttt{resample}, with all $95\%$ intervals excluding zero.
It also attains a slightly lower CRPS than a logit-normal law centered at $\eta_0$ with the same per-query natural-parameter variance (Holm-adjusted $p=0.0018$).
Under this rule, the $90\%$ coverage of Wrapper is $0.30$--$0.38$, with interval widths $0.51$--$0.76$.

\subsection{Stability of the Continuation Bank}
\label{app:jev:stability}

Because Jev is stochastic, Wrapper's output depends on the particular bank of paths.
On $40$ tasks of each binary controlled family and $20$ episodes of each generator world, we regenerated the bank with fresh API calls and twice as many paths, keeping $c$ fixed.
The per-query predictive mean and CRPS of Wrapper changed by medians of at most $9.4\times10^{-6}$ and $8.0\times10^{-5}$ on the controlled tasks and $7.3\times10^{-4}$ and $6.8\times10^{-4}$ on the generator worlds.
These median changes are $0.66$--$1.07$ times those between two independent banks of the original size, so they are of the order of the Monte Carlo variation between banks.

\FloatBarrier

\end{document}